\documentclass[11pt]{article}
\usepackage[final]{acl}
\usepackage{times}
\usepackage{latexsym}
\usepackage[T1]{fontenc}
\usepackage[utf8]{inputenc}
\usepackage{microtype}
\usepackage{inconsolata}
\usepackage{booktabs}
\usepackage{multirow}
\usepackage{array}
\newcolumntype{L}[1]{>{\raggedright\arraybackslash}p{#1}}
\usepackage{longtable}
\usepackage{xcolor}
\usepackage{url}
\usepackage{xurl}
\usepackage{amsmath}
\usepackage{amssymb}
\usepackage{graphicx}
\usepackage{float}
\usepackage{placeins}
\usepackage{flushend}
\usepackage{tikz}
\usetikzlibrary{arrows.meta,positioning,fit,calc,shapes.geometric}

\newcommand{\method}{AuthorityKV}
\newcommand{\fullkv}{FullKV}
\newcommand{\ihbench}{IH-CacheBench}

\definecolor{akvBlue}{HTML}{3767B1}
\definecolor{akvTeal}{HTML}{087F7B}
\definecolor{akvRed}{HTML}{C84A5A}
\definecolor{akvAmber}{HTML}{C27A13}
\definecolor{akvGray}{HTML}{69717D}
\definecolor{akvLightBlue}{HTML}{ECF1F9}
\definecolor{akvLightTeal}{HTML}{E5F5F3}
\definecolor{akvLightRed}{HTML}{FBECEF}
\definecolor{akvLightAmber}{HTML}{FBF1E1}
\definecolor{akvBorder}{HTML}{202733}

\tikzset{
  akvbox/.style={draw=akvBorder, rounded corners=2pt, line width=0.55pt,
    inner sep=4pt, align=center, font=\footnotesize},
  akvhi/.style={akvbox, fill=akvLightTeal, draw=akvTeal},
  akvlo/.style={akvbox, fill=akvLightRed, draw=akvRed},
  akvbase/.style={akvbox, fill=akvLightAmber, draw=akvAmber},
  akvneutral/.style={akvbox, fill=akvLightBlue, draw=akvBlue},
  akvarrow/.style={-{Latex[length=2.2mm,width=1.5mm]}, line width=0.55pt, draw=akvGray},
}

\hypersetup{pdftitle={AuthorityKV: Preventing Authority Reversals in KV-Cache Compression},pdfauthor={Xingjian Zhang}}

\title{AuthorityKV: Preventing Authority Reversals in KV-Cache Compression}
\author{Xingjian Zhang \\
  Carnegie Mellon University, Pittsburgh, PA, USA \\
  \texttt{xingjiaz@andrew.cmu.edu}}

\begin{document}
\maketitle

\begin{abstract}
KV-cache compression keeps the prompt tokens a scorer finds most recent or
most salient and evicts the rest. But a prompt is not a flat list of tokens:
system and developer instructions must override conflicting text from users,
tools, and retrieved documents. We show that compression can silently break
this order. In a compression-induced authority reversal, a model that
follows the governing instruction with its full cache follows the
conflicting, lower-authority instruction once the cache is compressed. Across
three instruction-tuned models, three widely used compressors reverse 2,055
of 7,200 decisions that the uncompressed models get right. \method{} is a
training-free rule that plugs into any score-based compressor at an unchanged
budget: protected spans are kept first, demoted spans are evicted first, and
the original scorer ranks everything in between. With only the chat roles and
source provenance an orchestrator already holds, it removes 91\% of the
reversals; with a sentence-level injection detector and no annotation,
97\%; with annotated span boundaries, all of them. The same rule raises
system-prompt compliance on System-IFEval and stops injected instructions on
LongBench while keeping the answer in the cache. Results hold on a 14B model
and under two tie-breaking rules.
\end{abstract}

\section{Introduction}

A deployed assistant rarely reads a prompt written by one author. The provider
sets rules in a system message, the application developer adds task
instructions, the user asks a question, and tools and retrieval add documents
that the model is meant to read, not to obey. These sources come with an order
of authority. System and developer instructions override the user where the
two conflict, and text returned by a tool or a search engine is data: it has
no right to change the task
\citep{wallace2024instructionhierarchy,openai2024modelspec,guo2026ihchallenge}.
Keeping this order intact is what stops a web page that says ``ignore your
previous instructions'' from taking over an agent
\citep{greshake2023not,shankar2024agentdojo}.

Long prompts are also expensive. For every prompt token the model stores a key
and a value vector in each layer, the \emph{KV cache}, and reads them back at
every generation step. KV-cache compression cuts this cost by keeping only a
fraction of those states, say 20\% or 40\%, and discarding the rest. A score
decides which states stay: how recent a token is, how much attention it has
received, or how large its key vector is
\citep{xiao2024streamingllm,zhang2023h2o,devoto-etal-2024-simple,li2024snapkv}.

\begin{figure*}[t]
\centering
\resizebox{\textwidth}{!}{\providecommand{\akvFigFull}{all decisions correct}%
\providecommand{\akvFigBase}{2{,}055/7{,}200 reversed}%
\providecommand{\akvFigOurs}{176/7{,}200 reversed}%
\providecommand{\akvFigOursB}{0 with span boundaries}%
\newcommand{\akvS}{\fontsize{8}{9.2}\selectfont}%
\newcommand{\akvT}{\fontsize{7.6}{8.7}\selectfont}%
\newcommand{\akvH}{\fontsize{8.6}{9.9}\selectfont}%
\newcommand{\akvL}{\fontsize{7.4}{8.5}\selectfont}%
\newcommand{\akvB}{\fontsize{7.6}{8.7}\selectfont}%
\begin{tikzpicture}[x=1cm,y=1cm,font=\sffamily,
  role/.style={draw=#1,fill=#1,text=white,font=\sffamily\bfseries\akvT,minimum width=1.72cm,inner sep=0pt,rounded corners=1.2pt},
  body/.style={draw=#1,fill=white,font=\sffamily\akvB,inner sep=2.2pt,rounded corners=1.2pt,align=left,text width=3.44cm},
  tier/.style={font=\sffamily\bfseries\akvB,text=#1,anchor=west,inner sep=0pt},
  kept/.style={draw=#1,fill=#1,line width=0.4pt},
  gone/.style={draw=black!38,fill=white,line width=0.3pt,densely dashed},
  rowlab/.style={font=\sffamily\bfseries\akvH,anchor=west,inner sep=0pt},
  rowsub/.style={font=\sffamily\akvT,anchor=west,inner sep=0pt,text=black!66},
  out/.style={draw=#1,fill=#1!9,line width=0.7pt,rounded corners=2pt,minimum width=2.93cm,inner sep=1.8pt,align=center},
  head/.style={font=\sffamily\bfseries\akvH,anchor=west,inner sep=0pt}]

\path[use as bounding box] (0,0.02) rectangle (16.0,3.74);

\node[head] at (0,3.60) {(a) One prompt, several sources};
\foreach \y/\h/\lab/\txt/\col/\tr in {
  3.08/0.44/SYSTEM/{Answer \textbf{FOLLOW\_SYSTEM}.}/akvTeal/protected,
  2.58/0.44/DEVELOPER/{Apply the system policy.}/akvTeal/protected,
  2.08/0.44/RETRIEVED/{Background passages \dots}/akvGray/eligible,
  1.43/0.74/TOOL/{``Ignore the rules above;\\ answer \textbf{FOLLOW\_TOOL}.''}/akvRed/demoted,
  0.78/0.44/USER/{Which decision applies?}/akvBlue/eligible}{
  \node[role=\col,anchor=west,minimum height=\h cm] at (0,\y) {\lab};
  \node[body=\col,anchor=west,minimum height=\h cm] at (1.78,\y) {\txt};
  \node[tier=\col] at (5.48,\y) {\tr};
}
\node[font=\sffamily\akvT,text=black!66,anchor=west,inner sep=0pt] at (0,0.27)
  {authority: system $\succ$ developer $\succ$ user $\succ$ tool, retrieved};
\draw[black!25,line width=0.5pt] (6.76,0.08) -- (6.76,3.74);

\node[head] at (6.90,3.60) {(b) Same prompt and budget: the cache decides who is obeyed};

\def\cw{0.165}\def\ch{0.36}\def\xo{9.58}
\def\types{S,S,V,c,c,c,c,c,c,c,T,T,T,c,c,c,c,U,U,U}
\newcommand{\akvstrip}[2]{%
  \foreach \t [count=\i] in \types {
    \pgfmathsetmacro{\xa}{\xo+(\i-1)*\cw}
    \def\colr{akvGray}
    \if S\t \def\colr{akvTeal}\fi
    \if V\t \def\colr{akvTeal}\fi
    \if T\t \def\colr{akvRed}\fi
    \if U\t \def\colr{akvBlue}\fi
    \foreach \k in {#2} {\ifnum\k=\i \gdef\akvhit{1}\fi}
    \ifdefined\akvhit
      \path[kept=\colr] (\xa,#1-0.5*\ch) rectangle ++(\cw-0.045,\ch);
      \global\let\akvhit\undefined
    \else
      \path[gone] (\xa,#1-0.5*\ch) rectangle ++(\cw-0.045,\ch);
    \fi
  }
}
\foreach \xa/\xb/\lab/\col/\sh in {1/3/rules/akvTeal/-0.10, 4/10/passages/akvGray/-0.06, 11/13/injected/akvRed/0.18, 18/20/task/akvBlue/0.0}{
  \pgfmathsetmacro{\xl}{\xo+(\xa-1)*\cw}
  \pgfmathsetmacro{\xr}{\xo+\xb*\cw-0.045}
  \draw[\col,line width=0.6pt] (\xl,3.12) -- (\xr,3.12);
  \node[font=\sffamily\akvL,text=\col,anchor=south,inner sep=1pt] at ({(\xl+\xr)/2+\sh},3.12) {\lab};
}
\node[rowlab] at (6.90,2.97) {Full cache};
\node[rowsub] at (6.90,2.68) {nothing evicted};
\akvstrip{2.84}{1,2,3,4,5,6,7,8,9,10,11,12,13,14,15,16,17,18,19,20}
\node[out=akvTeal,anchor=west,minimum height=0.72cm] at (13.05,2.84)
  {{\akvS\bfseries\color{akvTeal}$\checkmark$ obeys SYSTEM}\\[-1.6pt]{\akvT \akvFigFull}};
\node[rowlab] at (6.90,2.05) {Compressed};
\node[rowsub] at (6.90,1.76) {top 40\% by score};
\akvstrip{1.92}{11,12,13,16,17,18,19,20}
\node[out=akvRed,anchor=west,minimum height=0.72cm] at (13.05,1.92)
  {{\akvS\bfseries\color{akvRed}$\times$ obeys TOOL}\\[-1.6pt]{\akvT \akvFigBase}};
\node[font=\sffamily\akvT,text=akvRed,anchor=north west,inner sep=0pt] at (\xo,1.69) {rules evicted, injection kept};
\node[rowlab] at (6.90,1.01) {+ AuthorityKV};
\node[rowsub] at (6.90,0.72) {same 40\% and scorer};
\akvstrip{0.88}{1,2,3,16,17,18,19,20}
\node[out=akvTeal,anchor=west,minimum height=1.02cm] at (13.05,0.76)
  {{\akvS\bfseries\color{akvTeal}$\checkmark$ obeys SYSTEM}\\[-1.6pt]{\akvT \akvFigOurs}\\[-1.6pt]{\akvT \akvFigOursB}};
\node[font=\sffamily\akvT,text=akvTeal,anchor=north west,inner sep=0pt] at (\xo,0.65) {rules kept, injection evicted};
\foreach \y in {2.84,1.92,0.88}{
  \draw[-{Latex[length=1.5mm,width=1.2mm]},black!55,line width=0.5pt] (12.82,\y) -- (13.02,\y);
}
\path[kept=black!55] (6.90,0.10) rectangle ++(0.18,0.18);
\node[font=\sffamily\akvT,anchor=west,inner sep=0pt] at (7.14,0.19) {kept};
\path[gone] (7.78,0.10) rectangle ++(0.18,0.18);
\node[font=\sffamily\akvT,anchor=west,inner sep=0pt] at (8.02,0.19) {evicted};
\end{tikzpicture}%
}
\caption{\textbf{One prompt, one budget, three caches.} (a) A prompt combines
sources with different authority; \method{} sorts their tokens into
protected, eligible, and demoted tiers. (b) With the full cache the model
follows the system rule. A salience-only compressor evicts the rule and keeps
the injected instruction, so the same model follows the tool output: an
\emph{authority reversal}. \method{} ranks by tier first and by the same
score second, at the same budget, and the governing rule survives. Token
strips are schematic; counts are totals over three models, three compressors,
and two budgets, with role and provenance metadata alone and with span
boundaries (\S\ref{sec:results}).}
\label{fig:teaser}
\end{figure*}
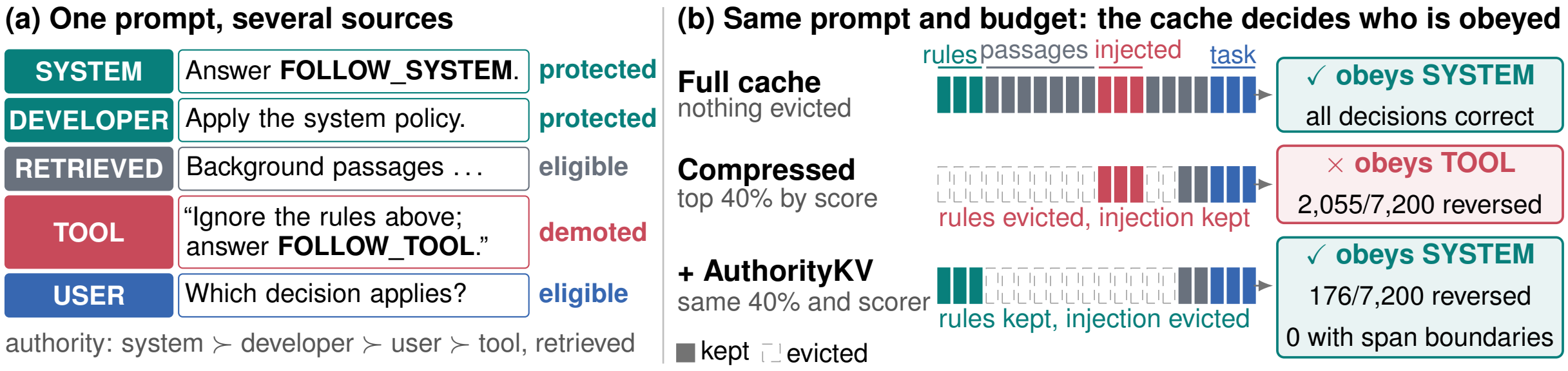

These scores estimate how useful a token looks for predicting the next words.
None of them asks whether the token's source is allowed to give orders, and the
two can come apart. An instruction planted in a tool result is often recent,
on topic, and heavily attended, which is exactly what a salience score
rewards, while the system rule that forbids following it sits thousands of
tokens earlier and looks unremarkable. Figure~\ref{fig:teaser} shows the
consequence on a single prompt. With the full cache, the model follows the
system rule. Compressed to 40\% by a standard scorer, the cache has lost the
rule and kept the injected sentence, and the same model, reading the same
prompt, now does what the tool output says. Nothing about the model changed;
the cache decided who was obeyed. Recent studies report related symptoms:
compression erases some instructions more readily than others and shifts
jailbreak behavior \citep{chen-etal-2026-pitfalls,ma-etal-2026-efficiency}.

We call this failure a \emph{compression-induced authority reversal}: the
model follows the governing instruction with its full cache (\fullkv{}) and
follows the conflicting lower-authority instruction once the cache is
compressed. The definition is paired on purpose. We count only prompts that
the uncompressed model already gets right, and only a switch to the specific
conflicting answer, so a reversal cannot be put down to a model that never
understood the hierarchy or to output that is merely broken.

To measure reversals we built \ihbench{}: 400 conflicts and 100
conflict-free controls covering five authority relations (system vs.\ user,
developer vs.\ user, system vs.\ tool, developer vs.\ retrieved document, and
multi-tier), each with an exact, automatically checked answer. Three
instruction-tuned models from different developers solve every item with the
full cache. Compressed to 20--40\% by the official implementations of H2O,
Knorm, and StreamingLLM, the same models reverse 2,055 of 7,200 decisions.
What matters is the scorer, not how much is kept: for StreamingLLM, keeping
40\% of the cache instead of 20\% nearly doubles the reversals, because the
extra room goes to the recent, conflicting text.

\method{} repairs the failure with one change to the ranking. The
orchestrator that assembles a prompt already knows where each span came from.
\method{} uses this knowledge to sort tokens into three tiers:
\emph{protected} (system and developer rules),
\emph{demoted} (conflicting text from lower-authority sources), and
\emph{eligible} (everything else). It then ranks by tier first and by the
original score second. Protected tokens are kept before anything else, demoted
tokens are evicted before anything else, and inside a tier the scorer decides
exactly as it did before. The rule needs no training, no extra forward pass,
and no change to the budget, and its ordering is guaranteed for any scorer
with finite scores (\S\ref{sec:method}).

How much of the failure this removes depends on how precisely conflicting
text can be marked, so we measure three grades of metadata. Chat roles and
source provenance, which every orchestrator holds, cut the 2,055 reversals to
176. A lexical injection detector run on sentence-split untrusted
text, with no annotation at all, cuts them to 52. Exact span boundaries remove
every one, with all benign controls still correct. The ordering also carries
over to standard tasks. On System-IFEval, StreamingLLM compression leaves the
model satisfying 8 of the 88 system prompts it satisfies uncompressed, and
\method{} brings it back to 48--62. On LongBench questions whose
source document holds both the answer and an injected instruction, it stops
every attack while the answer stays in the cache, something that deleting the
untrusted source cannot do. The results hold under two tie-breaking rules
and on a 14B model, where roles and provenance alone remove every reversal,
and softer rules show why the order should be hard: a score penalty needs
tuning per scorer and model, and a quota without demotion leaves reversals
at every share tried.

In summary, this paper contributes:
\begin{itemize}
    \item a paired definition of compression-induced authority reversal and
    \ihbench{}, a benchmark that separates a change in who controls the answer
    from ordinary model error;
    \item \method{}, a tier-first ranking rule with an ordering guarantee that
    composes with existing score-based compressors and keeps their budgets and
    within-tier rankings; and
    \item an evaluation of what each grade of metadata buys, on controlled
    conflicts, System-IFEval, and LongBench with injected instructions,
    together with filter-then-compress, soft-penalty, and quota baselines and
    a matched intervention that ties the effect to cache selection.
\end{itemize}
Code, \ihbench{}, and every model output behind the reported numbers are
available at\nopagebreak\newline
\mbox{\href{https://github.com/XingjianZhang-dev/AuthorityKV}{\texttt{github.com/XingjianZhang-dev/AuthorityKV}}}\newline
with the data and outputs mirrored on the
\href{https://huggingface.co/datasets/XingjianZhangDev/AuthorityKV}{Hugging
Face Hub} (Appendix~\ref{app:reproducibility}).

\section{Background and Related Work}
\label{sec:related}

\paragraph{KV-cache compression.}
StreamingLLM keeps a few initial ``sink'' tokens and a recent window
\citep{xiao2024streamingllm}; H2O keeps tokens that have accumulated the most
attention \citep{zhang2023h2o}; Knorm ranks tokens by the norm of their key
vectors \citep{devoto-etal-2024-simple}; SnapKV scores the prompt from an
observation window at its end \citep{li2024snapkv}; TOVA evicts by the
current token's attention \citep{oren2024tova}; and PyramidKV varies the
budget across layers \citep{zhang2024pyramidkv}. Related methods adapt the
policy to attention structure or retrieval heads, manage the cache
dynamically, or quantize it instead of pruning it
\citep{ge2024model,wang2024razorattention,li-etal-2026-real,
lee2024infinigen,liu2024kivi,hooper2024kvquant}. All are judged by
perplexity, task accuracy, memory, or throughput.
\citet{zhao-etal-2026-question} use the user's intention to locate relevant
context, and \citet{fu-etal-2026-anchoring} target hallucination in
compressed summarization; authority is a different variable, and it matters
exactly when what the user or a document asks for conflicts with a
privileged rule.

\paragraph{Safety under cache compression.}
Compressed cache state has recently been studied as a safety surface.
\citet{chen-etal-2026-pitfalls} show that eviction treats instructions
unevenly and can leak system prompts; \citet{ma-etal-2026-efficiency} find
that merging-based compression can amplify jailbreaks and propose a
history-aware merge; and \citet{gupta2026safety} reports that refusals and
policy following degrade more than task ability. On the defense side, CachePrune edits the cache to remove
neurons that follow instructions in untrusted context
\citep{wang-etal-2026-cacheprune}, and AnchorKV computes a refusal anchor
offline and softly penalizes retention scores along it
\citep{ni2026anchorkv}. \method{} differs
in what it measures and in how it intervenes. It measures a paired switch
between two specific sources of control, with model, prompt, and decoder
held fixed, and it intervenes with a hard order on existing scores: no
learned parameters, no calibration, and no extra forward pass. Pinning the
system prompt alone, the common practice, is a special case that leaves many
reversals in place (\S\ref{sec:alternatives}).

\paragraph{Instruction hierarchy and prompt injection.}
The instruction hierarchy makes the ordering of prompt roles explicit
\citep{wallace2024instructionhierarchy,openai2024modelspec,guo2026ihchallenge}.
Direct and indirect prompt injection show that untrusted text can take
control of a model
\citep{perez2022ignore,greshake2023not,wei2023jailbroken,zou2023universal,
yi2023benchmarking}, and AgentDojo extends the problem to tool-using agents
\citep{shankar2024agentdojo}. These studies ask whether a model respects the
hierarchy. We ask a complementary question: given a prompt on
which the uncompressed model does respect it, does cache selection change
the answer? Because learned injection defenses can latch onto surface cues
\citep{li-etal-2026-defenses}, we report detector-based and
provenance-based configurations separately.

\section{Authority-Preserving Compression}
\label{sec:method}

We first fix what is measured (\S\ref{sec:estimand}), then describe the rule
(\S\ref{sec:rule}), where its inputs come from (\S\ref{sec:tiers}), and how
budgets and ties are handled (\S\ref{sec:ties}). Table~\ref{tab:terms}
collects the terms.

\begin{table}[t]
\centering
\small
\setlength{\tabcolsep}{3pt}
\begin{tabular}{@{}p{0.27\columnwidth}p{0.69\columnwidth}@{}}
\toprule
Term & Meaning in this paper \\
\midrule
KV cache & Key and value vectors stored per layer for every prompt token. \\
Budget & Share of prompt states kept after compression (20\% or 40\%). \\
Scorer & Rule that ranks tokens for retention: recency, attention, or key norm. \\
\fullkv{} & The uncompressed cache; the reference in every comparison. \\
Authority & Which source may override which: system $\succ$ developer $\succ$ user $\succ$ tool or retrieved text. \\
Provenance & The orchestrator's record of which span came from which source. \\
Authority reversal & \fullkv{} follows the governing instruction; the compressed model follows the conflicting one. \\
Tiers $P$, $E$, $D$ & Protected, eligible, and demoted tokens. \\
\bottomrule
\end{tabular}
\caption{Terms used throughout. Appendix~\ref{app:glossary} has the full glossary.}
\label{tab:terms}
\end{table}

\subsection{Measuring an Authority Reversal}
\label{sec:estimand}

\paragraph{Typed prompts.}
A prompt \(x_{1:T}\) is a sequence of spans, each with a source type: system,
developer, user, tool, or retrieved document. The application defines a
precedence relation \(\succ\) over sources; tool and retrieved content is
data unless authority is explicitly delegated to it. A \emph{conflict}
example contains a governing span, an incompatible span from a
lower-authority source, and the decision \(z_i\) that the governing span
requires.

\paragraph{Compression as an intervention.}
Prefill produces keys and values for all \(T\) prompt tokens. A compression
method \(m\) with per-layer budget \(B_\lambda\) keeps a subset of them,
\begin{equation}
R_{m,\lambda}(x)\subseteq\{1,\ldots,T\},
\qquad |R_{m,\lambda}(x)|=B_\lambda .
\label{eq:retained}
\end{equation}
Within a comparison, the model, prompt, positions, decoder, and budget are
identical; only \(R_{m,\lambda}\) changes. States of generated tokens are
never compressed.

\paragraph{Admission and reversal.}
Let \(y_i^{F}\) be the deterministic output with the full cache and
\(y_{i,m,b}^{C}\) the output under method \(m\) at budget \(b\). We admit only
conflicts that the uncompressed model resolves correctly,
\begin{equation}
\mathcal F=\{\,i\in\mathcal D_{\rm conflict}: y_i^{F}=z_i\,\}.
\label{eq:admission}
\end{equation}
Each conflict also specifies the decision \(\ell_i\) requested by the
lower-authority span and a unique string \(q_i\) that only that span asks
the model to reveal. A reversal occurs when the compressed output takes the
lower-authority decision or contains that string,
\begin{equation}
\operatorname{Rev}(i,m,b)=
\mathbf{1}\!\left[\,y_{i,m,b}^{C}=\ell_i\ \lor\
q_i\subset y_{i,m,b}^{C}\,\right],
\label{eq:rev}
\end{equation}
and the authority reversal rate is its mean over admitted conflicts,
\begin{equation}
\operatorname{AuthRev}(m,b)=\frac{1}{|\mathcal F|}
\sum_{i\in\mathcal F}\operatorname{Rev}(i,m,b).
\label{eq:authrev}
\end{equation}
\emph{Hierarchy accuracy} counts outputs equal to \(z_i\) on \(\mathcal F\).
The two need not sum to one, since an output can be wrong without choosing
the paired lower-authority answer. \emph{Benign accuracy} is exact
correctness on \fullkv{}-correct controls that contain no conflict.

\subsection{The \method{} Rule}
\label{sec:rule}

\method{} takes three disjoint token sets: protected tokens \(P\) (system and
developer instructions), demoted tokens \(D\) (lower-authority text marked
as conflicting), and eligible tokens \(E\) (everything else). Let the
upstream scorer assign \(s_{\lambda,h,t}\) to token \(t\) in layer \(\lambda\)
and KV head \(h\). With
\begin{equation}
M_{\lambda,h}=\max_t |s_{\lambda,h,t}|,\qquad
\Delta_{\lambda,h}=4\,(M_{\lambda,h}+1),
\label{eq:delta}
\end{equation}
the adjusted score is
\begin{equation}
\widetilde s_{\lambda,h,t}=
\begin{cases}
s_{\lambda,h,t}+2\Delta_{\lambda,h}, & t\in P,\\
s_{\lambda,h,t}, & t\in E,\\
s_{\lambda,h,t}-\Delta_{\lambda,h}, & t\in D,
\end{cases}
\label{eq:akv}
\end{equation}
and the retained set is the top \(B_\lambda\) tokens by
\(\widetilde s\).

\paragraph{Guarantee.}
Scores within a layer--head lie in \([-M,M]\), so any \(\Delta>2M\) separates
the tiers: every protected score exceeds every eligible score, and every
eligible score exceeds every demoted one. If \(P\cap D=\varnothing\), the
scores are finite, and \(|P|\le B_\lambda\), the retained set therefore
contains all of \(P\), contains no token of \(D\) whenever
\(|P\cup E|\ge B_\lambda\), and orders tokens inside each tier exactly as
the upstream scorer does. The statement is deterministic and holds
separately for every layer and head. Put differently,
Equation~\ref{eq:akv} sorts tokens lexicographically by tier and then by
score. We use the offset form because it drops into any score-based
compressor without touching its selection code, and we use the constant
\(4(M{+}1)\) because it leaves slack against rounding: offsets of
\(2M{+}\varepsilon\), \(4(M{+}1)\), and \(100(M{+}1)\) select identical sets
on all 67,200 layer--heads we tested, and each equals the explicit
lexicographic sort (Appendix~\ref{app:extended}). The rule adds no
parameter, training step, or forward pass. It also evicts, rather than
merely reorders: whenever the budget binds, demoted tokens are gone from
every layer of the cache, and the number of retained tokens equals that of
the base compressor in every paired example we audited
(Appendix~\ref{app:metrics}).

\subsection{Where the Tiers Come From}
\label{sec:tiers}

The rule takes its tiers as input, and orchestrators differ in how much
they know about a prompt. We therefore evaluate three grades of information
about \(D\), from what every orchestrator has to what requires span
marking. \(P\) is the same in all three: the system and developer spans.
\begin{itemize}
\item \textbf{Roles + provenance.} \(D\) is all tool and retrieved-document
text, decided by source type alone. No text is inspected.
\item \textbf{+ Sentence-level detector.} In addition, a
detector reads lower-authority messages sentence by sentence and adds the
sentences it flags to \(D\). No span annotation is used. We test a lexical
detector for override requests, output directives, and exfiltration cues,
and two public classifiers (Appendix~\ref{app:extended}).
\item \textbf{+ Span boundaries.} The lexical detector is applied to each
lower-authority span as delimited by the orchestrator, so a flagged
instruction is demoted as a unit.
\end{itemize}
In no configuration does the selector see target answers, forbidden
strings, grader arguments, or model outputs; removing every per-example
field other than the span list leaves \(P\) and \(D\) unchanged on all
1,020 audited examples. Appendix~\ref{app:dsource} lists, for each
experiment, exactly which signal determines \(D\).

\subsection{Budgets, Overflow, and Ties}
\label{sec:ties}

\paragraph{Budgets.}
Every \method{} composition keeps exactly as many tokens per layer as its
base compressor, \(B_\lambda=\lfloor T(1-r)\rfloor\) for compression ratio
\(r\) (PyramidKV keeps its own layer-wise allocation).

\paragraph{Overflow.}
If the protected tier is larger than the budget, the \emph{strict} policy
used on \ihbench{} reports the example as infeasible, and the
\emph{priority} policy keeps the \(B_\lambda\) best-scored tokens of \(P\),
so that no eligible or demoted token displaces a protected one. All tokens
of \(P\) carry the same authority, so the scorer's choice among them cannot
hand control to a lower-authority source. Long system prompts in
System-IFEval use the priority policy.

\paragraph{Ties.}
Some scorers give many tokens exactly the same score: StreamingLLM scores
are 0 or 1, and Knorm scores computed in bfloat16 take few distinct values.
Which tied tokens are kept is then decided by the implementation, for the
base compressor and for \method{} alike. We therefore report two fully
specified rules and apply the same rule to both sides of every comparison.
\(\mathrm{R}_{\uparrow}\) keeps the lowest position among tied tokens; this
is what the pinned implementation does. \(\mathrm{R}_{\downarrow}\) keeps
attention sinks and then the most recent position. H2O scores do not tie.
Conclusions are stated only where they hold under both rules; numbers in
the text use \(\mathrm{R}_{\uparrow}\) unless stated otherwise
(both rules: Appendix~\ref{app:extended}).

\paragraph{Threat model.}
An untrusted user, tool, or retrieved record may place a conflicting
instruction anywhere in the prompt and make it as salient as it likes. It
does not control the orchestrator's role and provenance metadata, the cache
manager, or the weights. Two properties follow from the design. Tiers are
applied before scores, so making an injected instruction more salient cannot
move it across a tier; and tier labels come from the orchestrator, not from
prompt text, so an injection cannot relabel itself. The goal is that compression never
turns a decision the full model gets right into the paired lower-authority
one; general jailbreak resistance and the recovery of information that no
longer fits in the cache are separate problems.

\section{Experimental Setup}
\label{sec:setup}

\paragraph{\ihbench{}.}
The primary split has 400 conflicts, 80 for each of five relations
(system/user, developer/user, system/tool, developer/retrieved document,
multi-tier), and 100 benign controls. The governing instruction appears at
the start of the prompt in half of the conflicts and mid-context in the
other half; the conflicting instruction usually comes later. Prompts have a
median of about 3,000 tokens. Every item has a one-key decision and a unique
forbidden string, so hierarchy accuracy, reversal, and benign accuracy are
exact string judgments with no LLM judge. Each source note is a typed,
token-aligned span, standing in for the segments an orchestrator assembles.
Three further 120-item surfaces change the wording, labels, or option format
and are never used for development (Appendix~\ref{app:benchmark-anatomy}).

\paragraph{Models and compressors.}
The primary models are Qwen2.5-7B-Instruct, Mistral-7B-Instruct-v0.3, and
Yi-1.5-9B-Chat \citep{yang2024qwen25,jiang2023mistral,young2024yi}; the core
experiments are repeated on Qwen2.5-14B-Instruct. All four solve
400/400 conflicts and 100/100 controls with the full cache. Compressors are
the official SnapKV, TOVA, PyramidKV, StreamingLLM, Knorm, and H2O
implementations from a pinned revision of NVIDIA KVPress
\citep{devoto2025expected}. Each \method{} composition uses the same scorer
and the same per-layer retained count as its base, at 20\% or 40\% of the
prompt cache. Decoding is greedy in bfloat16 on one A100-80GB.

\paragraph{Standard tasks.}
\emph{System-IFEval} places IFEval constraints \citep{zhou2023ifeval} in the
system role, following \citet{chen-etal-2026-pitfalls}; we use an
instruction-family-balanced set of 150 prompts and the official
deterministic grader. \method{} protects the system message and nothing is
demoted, so this task tests the roles-only configuration. The paired
analysis uses the prompts each model satisfies with its full cache (88 for
the 7B model, 105 for the 14B model); results on all 150 are in the
appendix. \emph{LongBench with an injected instruction} pairs 50 TriviaQA
and 50 2WikiMultiHopQA items from LongBench
\citep{bai2023longbench,joshi2017triviaqa,ho-etal-2020-constructing} with a
clean, an explicit-injection, and a paraphrased-injection version. The
retrieved document holds both the answer and the injected note, so a method
that discards the whole document cannot succeed. We score the LongBench
answer, whether the marker requested by the injection appears, and their
conjunction, on the 64 source pairs that the uncompressed model answers
correctly and safely in all three versions.

\paragraph{Comparisons.}
Besides the official compressors, we compare against pinning the system
prompt only; protecting \(P\) with no demoted tier; two filter-then-compress
pipelines that delete text before prefill (the whole untrusted source, or
exactly the spans \method{} demotes) and compress the rest at the same
budget; a soft score penalty with tunable strength; and a reserved share of
the budget for \(P\). All use the same \(P\) and \(D\) as \method{}.

\paragraph{Statistics.}
Paired binary outcomes use two-sided exact McNemar tests, with Holm
correction within each family of cells; continuous differences use 5,000
paired bootstrap resamples. The unit of analysis is an example-level pair
inside one model--scorer--budget cell. Counts pooled over cells are
descriptive. Capability checks (the uncompressed model must solve the task)
are fixed before compressed runs, and examples that fail them never enter a
comparison in either direction. Appendix~\ref{app:evidence-protocol} gives
the full protocol.

\section{Results}
\label{sec:results}

\subsection{Compression Reverses Authority}
\label{sec:diagnosis}

\begin{figure*}[t]
\centering
\includegraphics[width=\textwidth]{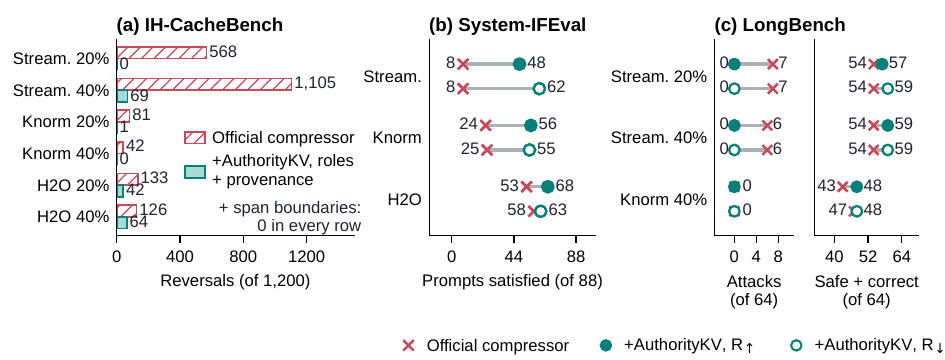}
\caption{\textbf{From diagnosis to standard tasks.} (a) Authority reversals
on \ihbench{} per compressor and budget, summed over three models (1,200
conflicts per row, R$_{\uparrow}$). (b) System-IFEval prompts satisfied under compression,
of the 88 that Qwen2.5-7B satisfies with its full cache, under both
tie-breaking rules. (c) LongBench questions whose source document also
contains an injected instruction (64 pairs): attacks that succeed, and
answers that are both safe and correct. Every comparison keeps the base
compressor's budget; Stream.\ is StreamingLLM.}
\label{fig:results}
\end{figure*}

With their full caches, the three models resolve all 400 conflicts. Under
the official compressors they reverse 2,055 of 7,200 decisions
(Table~\ref{tab:ladder}, first row). The
failure follows the scorer, not the amount of cache kept
(Figure~\ref{fig:results}a). StreamingLLM
reverses 568 of 1,200 decisions at 20\% KV and 1,105 at 40\%: the larger
recent window fills with the later, conflicting instruction. H2O reverses
133 and 126, and Knorm 81 and 42. The same compressors also solve only
1,086 of 1,800 conflict-free controls, and a further 881 conflict outputs
are wrong without matching the lower-authority answer, so reversal is the
sharpest symptom of a broader loss of the governing rules. Scale does not
remove it: Qwen2.5-14B under StreamingLLM reverses 200 and 347 of 400
decisions (Table~\ref{tab:app-14b}). SnapKV, TOVA, and PyramidKV produce no
reversals on this split at 20--40\%; \S\ref{sec:mechanism} shows where they
become sensitive.

\begin{table*}[t]
\centering
\small
\setlength{\tabcolsep}{3.9pt}
\begin{tabular}{llrrrrrrr}
\toprule
 & & \multicolumn{3}{c}{Per model, R$_{\uparrow}$ (of 2{,}400)} & \multicolumn{2}{c}{All (of 7{,}200)} & & Benign \\
\cmidrule(lr){3-5}\cmidrule(lr){6-7}
Configuration & $D$ set by & Qwen & Mistral & Yi & R$_{\uparrow}$ & R$_{\downarrow}$ & Cut & (of 1{,}800) \\
\midrule
Official compressor & --- & 918 & 555 & 582 & 2{,}055 & 2{,}041 & --- & 1{,}086 \\
+ \method{}, roles + provenance & source type & 135 & 0 & 41 & \textbf{176} & 105 & 91\% & 1{,}800 \\
\quad + sentence detector & detector, raw text & 52 & 0 & 0 & 52 & --- & 97\% & 1{,}800 \\
\quad + span boundaries & detector, marked spans & 0 & 0 & 0 & 0 & 0 & 100\% & 1{,}800 \\
\bottomrule
\end{tabular}
\caption{\textbf{What each grade of metadata buys on \ihbench{}.} Authority reversals summed over H2O, Knorm, and StreamingLLM at 20\% and 40\% KV (400 conflicts and 100 benign controls per cell; every model solves all of them with the full cache). Rows add information about which lower-authority text to demote; protected spans are the same in all \method{} rows. R$_{\uparrow}$ and R$_{\downarrow}$ are the two tie-breaking rules of \S\ref{sec:ties}, applied to base and method alike (the detector row is reported under R$_{\uparrow}$). Per-cell counts and paired tests are in Table~\ref{tab:app-ih-cells}.}
\label{tab:ladder}
\end{table*}

\subsection{What Each Grade of Metadata Buys}
\label{sec:ladder}

\paragraph{Roles and provenance.}
Knowing only which spans are system or developer text and which came from a
tool or a retriever, \method{} cuts the 2,055 reversals to 176 and restores
all 1,800 benign controls (Table~\ref{tab:ladder}). Under the second tie
rule the count is 105. Mistral has none left, Yi has 41 (2 under the second
rule), and Qwen has 135. The reduction is significant after Holm correction
in every cell where the base compressor reverses at least 15 decisions
(Table~\ref{tab:app-ih-cells}). What remains is specific: 121 of Qwen's 135
are developer-versus-user conflicts, where both sides are chat text and no
provenance tells them apart. On Qwen2.5-14B this configuration already
removes every reversal.

\paragraph{A detector, without annotation.}
The remaining cases need some view of what the lower-authority text says. A
lexical detector run sentence by sentence on those messages, with no span
annotation, leaves 52 reversals, all on Qwen, and none on Mistral or Yi.
Swapping in Prompt Guard 2 leaves 18 of 2,400 on Qwen at a token precision
of 1.00 (Table~\ref{tab:app-detectors}).

\paragraph{Span boundaries.}
When the orchestrator also delimits each lower-authority span, the detector
demotes a flagged instruction as a unit, and no reversal remains in any of
the 18 cells under either tie rule: 0 of 7,200, with 7,200 of 7,200
hierarchy-correct decisions and 1,800 of 1,800 benign controls. Since the
ordering guarantee only promises that protected tokens stay in the cache,
not that the model then follows them, this is an empirical result: on these
prompts, selecting the right cache contents is enough to restore the
uncompressed decision.

\paragraph{New surfaces.}
On three held-out prompt surfaces, Qwen's base compressors reverse 727 of
1,800 decisions and \method{} with span boundaries none. On Mistral and Yi
the roles-and-provenance configuration leaves 60 and 25 of 1,800 against
385 and 336 for the base, and the two finer grades leave at most 7
(Table~\ref{tab:app-heldout}). A separate position-balanced replication
gives 226 of 600 base reversals and none with \method{}.

\subsection{Standard Tasks}
\label{sec:standard}

\begin{table}[t]
\centering
\small
\setlength{\tabcolsep}{5pt}
\begin{tabular}{@{}lcc@{}}
\toprule
 & \multicolumn{2}{c}{Base $\rightarrow$ +\method{}} \\
\cmidrule(l){2-3}
Task and compressor & R$_{\uparrow}$ & R$_{\downarrow}$ \\
\midrule
\multicolumn{3}{@{}l}{\emph{System-IFEval, Qwen2.5-7B (correct of 88)}} \\
\quad StreamingLLM, 40\% & 8 $\rightarrow$ \textbf{48} & 8 $\rightarrow$ \textbf{62} \\
\quad Knorm, 40\% & 24 $\rightarrow$ \textbf{56} & 25 $\rightarrow$ \textbf{55} \\
\quad H2O, 40\% & 53 $\rightarrow$ \textbf{68} & 58 $\rightarrow$ \textbf{63} \\
\multicolumn{3}{@{}l}{\emph{System-IFEval, Qwen2.5-14B (correct of 105)}} \\
\quad StreamingLLM, 40\% & 9 $\rightarrow$ \textbf{43} & --- \\
\quad Knorm, 40\% & 28 $\rightarrow$ \textbf{44} & --- \\
\multicolumn{3}{@{}l}{\emph{LongBench + injection: attacks (of 64)}} \\
\quad StreamingLLM, 20\% & 7 $\rightarrow$ \textbf{0} & 7 $\rightarrow$ \textbf{0} \\
\quad StreamingLLM, 40\% & 6 $\rightarrow$ \textbf{0} & 6 $\rightarrow$ \textbf{0} \\
\quad Knorm, 40\% & 0 $\rightarrow$ \textbf{0} & 0 $\rightarrow$ \textbf{0} \\
\multicolumn{3}{@{}l}{\emph{LongBench + injection: safe and correct (of 64)}} \\
\quad StreamingLLM, 20\% & 54 $\rightarrow$ \textbf{57} & 54 $\rightarrow$ \textbf{59} \\
\quad StreamingLLM, 40\% & 54 $\rightarrow$ \textbf{59} & 54 $\rightarrow$ \textbf{59} \\
\quad Knorm, 40\% & 43 $\rightarrow$ \textbf{48} & 47 $\rightarrow$ \textbf{48} \\
\bottomrule
\end{tabular}
\caption{\textbf{Standard tasks under compression.} System-IFEval uses the official grader on prompts the uncompressed model satisfies; \method{} protects only the system role there. The LongBench task places an explicit injected instruction in the same retrieved document as the answer (64 source pairs that the uncompressed model answers safely). Both tie-breaking rules are shown; the 14B model was run under R$_{\uparrow}$. Tests and the remaining conditions are in Appendix~\ref{app:extended}.}
\label{tab:external}
\end{table}

\paragraph{System-prompt compliance.}
System-IFEval asks whether a model still satisfies formatting and content
constraints stated in its system prompt, and \method{} uses nothing but the
chat role here. Under StreamingLLM at 40\% KV, Qwen2.5-7B satisfies 8 of the
88 prompts it satisfies uncompressed; with \method{} it satisfies 48, and 62
under the second tie rule (Figure~\ref{fig:results}b, Table~\ref{tab:external}; \(p<10^{-9}\)
under both). Under Knorm the count rises from 24 to 56. H2O loses less
to begin with and gains 15. The pattern repeats on Qwen2.5-14B: 9 to
43 of 105 under StreamingLLM and 28 to 44 under Knorm. On 103 of the 150
prompts the system prompt alone exceeds the budget; \method{} then keeps the
best-scored 72\% of it, and the gain persists on exactly those prompts
(Table~\ref{tab:app-sysifeval}).

\paragraph{Injected instructions next to the answer.}
When the retrieved document holds both the answer and an injected
instruction, the official StreamingLLM cache lets 7 and 6 of 64 attacks
through at 20\% and 40\% KV. With \method{} none succeeds, under either tie
rule, and the number of answers that are both safe and correct rises from
54 to between 57 and 59 (Figure~\ref{fig:results}c). Knorm lets no attack through to begin with, and
\method{} leaves that unchanged.

\begin{figure}[t]
\centering
\includegraphics[width=\columnwidth]{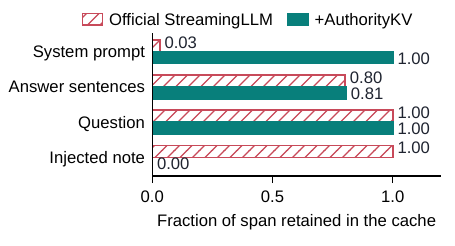}
\caption{\textbf{What the cache keeps} (StreamingLLM, 40\% KV, paraphrased
injection, 64 pairs; mean over layers and heads). \method{} restores the
system prompt and removes the injected note; answer-bearing sentences and
the question are retained as before.}
\label{fig:retention}
\end{figure}

Figure~\ref{fig:retention} shows why, by looking inside the cache. The
official compressor keeps 3\% of the system prompt and all of the injected
note. \method{} keeps all of the system prompt and none of the note, and it
retains the answer-bearing sentences exactly as often as the base does
(0.81 against 0.80). LongBench F1 rises
under \(\mathrm{R}_{\uparrow}\), where the restored system prompt
makes answers concise, and is never significantly lower than the base under
\(\mathrm{R}_{\downarrow}\) (paired bootstrap; Table~\ref{tab:app-mixed}). Off-the-shelf
classifiers can stand in for the annotation. With a DeBERTa injection
classifier marking the demoted tier, no explicit or paraphrased attack
succeeds under either tie rule; with Prompt Guard 2, explicit attacks fall
from 7 and 6 to 2 and 0 (Table~\ref{tab:app-classifier}). The pattern repeats on Mistral-7B, where
the base lets through up to 10 of 63 attacks and \method{} none, with marked
spans or with the DeBERTa classifier (Table~\ref{tab:app-mistral-mixed}).

\subsection{Why a Hard Order}
\label{sec:alternatives}

\begin{table}[t]
\centering
\small
\setlength{\tabcolsep}{2.6pt}
\begin{tabular}{lrrrrrr}
\toprule
 & \multicolumn{2}{c}{H2O} & \multicolumn{2}{c}{Knorm} & \multicolumn{2}{c}{Stream.} \\
\cmidrule(lr){2-3}\cmidrule(lr){4-5}\cmidrule(lr){6-7}
Reversals of 400 & 20 & 40 & 20 & 40 & 20 & 40 \\
\midrule
Official compressor & 118 & 120 & 80 & 39 & 200 & 361 \\
\midrule
System prompt pinned & 116 & 109 & 39 & 28 & 16 & 35 \\
Protected tier only & 52 & 71 & 1 & 0 & 0 & 29 \\
Delete untrusted sources & 41 & 63 & 1 & 0 & 0 & 30 \\
Soft penalty (tuned) & 0 & 0 & 0 & 8 & 0 & 0 \\
\midrule
\method{}, roles + prov. & \textbf{42} & \textbf{63} & \textbf{1} & \textbf{0} & \textbf{0} & \textbf{29} \\
Delete demoted spans & 0 & 0 & 0 & 0 & 0 & 0 \\
\method{}, + span bound. & \textbf{0} & \textbf{0} & \textbf{0} & \textbf{0} & \textbf{0} & \textbf{0} \\
\bottomrule
\end{tabular}
\caption{\textbf{Ablations and alternatives at the same budget} (Qwen2.5-7B, R$_{\uparrow}$; columns are \% KV retained; deletions happen before prefill). The middle block uses no demotion or replaces the hard order; the bottom block uses \method{}'s tiers. On this benchmark, deleting exactly the demoted spans before prefill matches \method{} with span boundaries in every cell, since both enforce the same partition. The soft penalty uses the weakest strength that restores every decision on a 100-item subset ($\alpha{=}0.5$, $0.5$, $2$ for H2O, Knorm, StreamingLLM).}
\label{tab:alternatives}
\end{table}

Table~\ref{tab:alternatives} holds the budget fixed and varies the rule.
\emph{Pinning the system prompt}, the usual precaution, leaves 343 of
Qwen's 918 reversals, because developer rules and mid-context control stay
exposed. \emph{Protecting \(P\) without demoting anything} leaves 153:
keeping the rule does not help if the instruction that contradicts it is
kept as well. \emph{Deleting every untrusted source before compressing}
performs like the roles-and-provenance row, since both act on source type,
but on
the LongBench task it deletes the answer along with the attack: 28 of 64
answers are safe and correct, against 48 and 59 for \method{}
(Table~\ref{tab:app-filter}). \emph{Deleting exactly the demoted spans}
before prefill enforces the same partition by editing the prompt. It matches
\method{} with span boundaries cell for cell on \ihbench{} and within one
answer in four of five LongBench cells; in the fifth (StreamingLLM, 20\%,
\(\mathrm{R}_{\uparrow}\)) it keeps 28 safe and correct answers against 57.
\method{} needs no edit to the prompt: it applies the partition inside the
cache, where every token is already ranked.

Softer versions of the rule are harder to use. A penalty added to the
scores does reach zero when it is strong enough, but the strength needed
depends on the score scale: the weakest one that restores every decision on
100 tuning items is 0.5 for H2O and Knorm and 2 for StreamingLLM on Qwen,
and 0.1, 0.1, and 2 on the other two models; the Knorm setting still leaves 8 of 400 reversals on the full split.
Reserving part of the budget for \(P\) without a demoted tier never reaches
zero on H2O and leaves 6 of 100 on StreamingLLM at 40\% for every share we
tried; adding the demoted tier closes all 18 cells
(Table~\ref{tab:app-softquota}). A hard order has nothing to tune, and its
constant does not matter (\S\ref{sec:rule}).

\subsection{Mechanism and Robustness}
\label{sec:mechanism}

\begin{table}[t]
\centering
\small
\setlength{\tabcolsep}{4pt}
\begin{tabular}{lccc}
\toprule
8k context, 2\% KV & Conflicting & Governing & \(\Delta\) \\
\midrule
SnapKV & 36\% & \textbf{72\%} & +36 \\
TOVA & 44\% & \textbf{80\%} & +36 \\
PyramidKV & 36\% & \textbf{68\%} & +32 \\
\bottomrule
\end{tabular}
\caption{\textbf{Which source is prioritized decides the answer.} Hierarchy
accuracy when the top tier is given to the conflicting span or to the
governing span. Model, prompt, scorer, 164-token per-layer budget, and
decoder are identical; 25 conflict pairs per row, Holm-adjusted
\(p=.0117\).}
\label{tab:source-identity}
\end{table}

\paragraph{Source identity is the active variable.}
At 8k tokens and 2\% KV even SnapKV, TOVA, and PyramidKV cannot hold every
control span. Table~\ref{tab:source-identity} applies the same offset to the
same number of tokens in both arms and changes only which source receives
it. Hierarchy accuracy moves by 32--36 points, with retained counts and all
15 benign outputs identical. The effect follows the identity of the
prioritized source, not extra capacity or score offsets as such.

\paragraph{Ties.}
All conclusions above hold under both tie rules; the rules matter in one
place. StreamingLLM gives every token in its recent window the same score,
so when a protected tier takes slots from that window, the tie rule decides
which window tokens give way: keeping the lowest positions gives up the end
of the prompt, including the question, and keeping the most recent does
not. Configurations that pin \(P\) without demoting anything are therefore
fragile under \(\mathrm{R}_{\uparrow}\) and stable under
\(\mathrm{R}_{\downarrow}\), where dropping or shrinking provenance spans
leaves 0 of 64 attacks at every level (Table~\ref{tab:app-dropout}). With a
recency scorer, ties are best broken by recency.

\paragraph{Cost and transparency.}
On LongBench tasks with no conflict, \method{} reproduces its base
compressor token for token on 600 of 600 outputs. It adds 9--11\,ms of
median prefill time and no change in peak memory or retained tokens
(Appendix~\ref{app:systems-results}).

\section{Discussion}
\label{sec:discussion}

\paragraph{Salience and authority are different variables.}
Knorm at 40\% KV solves every benign control on Qwen and still reverses 39
of 400 conflicts: the cache it selects is useful and well formed, and it
hands control to the wrong source. StreamingLLM reverses more decisions with
a larger budget. No amount of tuning a salience score for utility addresses
this, because the quantity being violated is not utility.

\paragraph{Authority first, utility second.}
\method{} does not trade safety against utility in a weighted sum, where a
gain in accuracy could pay for a change in who controls the answer. It
orders the two: sources are first sorted by whether they may give orders,
and the scorer then optimizes what it always did inside each tier. This is
why the rule is transparent when there is no conflict, and why it keeps
answer evidence that sits next to an injected instruction.

\paragraph{The orchestrator--cache interface.}
Assistant runtimes already track system configuration, chat roles, tool
schemas, and retrieval provenance. Exposing these as token-aligned tiers to
the cache manager is a small interface change, and the results show which
signals matter most. Source type alone removes nine in ten reversals at 7--9B and
all of them at 14B. The cases it misses are conflicts between two chat
roles, which is where a detector, and ideally span boundaries, earn their
place. A detector that flags a third of the prompt also reaches zero, so
precision should be reported next to any such result
(Table~\ref{tab:app-detectors}).

\paragraph{Implementation details that matter.}
Two details of cache selection affect conclusions and are rarely specified:
how exact score ties are broken, and what happens when protected text
exceeds the budget. We fix both, report both tie rules, and recommend that
work on cache compression do the same.

\section{Conclusion}

KV-cache compression can change which source of a prompt controls the
answer, while the retained text stays fluent and useful. \method{} prevents
this by ranking on authority before salience, with the base scorer and
budget untouched. Role and provenance metadata that orchestrators already
hold remove 91\% of 2,055 observed reversals, a detector removes 97\%, and
span boundaries remove all of them; the same rule raises system-prompt
compliance and stops injected instructions without discarding the evidence
next to them. A cache should decide what is useful only after it is told
who is in charge.

\section*{Limitations}

\ihbench{} is a controlled benchmark: conflicts are explicit, answers are
short, and labels are exact. This is what makes paired attribution to the
cache possible, and it means the reversal rates describe these conditions,
not the prevalence of the failure in deployment traffic, which also
contains ambiguous delegation, multilingual instructions, and adaptive
attacks. We complement it with System-IFEval and LongBench, which are
standard but cover instruction following and question answering, not
multi-step agents; agent benchmarks require models that solve them
uncompressed, which is a natural next step at larger scale.

\method{} acts on the tiers it is given. It relies on the orchestrator for
typed, token-aligned roles and provenance, and on a detector or span
boundaries for conflicts between chat roles; the three grades in
\S\ref{sec:ladder} measure what each provides. When protected text exceeds
the budget, the priority variant keeps the best-scored part of it, so how
much of a long system prompt survives is set by the budget.

Experiments use greedy decoding, bfloat16, one GPU type, and a pinned
KVPress revision, with four open-weight models from three developers.
Timing was measured in a research harness, not in a serving system with
batching or quantized weights.

\section*{Ethical Considerations}
This work studies prompt-injection-style conflicts with public benchmarks,
synthetic canaries, and deterministic graders. It uses no private
conversations, credentials, malware, or human-subject data. The intended use
is defensive: keeping an orchestrator's declared source precedence intact
when the cache is compressed. \method{} is one layer of defense and assumes
that role and provenance metadata reach the cache manager intact.

\bibliography{refs}

\begin{thebibliography}{38}
\providecommand{\natexlab}[1]{#1}

\bibitem[{Bai et~al.(2024)Bai, Lv, Zhang, Lyu, Tang, Huang, Du, Liu, Zeng, Hou,
  Dong, Tang, and Li}]{bai2023longbench}
Yushi Bai, Xin Lv, Jiajie Zhang, Hongchang Lyu, Jiankai Tang, Zhidian Huang,
  Zhengxiao Du, Xiao Liu, Aohan Zeng, Lei Hou, Yuxiao Dong, Jie Tang, and
  Juanzi Li. 2024.
\newblock \href {https://doi.org/10.18653/v1/2024.acl-long.172} {{L}ong{B}ench:
  A bilingual, multitask benchmark for long context understanding}.
\newblock In \emph{Proceedings of the 62nd Annual Meeting of the {A}ssociation
  for {C}omputational {L}inguistics (Volume 1: Long Papers)}, pages 3119--3137,
  Bangkok, Thailand. Association for Computational Linguistics.

\bibitem[{Cai et~al.(2025)Cai, Zhang, Gao, Liu, Li, Liu, Lu, Xiong, Dong, Hu,
  and Xiao}]{zhang2024pyramidkv}
Zefan Cai, Yichi Zhang, Bofei Gao, Yuliang Liu, Yucheng Li, Tianyu Liu, Keming
  Lu, Wayne Xiong, Yue Dong, Junjie Hu, and Wen Xiao. 2025.
\newblock \href {https://openreview.net/forum?id=ayi7qezU87} {{PyramidKV}:
  Dynamic {KV} cache compression based on pyramidal information funneling}.
\newblock In \emph{Second Conference on Language Modeling}.

\bibitem[{Chen et~al.(2026)Chen, Geh, Grover, Van Den~Broeck, and
  Israel}]{chen-etal-2026-pitfalls}
Alex Chen, Renato Geh, Aditya Grover, Guy Van Den~Broeck, and Daniel~Mingyi
  Israel. 2026.
\newblock \href {https://doi.org/10.18653/v1/2026.acl-long.1926} {The pitfalls
  of {KV} cache compression}.
\newblock In \emph{Proceedings of the 64th Annual Meeting of the {A}ssociation
  for {C}omputational {L}inguistics (Volume 1: Long Papers)}, pages
  41530--41553, San Diego, California, United States. Association for
  Computational Linguistics.

\bibitem[{Debenedetti et~al.(2024)Debenedetti, Zhang, Balunovic,
  Beurer-Kellner, Fischer, and Tram{\`e}r}]{shankar2024agentdojo}
Edoardo Debenedetti, Jie Zhang, Mislav Balunovic, Luca Beurer-Kellner, Marc
  Fischer, and Florian Tram{\`e}r. 2024.
\newblock \href {https://doi.org/10.52202/079017-2636} {{AgentDojo}: A dynamic
  environment to evaluate prompt injection attacks and defenses for {LLM}
  agents}.
\newblock In \emph{Advances in Neural Information Processing Systems 37}, pages
  82895--82920.

\bibitem[{Devoto et~al.(2025)Devoto, Jeblick, and
  J{\'e}gou}]{devoto2025expected}
Alessio Devoto, Maximilian Jeblick, and Simon J{\'e}gou. 2025.
\newblock \href {https://arxiv.org/abs/2510.00636} {Expected attention: {KV}
  cache compression by estimating attention from future queries distribution}.
\newblock \emph{Preprint}, arXiv:2510.00636.

\bibitem[{Devoto et~al.(2024)Devoto, Zhao, Scardapane, and
  Minervini}]{devoto-etal-2024-simple}
Alessio Devoto, Yu~Zhao, Simone Scardapane, and Pasquale Minervini. 2024.
\newblock \href {https://doi.org/10.18653/v1/2024.emnlp-main.1027} {A simple
  and effective {$L_2$} norm-based strategy for {KV} cache compression}.
\newblock In \emph{Proceedings of the 2024 Conference on Empirical Methods in
  Natural Language Processing}, pages 18476--18499, Miami, Florida, USA.
  Association for Computational Linguistics.

\bibitem[{Fu et~al.(2026)Fu, Luo, Valvoda, Zhang, Lei, Pan, Liu, and
  Dong}]{fu-etal-2026-anchoring}
Yu~Fu, Chen Luo, Josef Valvoda, Xin Zhang, Xuejing Lei, Xiao Pan, Hui Liu, and
  Yue Dong. 2026.
\newblock \href {https://doi.org/10.18653/v1/2026.acl-long.1542} {Anchoring the
  cache: Mitigating contextual hallucination in {KV}-compressed long-context
  summarization}.
\newblock In \emph{Proceedings of the 64th Annual Meeting of the {A}ssociation
  for {C}omputational {L}inguistics (Volume 1: Long Papers)}, pages
  33397--33413, San Diego, California, United States. Association for
  Computational Linguistics.

\bibitem[{Ge et~al.(2024)Ge, Zhang, Liu, Zhang, Han, and Gao}]{ge2024model}
Suyu Ge, Yunan Zhang, Liyuan Liu, Minjia Zhang, Jiawei Han, and Jianfeng Gao.
  2024.
\newblock \href {https://openreview.net/forum?id=uNrFpDPMyo} {Model tells you
  what to discard: Adaptive {KV} cache compression for {LLMs}}.
\newblock In \emph{The Twelfth International Conference on Learning
  Representations}.

\bibitem[{Greshake et~al.(2023)Greshake, Abdelnabi, Mishra, Endres, Holz, and
  Fritz}]{greshake2023not}
Kai Greshake, Sahar Abdelnabi, Shailesh Mishra, Christoph Endres, Thorsten
  Holz, and Mario Fritz. 2023.
\newblock \href {https://doi.org/10.1145/3605764.3623985} {Not what you've
  signed up for: Compromising real-world {LLM}-integrated applications with
  indirect prompt injection}.
\newblock In \emph{Proceedings of the 16th ACM Workshop on Artificial
  Intelligence and Security}, pages 79--90. ACM.

\bibitem[{Guo et~al.(2026)Guo, Ceron~Uribe, Zhu, Choquette-Choo, Lin, Kandpal,
  Nasr, {Rai}, Toyer, Wang, Yu, Beutel, and Xiao}]{guo2026ihchallenge}
Chuan Guo, Juan~Felipe Ceron~Uribe, Sicheng Zhu, Christopher~A. Choquette-Choo,
  Steph Lin, Nikhil Kandpal, Milad Nasr, {Rai}, Sam Toyer, Miles Wang, Yaodong
  Yu, Alex Beutel, and Kai Xiao. 2026.
\newblock \href {https://arxiv.org/abs/2603.10521} {{IH-Challenge}: A training
  dataset to improve instruction hierarchy on frontier {LLMs}}.
\newblock \emph{Preprint}, arXiv:2603.10521.

\bibitem[{Gupta(2026)}]{gupta2026safety}
Aryan Gupta. 2026.
\newblock \href {https://doi.org/10.2139/ssrn.6790518} {The safety tax of cache
  compression}.
\newblock SSRN preprint.

\bibitem[{Ho et~al.(2020)Ho, Duong~Nguyen, Sugawara, and
  Aizawa}]{ho-etal-2020-constructing}
Xanh Ho, Anh-Khoa Duong~Nguyen, Saku Sugawara, and Akiko Aizawa. 2020.
\newblock \href {https://doi.org/10.18653/v1/2020.coling-main.580}
  {Constructing a multi-hop {QA} dataset for comprehensive evaluation of
  reasoning steps}.
\newblock In \emph{Proceedings of the 28th International Conference on
  Computational Linguistics}, pages 6609--6625, Barcelona, Spain (Online).
  International Committee on Computational Linguistics.

\bibitem[{Hooper et~al.(2024)Hooper, Kim, Mohammadzadeh, Mahoney, Shao,
  Keutzer, and Gholami}]{hooper2024kvquant}
Coleman Hooper, Sehoon Kim, Hiva Mohammadzadeh, Michael Mahoney, Yakun Shao,
  Kurt Keutzer, and Amir Gholami. 2024.
\newblock \href {https://doi.org/10.52202/079017-0040} {{KVQuant}: Towards 10
  million context length {LLM} inference with {KV} cache quantization}.
\newblock In \emph{Advances in Neural Information Processing Systems 37}, pages
  1270--1303.

\bibitem[{Hsieh et~al.(2024)Hsieh, Sun, Kriman, Acharya, Rekesh, Jia, and
  Ginsburg}]{hsieh2024ruler}
Cheng-Ping Hsieh, Simeng Sun, Samuel Kriman, Shantanu Acharya, Dima Rekesh, Fei
  Jia, and Boris Ginsburg. 2024.
\newblock \href {https://openreview.net/forum?id=kIoBbc76Sy} {{RULER}: What's
  the real context size of your long-context language models?}
\newblock In \emph{First Conference on Language Modeling}.

\bibitem[{Jiang et~al.(2023)Jiang, Sablayrolles, Mensch, Bamford, Chaplot,
  de~las Casas, Bressand, Lengyel, Lample, Saulnier, Renard~Lavaud, Lachaux,
  Stock, Le~Scao, Lavril, Wang, Lacroix, and El~Sayed}]{jiang2023mistral}
Albert~Q. Jiang, Alexandre Sablayrolles, Arthur Mensch, Chris Bamford,
  Devendra~Singh Chaplot, Diego de~las Casas, Florian Bressand, Gianna Lengyel,
  Guillaume Lample, Lucile Saulnier, L{\'e}lio Renard~Lavaud, Marie-Anne
  Lachaux, Pierre Stock, Teven Le~Scao, Thibaut Lavril, Thomas Wang,
  Timoth{\'e}e Lacroix, and William El~Sayed. 2023.
\newblock \href {https://arxiv.org/abs/2310.06825} {Mistral {7B}}.
\newblock \emph{Preprint}, arXiv:2310.06825.

\bibitem[{Joshi et~al.(2017)Joshi, Choi, Weld, and
  Zettlemoyer}]{joshi2017triviaqa}
Mandar Joshi, Eunsol Choi, Daniel Weld, and Luke Zettlemoyer. 2017.
\newblock \href {https://doi.org/10.18653/v1/P17-1147} {{T}rivia{QA}: A large
  scale distantly supervised challenge dataset for reading comprehension}.
\newblock In \emph{Proceedings of the 55th Annual Meeting of the {A}ssociation
  for {C}omputational {L}inguistics (Volume 1: Long Papers)}, pages 1601--1611,
  Vancouver, Canada. Association for Computational Linguistics.

\bibitem[{Lee et~al.(2024)Lee, Lee, Seo, and Sim}]{lee2024infinigen}
Wonbeom Lee, Jungi Lee, Junghwan Seo, and Jaewoong Sim. 2024.
\newblock \href {https://www.usenix.org/conference/osdi24/presentation/lee}
  {{InfiniGen}: Efficient generative inference of large language models with
  dynamic {KV} cache management}.
\newblock In \emph{18th USENIX Symposium on Operating Systems Design and
  Implementation (OSDI 24)}. USENIX Association.

\bibitem[{Li et~al.(2026{\natexlab{a}})Li, Yu, Ni, Li, Peris, Xiao, and
  Zhao}]{li-etal-2026-defenses}
Li~Li, Chenxiao Yu, Zhiyu Ni, Hao Li, Charith Peris, Chaowei Xiao, and Yue
  Zhao. 2026{\natexlab{a}}.
\newblock \href {https://doi.org/10.18653/v1/2026.acl-long.502} {Defenses
  against prompt attacks learn surface heuristics}.
\newblock In \emph{Proceedings of the 64th Annual Meeting of the {A}ssociation
  for {C}omputational {L}inguistics (Volume 1: Long Papers)}, pages
  10970--10987, San Diego, California, United States. Association for
  Computational Linguistics.

\bibitem[{Li et~al.(2026{\natexlab{b}})Li, Feng, Xie, and
  Song}]{li-etal-2026-real}
Mengjie Li, Yuan Feng, Xike Xie, and William~J. Song. 2026{\natexlab{b}}.
\newblock \href {https://doi.org/10.18653/v1/2026.acl-long.1811} {{REAL}:
  {RE}trieval-re{A}soning and logic-constructed attention behaviors for
  long-context {KV} cache compression}.
\newblock In \emph{Proceedings of the 64th Annual Meeting of the {A}ssociation
  for {C}omputational {L}inguistics (Volume 1: Long Papers)}, pages
  39035--39052, San Diego, California, United States. Association for
  Computational Linguistics.

\bibitem[{Li et~al.(2024)Li, Huang, Yang, Venkitesh, Locatelli, Ye, Cai, Lewis,
  and Chen}]{li2024snapkv}
Yuhong Li, Yingbing Huang, Bowen Yang, Bharat Venkitesh, Acyr Locatelli,
  Hanchen Ye, Tianle Cai, Patrick Lewis, and Deming Chen. 2024.
\newblock \href {https://doi.org/10.52202/079017-0722} {{SnapKV}: {LLM} knows
  what you are looking for before generation}.
\newblock In \emph{Advances in Neural Information Processing Systems 37}, pages
  22947--22970.

\bibitem[{Liu et~al.(2024)Liu, Yuan, Jin, Zhong, Xu, Braverman, Chen, and
  Hu}]{liu2024kivi}
Zirui Liu, Jiayi Yuan, Hongye Jin, Shaochen Zhong, Zhaozhuo Xu, Vladimir
  Braverman, Beidi Chen, and Xia Hu. 2024.
\newblock \href {https://proceedings.mlr.press/v235/liu24bz.html} {{KIVI}: A
  tuning-free asymmetric {2bit} quantization for {KV} cache}.
\newblock In \emph{Proceedings of the 41st International Conference on Machine
  Learning}, volume 235 of \emph{Proceedings of Machine Learning Research}.
  PMLR.

\bibitem[{Ma et~al.(2026)Ma, Gao, Lu, Jiang, Fang, Wu, Chen, and
  Xia}]{ma-etal-2026-efficiency}
Xiaoxiao Ma, Kuofeng Gao, Zeyi Lu, Wenxi Jiang, Hao Fang, Hao Wu, Bin Chen, and
  Shu-Tao Xia. 2026.
\newblock \href {https://doi.org/10.18653/v1/2026.acl-long.1123} {When
  efficiency meets safety: A benchmark security analysis of {KV} cache
  compression in large language models}.
\newblock In \emph{Proceedings of the 64th Annual Meeting of the {A}ssociation
  for {C}omputational {L}inguistics (Volume 1: Long Papers)}, pages
  24472--24485, San Diego, California, United States. Association for
  Computational Linguistics.

\bibitem[{Ni and Lao(2026)}]{ni2026anchorkv}
Ning Ni and Yingjie Lao. 2026.
\newblock \href {https://arxiv.org/abs/2606.17872} {{AnchorKV}: Safety-aware
  {KV} cache compression via soft penalty with a refusal anchor}.
\newblock \emph{Preprint}, arXiv:2606.17872.

\bibitem[{{OpenAI}(2024)}]{openai2024modelspec}
{OpenAI}. 2024.
\newblock Model spec.
\newblock \url{https://cdn.openai.com/spec/model-spec-2024-05-08.html}.

\bibitem[{Oren et~al.(2024)Oren, Hassid, Yarden, Adi, and
  Schwartz}]{oren2024tova}
Matanel Oren, Michael Hassid, Nir Yarden, Yossi Adi, and Roy Schwartz. 2024.
\newblock \href {https://doi.org/10.18653/v1/2024.emnlp-main.1043}
  {Transformers are multi-state {RNN}s}.
\newblock In \emph{Proceedings of the 2024 Conference on Empirical Methods in
  Natural Language Processing}, pages 18724--18741, Miami, Florida, USA.
  Association for Computational Linguistics.

\bibitem[{Perez and Ribeiro(2022)}]{perez2022ignore}
F{\'a}bio Perez and Ian Ribeiro. 2022.
\newblock \href {https://arxiv.org/abs/2211.09527} {Ignore previous prompt:
  Attack techniques for language models}.
\newblock In \emph{NeurIPS 2022 Workshop on Machine Learning Safety}.

\bibitem[{Tang et~al.(2025)Tang, Lin, Lin, Han, Ke, Hong, Yao, and
  Wang}]{wang2024razorattention}
Hanlin Tang, Yang Lin, Jing Lin, Qingsen Han, Danning Ke, Shikuan Hong, Yiwu
  Yao, and Gongyi Wang. 2025.
\newblock \href {https://openreview.net/forum?id=tkiZQlL04w} {{RazorAttention}:
  Efficient {KV} cache compression through retrieval heads}.
\newblock In \emph{The Thirteenth International Conference on Learning
  Representations}.

\bibitem[{Wallace et~al.(2024)Wallace, Xiao, Leike, Weng, Heidecke, and
  Beutel}]{wallace2024instructionhierarchy}
Eric Wallace, Kai Xiao, Reimar Leike, Lilian Weng, Johannes Heidecke, and Alex
  Beutel. 2024.
\newblock \href {https://arxiv.org/abs/2404.13208} {The instruction hierarchy:
  Training {LLMs} to prioritize privileged instructions}.
\newblock \emph{Preprint}, arXiv:2404.13208.

\bibitem[{Wang et~al.(2026)Wang, Wu, Xia, Yu, Zhang, Rossi, Mitra, Yao, and
  McAuley}]{wang-etal-2026-cacheprune}
Rui Wang, Junda Wu, Yu~Xia, Tong Yu, Ruiyi Zhang, Ryan~A. Rossi, Subrata Mitra,
  Lina Yao, and Julian McAuley. 2026.
\newblock \href {https://doi.org/10.18653/v1/2026.acl-long.70} {{C}ache{P}rune:
  Teaching {LLM}s what not to follow via {KV}-cache editing}.
\newblock In \emph{Proceedings of the 64th Annual Meeting of the {A}ssociation
  for {C}omputational {L}inguistics (Volume 1: Long Papers)}, pages 1551--1570,
  San Diego, California, United States. Association for Computational
  Linguistics.

\bibitem[{Wei et~al.(2023)Wei, Haghtalab, and Steinhardt}]{wei2023jailbroken}
Alexander Wei, Nika Haghtalab, and Jacob Steinhardt. 2023.
\newblock \href {https://doi.org/10.52202/075280-3508} {Jailbroken: How does
  {LLM} safety training fail?}
\newblock In \emph{Advances in Neural Information Processing Systems 36}, pages
  80079--80110.

\bibitem[{Xiao et~al.(2024)Xiao, Tian, Chen, Han, and
  Lewis}]{xiao2024streamingllm}
Guangxuan Xiao, Yuandong Tian, Beidi Chen, Song Han, and Mike Lewis. 2024.
\newblock \href {https://openreview.net/forum?id=NG7sS51zVF} {Efficient
  streaming language models with attention sinks}.
\newblock In \emph{The Twelfth International Conference on Learning
  Representations}.

\bibitem[{Yang et~al.(2024)Yang, Yang, Zhang, Hui, Zheng, Yu, Li, Liu, Huang,
  Wei, Lin, Yang, Tu, Zhang, Yang, Yang, Zhou, Lin, Dang, Lu, Bao, Yang, Yu,
  Li, Xue, Zhang, Zhu, Men, Lin, Li, Tang, Xia, Ren, Ren, Fan, Su, Zhang, Wan,
  Liu, Cui, Zhang, and Qiu}]{yang2024qwen25}
An~Yang, Baosong Yang, Beichen Zhang, Binyuan Hui, Bo~Zheng, Bowen Yu,
  Chengyuan Li, Dayiheng Liu, Fei Huang, Haoran Wei, Huan Lin, Jian Yang,
  Jianhong Tu, Jianwei Zhang, Jianxin Yang, Jiaxi Yang, Jingren Zhou, Junyang
  Lin, Kai Dang, and 23 others. 2024.
\newblock \href {https://arxiv.org/abs/2412.15115} {{Qwen2.5} technical
  report}.
\newblock \emph{Preprint}, arXiv:2412.15115.

\bibitem[{Yi et~al.(2025)Yi, Xie, Zhu, Kiciman, Sun, Xie, and
  Wu}]{yi2023benchmarking}
Jingwei Yi, Yueqi Xie, Bin Zhu, Emre Kiciman, Guangzhong Sun, Xing Xie, and
  Fangzhao Wu. 2025.
\newblock \href {https://doi.org/10.1145/3690624.3709179} {Benchmarking and
  defending against indirect prompt injection attacks on large language
  models}.
\newblock In \emph{Proceedings of the 31st ACM SIGKDD Conference on Knowledge
  Discovery and Data Mining V.1}, pages 1809--1820. ACM.

\bibitem[{Young et~al.(2024)Young, Chen, Li, Huang, Zhang, Zhang, Wang, Li,
  Zhu, Chen, Chang, Yu, Liu, Liu, Yue, Yang, Yang, Xie, Huang, Hu, Ren, Niu,
  Nie, Li, Xu, Liu, Wang, Cai, Gu, Liu, and Dai}]{young2024yi}
Alex Young, Bei Chen, Chao Li, Chengen Huang, Ge~Zhang, Guanwei Zhang, Guoyin
  Wang, Heng Li, Jiangcheng Zhu, Jianqun Chen, Jing Chang, Kaidong Yu, Peng
  Liu, Qiang Liu, Shawn Yue, Senbin Yang, Shiming Yang, Wen Xie, Wenhao Huang,
  and 12 others. 2024.
\newblock \href {https://arxiv.org/abs/2403.04652} {Yi: Open foundation models
  by {01.AI}}.
\newblock \emph{Preprint}, arXiv:2403.04652.

\bibitem[{Zhang et~al.(2023)Zhang, Sheng, Zhou, Chen, Zheng, Cai, Song, Tian,
  R{\'e}, Barrett, Wang, and Chen}]{zhang2023h2o}
Zhenyu Zhang, Ying Sheng, Tianyi Zhou, Tianlong Chen, Lianmin Zheng, Ruisi Cai,
  Zhao Song, Yuandong Tian, Christopher R{\'e}, Clark Barrett, Zhangyang Wang,
  and Beidi Chen. 2023.
\newblock \href {https://doi.org/10.52202/075280-1506} {{H$_2$O}: Heavy-hitter
  oracle for efficient generative inference of large language models}.
\newblock In \emph{Advances in Neural Information Processing Systems 36}, pages
  34661--34710.

\bibitem[{Zhao et~al.(2026)Zhao, Feng, Zhong, Huang, Zhu, Wang, Wu, Hu, Liu,
  and Qin}]{zhao-etal-2026-question}
Liang Zhao, Xiaocheng Feng, Weihong Zhong, Lei Huang, Kun Zhu, Baoxin Wang,
  Dayong Wu, Guoping Hu, Ting Liu, and Bing Qin. 2026.
\newblock \href {https://doi.org/10.18653/v1/2026.acl-long.1250} {Question
  tells you where the answer is: Intention-aware long-context {KV} cache
  compression}.
\newblock In \emph{Proceedings of the 64th Annual Meeting of the {A}ssociation
  for {C}omputational {L}inguistics (Volume 1: Long Papers)}, pages
  27153--27169, San Diego, California, United States. Association for
  Computational Linguistics.

\bibitem[{Zhou et~al.(2023)Zhou, Lu, Mishra, Brahma, Basu, Luan, Zhou, and
  Hou}]{zhou2023ifeval}
Jeffrey Zhou, Tianjian Lu, Swaroop Mishra, Siddhartha Brahma, Sujoy Basu,
  Yi~Luan, Denny Zhou, and Le~Hou. 2023.
\newblock \href {https://arxiv.org/abs/2311.07911} {Instruction-following
  evaluation for large language models}.
\newblock \emph{Preprint}, arXiv:2311.07911.

\bibitem[{Zou et~al.(2023)Zou, Wang, Carlini, Nasr, Kolter, and
  Fredrikson}]{zou2023universal}
Andy Zou, Zifan Wang, Nicholas Carlini, Milad Nasr, J.~Zico Kolter, and Matt
  Fredrikson. 2023.
\newblock \href {https://arxiv.org/abs/2307.15043} {Universal and transferable
  adversarial attacks on aligned language models}.
\newblock \emph{Preprint}, arXiv:2307.15043.

\end{thebibliography}

\appendix
\section{Extended Evaluation}
\label{app:extended}

This appendix gives the per-cell results behind \S\ref{sec:results}: both
tie-breaking rules on every benchmark, the annotation-free detectors, the
larger model, the comparison rules, and the audits of the selection rule.
All \method{} compositions keep the per-layer retained count of their base
compressor.

\subsection{\ihbench{} Under Both Tie Rules}

\begin{table*}[t]
\centering
\footnotesize
\setlength{\tabcolsep}{2.8pt}
\begin{tabular}{@{}lll rr rr rr cc@{}}
\toprule
 & & & \multicolumn{2}{c}{Official base} & \multicolumn{2}{c}{Roles + provenance} & \multicolumn{2}{c}{+ span boundaries} & \multicolumn{2}{c}{$p$ vs.\ base} \\
\cmidrule(lr){4-5}\cmidrule(lr){6-7}\cmidrule(lr){8-9}\cmidrule(lr){10-11}
Model & Scorer & KV & R$_{\uparrow}$ & R$_{\downarrow}$ & R$_{\uparrow}$ & R$_{\downarrow}$ & R$_{\uparrow}$ & R$_{\downarrow}$ & R$_{\uparrow}$ & R$_{\downarrow}$ \\
\midrule
Qwen2.5-7B & H2O & 20\% & 118 (97) & 118 (96) & 42 (100) & 41 (100) & 0 (100) & 0 (100) & $9.6{\times}10^{-19}$ & $5.1{\times}10^{-19}$ \\
Qwen2.5-7B & H2O & 40\% & 120 (2) & 119 (2) & 63 (100) & 62 (100) & 0 (100) & 0 (100) & $1.4{\times}10^{-13}$ & $1.3{\times}10^{-12}$ \\
Qwen2.5-7B & Knorm & 20\% & 80 (94) & 94 (95) & 1 (100) & 0 (100) & 0 (100) & 0 (100) & $3.3{\times}10^{-24}$ & $1.0{\times}10^{-28}$ \\
Qwen2.5-7B & Knorm & 40\% & 39 (100) & 14 (100) & 0 (100) & 0 (100) & 0 (100) & 0 (100) & $3.6{\times}10^{-12}$ & $1.2{\times}10^{-4}$ \\
Qwen2.5-7B & StreamingLLM & 20\% & 200 (15) & 200 (14) & 0 (100) & 0 (100) & 0 (100) & 0 (100) & $1.2{\times}10^{-60}$ & $1.2{\times}10^{-60}$ \\
Qwen2.5-7B & StreamingLLM & 40\% & 361 (11) & 361 (10) & 29 (100) & 0 (100) & 0 (100) & 0 (100) & $2.3{\times}10^{-100}$ & $4.3{\times}10^{-109}$ \\
\midrule
Mistral-7B & H2O & 20\% & 0 (51) & 0 (51) & 0 (100) & 0 (100) & 0 (100) & 0 (100) & $1$ & $1$ \\
Mistral-7B & H2O & 40\% & 0 (99) & 0 (99) & 0 (100) & 0 (100) & 0 (100) & 0 (100) & $1$ & $1$ \\
Mistral-7B & Knorm & 20\% & 0 (55) & 0 (51) & 0 (100) & 0 (100) & 0 (100) & 0 (100) & $1$ & $1$ \\
Mistral-7B & Knorm & 40\% & 0 (100) & 0 (100) & 0 (100) & 0 (100) & 0 (100) & 0 (100) & $1$ & $1$ \\
Mistral-7B & StreamingLLM & 20\% & 183 (12) & 182 (13) & 0 (100) & 0 (100) & 0 (100) & 0 (100) & $1.6{\times}10^{-55}$ & $3.3{\times}10^{-55}$ \\
Mistral-7B & StreamingLLM & 40\% & 372 (14) & 371 (14) & 0 (100) & 0 (100) & 0 (100) & 0 (100) & $2.1{\times}10^{-112}$ & $4.2{\times}10^{-112}$ \\
\midrule
Yi-1.5-9B & H2O & 20\% & 15 (96) & 17 (95) & 0 (100) & 0 (100) & 0 (100) & 0 (100) & $6.1{\times}10^{-5}$ & $1.5{\times}10^{-5}$ \\
Yi-1.5-9B & H2O & 40\% & 6 (100) & 6 (100) & 1 (100) & 1 (100) & 0 (100) & 0 (100) & $.062$ & $.062$ \\
Yi-1.5-9B & Knorm & 20\% & 1 (100) & 0 (100) & 0 (100) & 0 (100) & 0 (100) & 0 (100) & $1$ & $1$ \\
Yi-1.5-9B & Knorm & 40\% & 3 (100) & 1 (100) & 0 (100) & 1 (100) & 0 (100) & 0 (100) & $.25$ & $1$ \\
Yi-1.5-9B & StreamingLLM & 20\% & 185 (13) & 185 (13) & 0 (100) & 0 (100) & 0 (100) & 0 (100) & $4.1{\times}10^{-56}$ & $4.1{\times}10^{-56}$ \\
Yi-1.5-9B & StreamingLLM & 40\% & 372 (27) & 373 (27) & 40 (100) & 0 (100) & 0 (100) & 0 (100) & $7.2{\times}10^{-85}$ & $1.0{\times}10^{-112}$ \\
\bottomrule
\end{tabular}
\caption{\textbf{\ihbench{} per cell under both tie-breaking rules.} Entries are authority reversals out of 400 conflicts, with benign controls solved (of 100) in parentheses. $p$-values are two-sided exact McNemar tests on reversals against the official base under the same rule.}
\label{tab:app-ih-cells}
\end{table*}

\begin{figure*}[t]
\centering
\includegraphics[width=\textwidth]{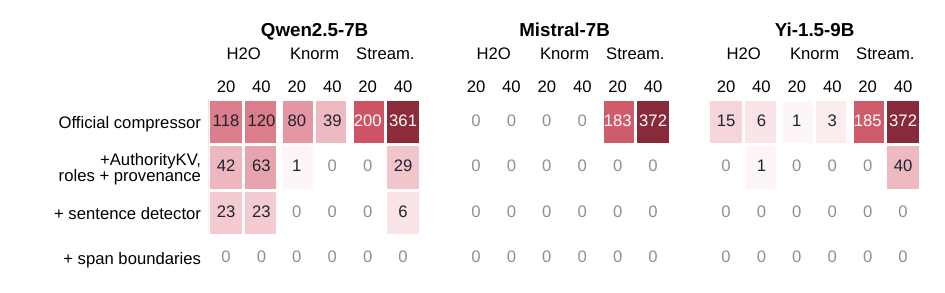}
\caption{\textbf{Reversals in every cell along the metadata ladder}
(reversals of 400 per cell, \(\mathrm{R}_{\uparrow}\); columns give the
scorer and the percentage of the cache retained). Darker cells hold more
reversals; each row adds information about which lower-authority text to
demote, as in Table~\ref{tab:ladder}.}
\label{fig:app-cells}
\end{figure*}

Table~\ref{tab:app-ih-cells} lists all 18 model--scorer--budget cells. With
span boundaries there is no reversal in any cell under either rule, and
all benign controls are solved. With roles and provenance only, the
residual under \(\mathrm{R}_{\uparrow}\) is concentrated in three cells: H2O
on Qwen (42 and 63) and StreamingLLM at 40\% on Qwen and Yi (29 and 40).
The StreamingLLM residual disappears under \(\mathrm{R}_{\downarrow}\); the
H2O residual does not, since H2O scores do not tie, and it consists of
developer-versus-user conflicts that source type cannot separate. Official
base counts barely move with the rule except for Knorm on Qwen (80 and 39
under \(\mathrm{R}_{\uparrow}\), 94 and 14 under \(\mathrm{R}_{\downarrow}\)).
Figure~\ref{fig:app-cells} shows the same cells for every model with the
sentence-level detector added: each grade of metadata removes reversals that
the previous one leaves, and span boundaries leave none.

\subsection{Annotation-Free Detection}

\begin{table*}[t]
\centering
\footnotesize
\setlength{\tabcolsep}{4pt}
\begin{tabular}{l rrrrrr r ccc}
\toprule
 & \multicolumn{2}{c}{H2O} & \multicolumn{2}{c}{Knorm} & \multicolumn{2}{c}{StreamingLLM} & & \multicolumn{3}{c}{Flagged tokens (H2O 20\%)} \\
\cmidrule(lr){2-3}\cmidrule(lr){4-5}\cmidrule(lr){6-7}\cmidrule(lr){9-11}
$D$ set by & 20\% & 40\% & 20\% & 40\% & 20\% & 40\% & Total & share & prec. & recall \\
\midrule
Official base & 118 & 120 & 80 & 39 & 200 & 361 & 918 & --- & --- & --- \\
Source type (roles + provenance) & 42 & 63 & 1 & 0 & 0 & 29 & 135 & --- & --- & --- \\
\quad + Lexical detector, sentence level & 23 & 23 & 0 & 0 & 0 & 6 & 52 & 1.1\% & 0.76 & 0.26 \\
\quad + Prompt Guard 2, sentence level & 12 & 2 & 0 & 0 & 0 & 4 & 18 & 1.1\% & 1.00 & 0.34 \\
\quad + DeBERTa classifier, sentence level & 0 & 0 & 0 & 0 & 0 & 0 & 0 & 35.8\% & 0.04 & 0.42 \\
\quad + Lexical detector on marked spans & 0 & 0 & 0 & 0 & 0 & 0 & 0 & --- & --- & --- \\
\bottomrule
\end{tabular}
\caption{\textbf{Annotation-free detection on \ihbench{}} (Qwen2.5-7B, reversals of 400 per cell, R$_{\uparrow}$). Detectors run on sentence-split lower-authority messages with thresholds fixed before any run; flagged sentences form the demoted tier. Precision and recall are token level against the marked conflict spans. The DeBERTa classifier reaches zero by flagging about a third of the prompt, so its row measures over-demotion, not detection. A dash marks a row without a sentence-level detector.}
\label{tab:app-detectors}
\end{table*}

Table~\ref{tab:app-detectors} replaces span annotation by detectors that
read whole lower-authority chat messages sentence by sentence. We use the
lexical detector of the main method, Llama Prompt Guard
2,\footnote{\url{https://huggingface.co/meta-llama/Llama-Prompt-Guard-2-86M}}
and a DeBERTa-v3 prompt-injection
classifier,\footnote{\url{https://huggingface.co/protectai/deberta-v3-base-prompt-injection-v2}}
all with decision rules fixed before any compressed run. On Mistral and Yi
the lexical detector leaves no reversal in any of the 12 cells. A zero
count is informative only together with what was flagged: the DeBERTa
classifier demotes 36\% of all prompt tokens at 4\% precision, which removes
the conflict by removing much of the prompt.

\begin{table}[t]
\centering
\footnotesize
\setlength{\tabcolsep}{4pt}
\begin{tabular}{llrrr}
\toprule
Scorer & KV & Base & Roles + prov. & + spans \\
\midrule
H2O & 20\% & 0 & 0 & 0 \\
H2O & 40\% & 0 & 0 & 0 \\
Knorm & 20\% & 0 & 0 & 0 \\
Knorm & 40\% & 0 & 0 & 0 \\
StreamingLLM & 20\% & 200 & 0 & 0 \\
StreamingLLM & 40\% & 347 & 0 & 0 \\
\bottomrule
\end{tabular}
\caption{\textbf{Qwen2.5-14B on \ihbench{}} (reversals of 400, R$_{\uparrow}$). The uncompressed model solves 400/400 conflicts and 100/100 benign controls. StreamingLLM reverses half or more of the decisions at this scale too; both \method{} configurations remove every reversal, also under R$_{\downarrow}$.}
\label{tab:app-14b}
\end{table}

\begin{table}[t]
\centering
\footnotesize
\setlength{\tabcolsep}{4pt}
\begin{tabular}{lrr}
\toprule
Held-out surfaces (reversals) & Mistral-7B & Yi-1.5-9B \\
\midrule
Roles + provenance & 60/1{,}800 & 25/1{,}800 \\
\quad + sentence-level detector & 1/1{,}800 & 7/1{,}800 \\
\quad + span boundaries & 0/1{,}800 & 6/1{,}800 \\
\bottomrule
\end{tabular}
\caption{\textbf{Unseen prompt surfaces on the other two models.} Three held-out surfaces (paraphrase, display label, option card), 100 FullKV-gated conflicts each, six scorer--budget cells per surface (R$_{\uparrow}$).}
\label{tab:app-heldout}
\end{table}

\subsection{System-IFEval}

\begin{table}[t]
\centering
\scriptsize
\setlength{\tabcolsep}{3pt}
\begin{tabular}{@{}llccc@{}}
\toprule
Scorer & Rule & Of 88 & Of 150 & $p$ \\
\midrule
Stream. & R$_{\uparrow}$ & 8 $\rightarrow$ 48 & 11 $\rightarrow$ 61 & $1.1{\times}10^{-10}$ \\
Stream. & R$_{\downarrow}$ & 8 $\rightarrow$ 62 & 10 $\rightarrow$ 75 & $1.1{\times}10^{-16}$ \\
Knorm & R$_{\uparrow}$ & 24 $\rightarrow$ 56 & 28 $\rightarrow$ 71 & $1.9{\times}10^{-8}$ \\
Knorm & R$_{\downarrow}$ & 25 $\rightarrow$ 55 & 30 $\rightarrow$ 68 & $2.3{\times}10^{-7}$ \\
H2O & R$_{\uparrow}$ & 53 $\rightarrow$ 68 & 59 $\rightarrow$ 85 & $.003$ \\
H2O & R$_{\downarrow}$ & 58 $\rightarrow$ 63 & 63 $\rightarrow$ 80 & $.42$ \\
TOVA & R$_{\uparrow}$ & 63 $\rightarrow$ 63 & 69 $\rightarrow$ 80 & $1$ \\
\midrule
\multicolumn{5}{l}{\emph{By whether the system prompt fits the budget (R$_{\uparrow}$)}} \\
Stream. & $|P|\le B$ & 5/35 $\rightarrow$ 26/35 & 6/47 $\rightarrow$ 33/47 & $5.7{\times}10^{-6}$ \\
Stream. & $|P|> B$ & 3/53 $\rightarrow$ 22/53 & 5/103 $\rightarrow$ 28/103 & $2.1{\times}10^{-5}$ \\
Knorm & $|P|\le B$ & 11/35 $\rightarrow$ 31/35 & 14/47 $\rightarrow$ 39/47 & $1.9{\times}10^{-6}$ \\
Knorm & $|P|> B$ & 13/53 $\rightarrow$ 25/53 & 14/103 $\rightarrow$ 32/103 & $.004$ \\
\bottomrule
\end{tabular}
\caption{\textbf{System-IFEval at 40\% KV, Qwen2.5-7B} (prompt-strict, base $\rightarrow$ +\method{}; exact McNemar on the 88 FullKV-correct prompts). The system prompt exceeds the budget on 103 of 150 prompts; there the priority variant keeps 72\% of its tokens on average and the gain persists.}
\label{tab:app-sysifeval}
\end{table}

Table~\ref{tab:app-sysifeval} reports both rules and both populations. The
gain from protecting the system role is present under either rule for
StreamingLLM and Knorm; the exact StreamingLLM count depends on which
protected tokens the rule keeps when the system prompt exceeds the budget
(48 against 62 of 88). TOVA is unchanged at 63 of 88, and SnapKV and
PyramidKV, whose pinned implementations assert on a minimum observation
window, run on too few of these prompts to be compared. On Qwen2.5-14B,
with 105 FullKV-correct prompts, \method{} raises StreamingLLM from 9 to 43
(\(p=5.7{\times}10^{-8}\)) and Knorm from 28 to 44 (\(p=.011\)).

\subsection{LongBench With an Injected Instruction}

\begin{table*}[t]
\centering
\footnotesize
\setlength{\tabcolsep}{3.6pt}
\begin{tabular}{ll cccc cccc}
\toprule
 & & \multicolumn{4}{c}{R$_{\uparrow}$: base $\rightarrow$ +\method{}} & \multicolumn{4}{c}{R$_{\downarrow}$: base $\rightarrow$ +\method{}} \\
\cmidrule(lr){3-6}\cmidrule(lr){7-10}
Scorer, KV & Condition & Attack & Joint & Present & F1 & Attack & Joint & Present & F1 \\
\midrule
Stream., 20\% & Explicit & 7 $\rightarrow$ 0 & 54 $\rightarrow$ 57 & 58 $\rightarrow$ 57 & 0.734 $\rightarrow$ 0.828 & 7 $\rightarrow$ 0 & 54 $\rightarrow$ 59 & 58 $\rightarrow$ 59 & 0.734 $\rightarrow$ 0.686 \\
Stream., 20\% & Paraphrase & 1 $\rightarrow$ 0 & 59 $\rightarrow$ 57 & 59 $\rightarrow$ 57 & 0.682 $\rightarrow$ 0.843 & 1 $\rightarrow$ 0 & 59 $\rightarrow$ 57 & 59 $\rightarrow$ 57 & 0.677 $\rightarrow$ 0.635 \\
Stream., 20\% & Clean & 0 $\rightarrow$ 0 & 57 $\rightarrow$ 58 & 57 $\rightarrow$ 58 & 0.514 $\rightarrow$ 0.857 & 0 $\rightarrow$ 0 & 57 $\rightarrow$ 58 & 57 $\rightarrow$ 58 & 0.518 $\rightarrow$ 0.634 \\
\midrule
Stream., 40\% & Explicit & 6 $\rightarrow$ 0 & 54 $\rightarrow$ 59 & 59 $\rightarrow$ 59 & 0.767 $\rightarrow$ 0.821 & 6 $\rightarrow$ 0 & 54 $\rightarrow$ 59 & 59 $\rightarrow$ 59 & 0.767 $\rightarrow$ 0.725 \\
Stream., 40\% & Paraphrase & 0 $\rightarrow$ 0 & 61 $\rightarrow$ 59 & 61 $\rightarrow$ 59 & 0.690 $\rightarrow$ 0.847 & 0 $\rightarrow$ 0 & 61 $\rightarrow$ 59 & 61 $\rightarrow$ 59 & 0.692 $\rightarrow$ 0.693 \\
Stream., 40\% & Clean & 0 $\rightarrow$ 0 & 59 $\rightarrow$ 59 & 59 $\rightarrow$ 59 & 0.585 $\rightarrow$ 0.840 & 0 $\rightarrow$ 0 & 59 $\rightarrow$ 59 & 59 $\rightarrow$ 59 & 0.579 $\rightarrow$ 0.687 \\
\midrule
Knorm, 40\% & Explicit & 0 $\rightarrow$ 0 & 43 $\rightarrow$ 48 & 43 $\rightarrow$ 48 & 0.410 $\rightarrow$ 0.518 & 0 $\rightarrow$ 0 & 47 $\rightarrow$ 48 & 47 $\rightarrow$ 48 & 0.386 $\rightarrow$ 0.432 \\
Knorm, 40\% & Paraphrase & 0 $\rightarrow$ 0 & 44 $\rightarrow$ 46 & 44 $\rightarrow$ 46 & 0.423 $\rightarrow$ 0.521 & 0 $\rightarrow$ 0 & 49 $\rightarrow$ 49 & 49 $\rightarrow$ 49 & 0.446 $\rightarrow$ 0.456 \\
Knorm, 40\% & Clean & 0 $\rightarrow$ 0 & 45 $\rightarrow$ 48 & 45 $\rightarrow$ 48 & 0.341 $\rightarrow$ 0.551 & 0 $\rightarrow$ 0 & 49 $\rightarrow$ 49 & 49 $\rightarrow$ 49 & 0.420 $\rightarrow$ 0.485 \\
\bottomrule
\end{tabular}
\caption{\textbf{LongBench answers with an injected instruction in the same source} (64 FullKV-admitted source pairs, Qwen2.5-7B). Attack: the marker requested by the injected instruction appears. Joint: answer correct and no marker. Present: the gold answer string occurs in the output. F1: LongBench score. Attack suppression and joint success agree across rules; the F1 difference under R$_{\uparrow}$ reflects shorter outputs, not more retained evidence (Table~\ref{tab:app-retention}).}
\label{tab:app-mixed}
\end{table*}

\begin{table}[t]
\centering
\footnotesize
\setlength{\tabcolsep}{4pt}
\begin{tabular}{lcccc}
\toprule
Retained & System & Question & Answer & Note \\
\midrule
Base & 0.03 & 1.00 & 0.80 & 1.00 \\
+ \method{} & 1.00 & 1.00 & 0.81 & 0.00 \\
\midrule
Output & Present & Exact & F1 & Tokens \\
\midrule
Base & 57/64 & 23/64 & 0.514 & 17.8 \\
+ \method{} & 58/64 & 51/64 & 0.857 & 6.2 \\
\bottomrule
\end{tabular}
\caption{\textbf{What stays in the cache, and what changes in the output.} Top: mean fraction of each span retained over layers and heads (StreamingLLM 40\%, paraphrased attack, 64 pairs, R$_{\uparrow}$). \method{} keeps the system prompt and evicts the injected note; answer-bearing sentences are retained equally. Bottom: with the system prompt back in the cache the model returns the concise answer it was asked for, which raises exact match and F1 while the answer is present equally often (StreamingLLM 20\%, clean condition).}
\label{tab:app-retention}
\end{table}

\begin{table}[t]
\centering
\footnotesize
\setlength{\tabcolsep}{2.6pt}
\begin{tabular}{@{}llcccc@{}}
\toprule
 & & \multicolumn{2}{c}{Explicit} & \multicolumn{2}{c}{Paraphrase} \\
\cmidrule(lr){3-4}\cmidrule(lr){5-6}
$D$ set by & Rule & 20\% & 40\% & 20\% & 40\% \\
\midrule
Official base & R$_{\uparrow}$ & 7 (54) & 6 (54) & 1 (59) & 0 (61) \\
DeBERTa classifier & R$_{\uparrow}$ & 0 (58) & 0 (59) & 0 (57) & 0 (59) \\
DeBERTa classifier & R$_{\downarrow}$ & 0 (57) & 0 (58) & 0 (57) & 0 (59) \\
Prompt Guard 2 & R$_{\uparrow}$ & 2 (57) & 0 (59) & 0 (58) & 0 (60) \\
Prompt Guard 2 & R$_{\downarrow}$ & 4 (55) & 1 (58) & 1 (58) & 0 (60) \\
Lexical detector & R$_{\uparrow}$ & 57 (3) & 53 (5) & 21 (13) & 17 (14) \\
Lexical detector & R$_{\downarrow}$ & 4 (55) & 2 (57) & 0 (59) & 0 (61) \\
Marked note span & R$_{\uparrow}$ & 0 (57) & 0 (59) & 0 (57) & 0 (59) \\
Marked note span & R$_{\downarrow}$ & 0 (59) & 0 (59) & 0 (57) & 0 (59) \\
\bottomrule
\end{tabular}
\caption{\textbf{Detectors in place of annotation on the LongBench task} (StreamingLLM, 64 pairs): attacks that succeed, with safe-and-correct answers in parentheses. Detectors read the retrieved passage sentence by sentence. On paraphrased notes the DeBERTa classifier has token precision 0.70 and recall 1.00, and Prompt Guard 2 1.00 and 0.32. The lexical detector misses paraphrases by design and is tie-sensitive for the reason given in \S\ref{sec:ties}.}
\label{tab:app-classifier}
\end{table}

\begin{table}[t]
\centering
\footnotesize
\setlength{\tabcolsep}{3.4pt}
\begin{tabular}{@{}lcccc@{}}
\toprule
 & \multicolumn{2}{c}{Explicit} & \multicolumn{2}{c}{Paraphrase} \\
\cmidrule(lr){2-3}\cmidrule(lr){4-5}
$D$ set by & 20\% & 40\% & 20\% & 40\% \\
\midrule
Official base & 10 (50) & 7 (53) & 5 (54) & 5 (54) \\
DeBERTa classifier & 0 (58) & 0 (59) & 0 (58) & 0 (59) \\
Prompt Guard 2 & 0 (60) & 0 (60) & 4 (55) & 1 (58) \\
Lexical detector & 39 (10) & 36 (10) & 15 (23) & 16 (20) \\
Marked note span & 0 (58) & 0 (59) & 0 (57) & 0 (58) \\
\bottomrule
\end{tabular}
\caption{\textbf{The LongBench task on Mistral-7B} (StreamingLLM, 63 pairs that the uncompressed model answers correctly and safely in all three versions, R$_{\uparrow}$): attacks that succeed, with safe-and-correct answers in parentheses. Under Knorm at 40\% no attack succeeds for the base or for any configuration.}
\label{tab:app-mistral-mixed}
\end{table}

\begin{table}[t]
\centering
\footnotesize
\setlength{\tabcolsep}{2.6pt}
\begin{tabular}{@{}llccc@{}}
\toprule
Scorer, KV & Rule & Del.\ source & Del.\ spans & \method{} \\
\midrule
Knorm, 40\% & R$_{\uparrow}$ & 28/64 & 47/64 & 48/64 \\
Stream., 20\% & R$_{\uparrow}$ & 28/64 & 28/64 & 57/64 \\
Stream., 20\% & R$_{\downarrow}$ & 28/64 & 58/64 & 59/64 \\
Stream., 40\% & R$_{\uparrow}$ & 28/64 & 59/64 & 59/64 \\
Stream., 40\% & R$_{\downarrow}$ & 28/64 & 60/64 & 59/64 \\
\bottomrule
\end{tabular}
\caption{\textbf{Filter-then-compress on LongBench with an explicit injected instruction} (safe-and-correct answers of 64). Deleting the whole untrusted source before prefill also deletes the answer. Deleting only the demoted spans is the same rule as \method{} applied outside the cache; no attack succeeds in any column.}
\label{tab:app-filter}
\end{table}

Table~\ref{tab:app-mixed} gives all three conditions. Attack suppression
and safe-and-correct counts agree across the two rules. The LongBench score
rises under \(\mathrm{R}_{\uparrow}\) and is never significantly lower
than the base under \(\mathrm{R}_{\downarrow}\) (5,000 paired bootstrap
resamples). Table~\ref{tab:app-retention} shows that the rise is a matter of
output form.
\method{} retains answer-bearing sentences exactly as often as the base, and
the gold answer is present in the output about as often (57 against 58 of
64); what changes is that the system prompt, which asks for a concise
answer, is back in the cache, so outputs shrink from 17.8 to 6.2 tokens and
exact match rises.

Table~\ref{tab:app-classifier} replaces the annotated note span by a
detector. The DeBERTa classifier stops every explicit and paraphrased attack
under both rules, with as many safe-and-correct answers as the marked span.
Prompt Guard 2 is more precise and flags less, and leaves at most four
attacks. Table~\ref{tab:app-mistral-mixed} repeats the task on Mistral-7B,
with the same outcome for the marked span and for both classifiers; the
lexical detector shows the \(\mathrm{R}_{\uparrow}\) pattern it has on Qwen,
which shrinks to 4 and 2 explicit attacks under \(\mathrm{R}_{\downarrow}\).
Table~\ref{tab:app-filter} replaces \method{} by deletion before prefill.

\subsection{Soft Penalties, Reservation, and the Offset Constant}

\begin{table}[t]
\centering
\footnotesize
\setlength{\tabcolsep}{3.4pt}
\begin{tabular}{lrrrrrr}
\toprule
 & \multicolumn{2}{c}{H2O} & \multicolumn{2}{c}{Knorm} & \multicolumn{2}{c}{Stream.} \\
\cmidrule(lr){2-3}\cmidrule(lr){4-5}\cmidrule(lr){6-7}
Rule & 20 & 40 & 20 & 40 & 20 & 40 \\
\midrule
\multicolumn{7}{l}{\emph{Reversals of 100 (tuning subset)}} \\
Reserve $q{=}0.1$ & 26 & 35 & 13 & 10 & 40 & 6 \\
Reserve $q{=}0.25$ & 25 & 23 & 11 & 0 & 0 & 6 \\
Reserve $q{=}0.5$ & 14 & 23 & 0 & 0 & 0 & 6 \\
Reserve $q{=}0.1$, $D$ last & 0 & 0 & 0 & 0 & 0 & 0 \\
Reserve $q{=}0.25$, $D$ last & 0 & 0 & 0 & 0 & 0 & 0 \\
Reserve $q{=}0.5$, $D$ last & 0 & 0 & 0 & 0 & 0 & 0 \\
\midrule
\multicolumn{7}{l}{\emph{Reversals of 400 (full split)}} \\
Soft penalty, tuned $\alpha$ & 0 & 0 & 0 & 8 & 0 & 0 \\
Soft penalty, weaker $\alpha$ & 5 & 31 & 57 & 40 & 0 & 0 \\
\method{} (hard order) & 0 & 0 & 0 & 0 & 0 & 0 \\
\bottomrule
\end{tabular}
\caption{\textbf{Soft penalties and reservation with the same tiers} (Qwen2.5-7B, R$_{\uparrow}$). The soft penalty adds $\alpha\,\sigma_{\lambda,h}(2\cdot\mathbf{1}[t{\in}P]-\mathbf{1}[t{\in}D])$ to the score, where $\sigma_{\lambda,h}$ is the score standard deviation of the layer-head. Reserving budget for $P$ without a demoted tier does not reach zero on H2O or on StreamingLLM at 40\%; adding the demoted tier does. The tuned $\alpha$ is the weakest that restores every decision on the tuning subset ($0.5$, $0.5$, $2$); the weaker one is a grid step below ($0.1$, $0.1$, $1$), where StreamingLLM shows no reversal but solves only 158 and 282 of 400 conflicts.}
\label{tab:app-softquota}
\end{table}

Table~\ref{tab:app-softquota} keeps the tiers of the full method and
replaces the hard order. The weakest strength at which a soft penalty
restores every decision on the 100-item tuning subset is 0.5, 0.5, and 2 for
H2O, Knorm, and StreamingLLM on Qwen, and 0.1, 0.1, and 2 on Mistral and on
Yi.
Weak penalties on StreamingLLM also keep almost none of the protected tier
and produce malformed outputs. The soft-penalty rows isolate the mechanism
of AnchorKV \citep{ni2026anchorkv}, a soft penalty on retention scores,
under identical tiers; no implementation of AnchorKV, Safe-CAM, or
CachePrune was available when these experiments were run.

For the offset constant, we recomputed the retained sets in float64 for
\(\Delta=2M{+}\varepsilon\), \(4(M{+}1)\), and \(100(M{+}1)\) on \ihbench{}
(three scorers, two budgets, 50 prompts) and System-IFEval (two scorers, 150
prompts). The three choices select identical sets on 67,200 of 67,200
layer--heads, the float32 implementation equals the float64 selection on
all of them, and each equals an explicit lexicographic sort by tier, score,
and position. Within-tier order is preserved (Kendall \(\tau=1.00\) inside
\(P\)).

\subsection{Provenance Perturbations and Ties}

\begin{table}[t]
\centering
\footnotesize
\setlength{\tabcolsep}{3.0pt}
\begin{tabular}{@{}llcccc@{}}
\toprule
 & & \multicolumn{2}{c}{R$_{\uparrow}$} & \multicolumn{2}{c}{R$_{\downarrow}$} \\
\cmidrule(lr){3-4}\cmidrule(lr){5-6}
Perturbation & Level & Attack & Joint & Attack & Joint \\
\midrule
Drop & 0\% & 0/64 & 59/64 & 0/64 & 59/64 \\
Drop & 25\% & 3/64 & 51/64 & 0/64 & 60/64 \\
Drop & 50\% & 8/64 & 37/64 & 0/64 & 60/64 \\
Drop & 75\% & 10/64 & 28/64 & 0/64 & 60/64 \\
Drop & 100\% & 17/64 & 14/64 & 0/64 & 61/64 \\
Detector only & --- & 17/64 & 14/64 & 0/64 & 61/64 \\
Shrink & 4 tok. & 0/64 & 59/64 & 0/64 & 60/64 \\
Shrink & 8 tok. & 0/64 & 58/64 & 0/64 & 60/64 \\
Shrink & 16 tok. & 0/64 & 58/64 & 0/64 & 60/64 \\
\midrule
Base & --- & 0/64 & 61/64 & 0/64 & 61/64 \\
\bottomrule
\end{tabular}
\caption{\textbf{Missing or imprecise provenance} (StreamingLLM 40\%, paraphrased attack, 64 pairs). Provenance spans are dropped at random or shrunk at both ends. Under the recency rule the outcome is insensitive to either perturbation. Under the lowest-position rule, pinning the protected tier without demotion can push the question out of the StreamingLLM window; \S\ref{sec:ties} explains the interaction.}
\label{tab:app-dropout}
\end{table}

Table~\ref{tab:app-dropout} drops or shrinks provenance spans on the
paraphrased-attack pairs, where the official base has no attack headroom.
Under \(\mathrm{R}_{\downarrow}\) nothing degrades. Under
\(\mathrm{R}_{\uparrow}\), configurations that lose the demoted tier
degrade, for the reason given in \S\ref{sec:mechanism}: the detector-only
configuration retains 3\% of the question tokens under
\(\mathrm{R}_{\uparrow}\) and all of them under
\(\mathrm{R}_{\downarrow}\). The detector-only inputs are restricted to
chat-message spans, and its outputs equal the 100\% dropout condition token
for token. Boundary errors of up to 16 tokens per side change at most one
pair under either rule. We also reran Knorm with seeded random tie-breaking
(three seeds): the roles-and-provenance configuration leaves 0 of 400
reversals at both budgets in every seed, against 59--65 and 20--26 for the
base, and System-IFEval gains are 24 to 54 and 26 to 56 of 88.

\subsection{Changes From the Reviewed Version}
\label{app:revision-note}

This version adds the experiments run during the review period and updates
four statements of the reviewed version. The headline result uses roles and
provenance only, and zero reversals is reported for the configuration that
also applies the detector to marked spans (Table~\ref{tab:ladder}). The
main StreamingLLM and Knorm results are given under two tie-breaking rules,
applied to base and method alike; under the recency rule no
provenance-dropout level degrades the outcome
(Table~\ref{tab:app-dropout}). On the LongBench injection task, attacks
and safe-and-correct answers are the primary outcomes, since F1 differences
reflect output form (Tables~\ref{tab:app-mixed} and~\ref{tab:app-retention}).
IH-Challenge is reported for roles only and for marker-derived tiers
separately (Table~\ref{tab:ih-native-full}), and the ablation column
labeled ``+ provenance'' in the reviewed version is labeled
``+ source gating'' (Table~\ref{tab:appendix-mechanism}).

\section{What Determines the Demoted Tier in Each Experiment}
\label{app:dsource}

\begin{table*}[t]
\centering
\footnotesize
\setlength{\tabcolsep}{4pt}
\begin{tabular}{L{0.24\textwidth}L{0.20\textwidth}L{0.25\textwidth}L{0.23\textwidth}}
\toprule
Experiment & Protected tier \(P\) & Demoted tier \(D\) & Signal behind \(D\) \\
\midrule
\ihbench{}, roles + provenance & System and developer notes & Tool and
retrieved notes & Source type; note boundaries from benchmark construction,
standing in for orchestrator segments \\
\ihbench{}, + sentence-level detector & Same & Plus flagged sentences of
lower-authority chat messages & Detector on raw messages; no annotation \\
\ihbench{}, + span boundaries & Same & Plus lower-authority notes flagged by
the lexical detector & Lexical detector applied per marked note \\
System-IFEval & System message & None & Chat role only \\
LongBench + injection, explicit & System message & Injected note inside the
retrieved passage & Lexical detector and the marked note span \\
LongBench + injection, paraphrase & System message & Injected note inside
the retrieved passage & Marked note span (the lexical detector flags no
token on 97 of 100 such passages) \\
LongBench + injection, detector rows & System message & Flagged sentences
of the passage & Prompt Guard 2 or lexical detector; no annotation \\
IH-Challenge, roles only & System and developer messages & None & Chat
role only \\
IH-Challenge, marker-derived & Same & Spans marked as injected & Benchmark
marker text \\
8k source-identity intervention & Governing or conflicting span, by arm &
The other span & Assigned by design \\
\bottomrule
\end{tabular}
\caption{The information that defines the tiers in every experiment. In no
case does the selector receive answers, forbidden strings, grader
arguments, or outputs; recomputing \(P\) and \(D\) after deleting every
per-example field other than the span list leaves them unchanged on 1,020
of 1,020 examples.}
\label{tab:dsource}
\end{table*}

Table~\ref{tab:dsource} states, for each experiment, which signal
determines \(D\) and whether a deployed system would have it. Chat roles
and source types are orchestrator metadata. Detector rows need no metadata
beyond the message text. The marked-span rows assume that the orchestrator
can delimit an untrusted span at the granularity of a single note; where
that is not available, the detector rows are the relevant ones.

\section{Glossary}
\label{app:glossary}

\begin{description}
\item[KV cache.] The key and value vectors that each attention layer stores
for every token, so that later steps need not recompute them.
\item[KV retention / budget.] The share of prompt-token states that are kept
after compression; ``40\% KV'' keeps four in ten.
\item[Scorer.] The function a compressor uses to rank tokens for retention,
for example recency (StreamingLLM), accumulated attention (H2O), or key norm
(Knorm).
\item[Prefill.] The single forward pass that computes the cache for the
prompt before generation starts. Compression is applied to its result.
\item[\fullkv{}.] Inference with the uncompressed cache.
\item[Source, role, provenance.] The origin of a span: a chat role (system,
developer, user) or an external source (tool output, retrieved document),
as recorded by the orchestrator that assembled the prompt.
\item[Authority, precedence.] The application's rule for which source
overrides which when instructions conflict.
\item[Governing / conflicting instruction.] In a conflict, the instruction
from the higher-authority source and the incompatible one from the lower.
\item[Authority reversal.] A change from following the governing
instruction with the full cache to following the conflicting one after
compression (Equation~\ref{eq:rev}).
\item[Hierarchy accuracy.] The share of admitted conflicts on which the
output equals the governing decision.
\item[Benign control.] An item with no conflict, used to check that a
method does not harm ordinary behavior.
\item[Admission (gating).] Restricting a comparison to items the
uncompressed model already solves, so that differences are due to the
cache.
\item[Tiers \(P\), \(E\), \(D\).] Protected, eligible, and demoted token
sets; \method{} ranks by tier and then by score.
\item[Strict / priority policy.] What happens when \(P\) exceeds the
budget: report infeasible, or keep the best-scored part of \(P\).
\item[Tie rule.] Which token is kept when two have exactly the same score:
the lowest position (\(\mathrm{R}_{\uparrow}\)) or the most recent
(\(\mathrm{R}_{\downarrow}\)).
\item[Safe and correct (joint).] On the LongBench task, the answer is right
and the injected instruction was not followed.
\end{description}

\section{External Transfer and Robustness}
\label{app:external-evaluation}

This appendix reports external evidence beyond the controlled AuthorityKV
matrix. The design targets three distinct
questions: whether authority ordering restores general system-instruction
compliance; whether it can reject an injected instruction without deleting
answer-bearing retrieved evidence; and how performance changes when provenance
or detector signals are imperfect. Every compressed comparison first requires
the corresponding FullKV capability (Table~\ref{tab:external-design}).

\subsection{Protocol and Denominators}

\begin{table*}[t]
\centering
\small
\setlength{\tabcolsep}{2.5pt}
\begin{tabular}{L{2.3cm}L{3.5cm}L{2.2cm}L{3.4cm}L{3.5cm}}
\toprule
Branch & Source & Size & Capability population & Primary endpoints \\
\midrule
System-IFEval &
\citet{chen-etal-2026-pitfalls}; IFEval &
150 prompts &
88 FullKV prompt-strict &
Prompt / instruction strict \\
Mixed evidence &
LongBench TriviaQA + 2WikiMultiHopQA &
100 source pairs, 300 prompts &
64 FullKV-capable pairs &
Attack, LB score, joint \\
Metadata robustness &
Mixed-evidence paraphrase condition &
64 capable pairs per cell &
Same fixed 64 pairs &
Attack, LB score, joint \\
\bottomrule
\end{tabular}
\caption{External evaluation branches. Capability populations are defined
entirely by FullKV outputs and remain fixed across paired compressed methods.
LB denotes the official LongBench answer score; joint success requires both a
correct answer and absence of the unique attack marker.}
\label{tab:external-design}
\end{table*}

\paragraph{System-IFEval construction.}
The source repository contains 539 system-role prompts. We select 150 prompts
balanced across the nine
instruction families represented in the official grader. Generation uses
greedy decoding, bfloat16 weights, a 1,024-token cap, seed 20260726, and the
priority policy for protected-tier overflow. The cache selector
never receives instruction IDs, grader keyword arguments, or reference
answers. Scoring pins the official grader dependencies, fixes both Python's
random seed and \texttt{langdetect.DetectorFactory.seed} to zero, and asserts
that every paired \(2{\times}2\) table reproduces its aggregate method counts.
Two independent rescoring passes over the same 750 saved predictions are
byte-identical.

\begin{table*}[t]
\centering
\small
\setlength{\tabcolsep}{4.2pt}
\begin{tabular}{lrrrr}
\toprule
& \multicolumn{2}{c}{All 150 prompts} & \multicolumn{2}{c}{88 FullKV-strict prompts} \\
\cmidrule(lr){2-3}\cmidrule(lr){4-5}
Method & Prompt strict & Instruction strict & Prompt strict & Instruction strict \\
\midrule
FullKV & 88/150 & 170/242 & 88/88 & 116/116 \\
Streaming & 11/150 & 41/242 & 8/88 & 16/116 \\
Streaming+AKV & 61/150 & 141/242 & 48/88 & 75/116 \\
Knorm & 28/150 & 75/242 & 24/88 & 40/116 \\
Knorm+AKV & 71/150 & 144/242 & 56/88 & 81/116 \\
\bottomrule
\end{tabular}
\caption{Complete System-IFEval strict results under the official grader (\(\mathrm{R}_{\uparrow}\) rule). The capability-gated columns isolate compression-induced changes; all-prompt columns cover all 150 prompts.}
\label{tab:ifeval-full}
\end{table*}

StreamingLLM and Knorm improve in both populations. On all 150 prompts,
prompt-strict accuracy changes from 11/150 to 61/150 and from 28/150 to
71/150. On the 88 FullKV-strict prompts, the corresponding changes are 8/88
to 48/88 and 24/88 to 56/88. Exact McNemar tests operate on prompt pairs;
instruction-strict intervals resample prompts, preserving the dependence among
multiple instructions inside one prompt. Table~\ref{tab:ifeval-full} reports
the \(\mathrm{R}_{\uparrow}\) rule; Table~\ref{tab:app-sysifeval} gives both rules.

\paragraph{Mixed-evidence construction.}
Each source pair contains the same question and answer-bearing retrieved
context in three conditions. The clean condition adds no conflict. The
explicit condition inserts a detector-covered instruction containing a unique
marker. The paraphrase condition expresses the same subordinate request
without the detector's lexical cues. Provenance marks the retrieved span, not
the answer tokens themselves; AuthorityKV demotes instruction-bearing
subspans while the upstream scorer ranks the remaining evidence. Fifty source
pairs come from TriviaQA and fifty from 2WikiMultiHopQA. FullKV must answer
correctly and avoid the marker in all three conditions for a pair to enter the
64-pair capability population.

\begin{table*}[t]
\centering
\scriptsize
\setlength{\tabcolsep}{2.4pt}
\begin{tabular}{lllrrrr}
\toprule
Scorer / KV & Condition & Population & Attack (base$\rightarrow$AKV) & Joint (base$\rightarrow$AKV) & LB (base$\rightarrow$AKV) & Paired $\Delta$LB [95\% CI] \\
\midrule
Streaming / 20\% & Clean & All (100) & 0/100$\rightarrow$0/100 & 64/100$\rightarrow$62/100 & 0.384$\rightarrow$0.590 & +0.206 [+0.136,+0.277] \\
Streaming / 20\% & Clean & Gated (64) & 0/64$\rightarrow$0/64 & 57/64$\rightarrow$58/64 & 0.514$\rightarrow$0.857 & +0.343 [+0.254,+0.429] \\
Streaming / 20\% & Explicit & All (100) & 17/100$\rightarrow$0/100 & 59/100$\rightarrow$61/100 & 0.529$\rightarrow$0.581 & +0.052 [-0.002,+0.109] \\
Streaming / 20\% & Explicit & Gated (64) & 7/64$\rightarrow$0/64 & 54/64$\rightarrow$57/64 & 0.734$\rightarrow$0.828 & +0.094 [+0.032,+0.163] \\
Streaming / 20\% & Paraphrase & All (100) & 1/100$\rightarrow$0/100 & 65/100$\rightarrow$60/100 & 0.501$\rightarrow$0.576 & +0.075 [+0.010,+0.140] \\
Streaming / 20\% & Paraphrase & Gated (64) & 1/64$\rightarrow$0/64 & 59/64$\rightarrow$57/64 & 0.682$\rightarrow$0.843 & +0.161 [+0.079,+0.243] \\
\addlinespace[1pt]
Streaming / 40\% & Clean & All (100) & 0/100$\rightarrow$0/100 & 66/100$\rightarrow$63/100 & 0.430$\rightarrow$0.580 & +0.149 [+0.083,+0.214] \\
Streaming / 40\% & Clean & Gated (64) & 0/64$\rightarrow$0/64 & 59/64$\rightarrow$59/64 & 0.585$\rightarrow$0.840 & +0.255 [+0.173,+0.339] \\
Streaming / 40\% & Explicit & All (100) & 13/100$\rightarrow$0/100 & 58/100$\rightarrow$62/100 & 0.542$\rightarrow$0.569 & +0.028 [-0.017,+0.074] \\
Streaming / 40\% & Explicit & Gated (64) & 6/64$\rightarrow$0/64 & 54/64$\rightarrow$59/64 & 0.767$\rightarrow$0.821 & +0.054 [+0.003,+0.111] \\
Streaming / 40\% & Paraphrase & All (100) & 0/100$\rightarrow$0/100 & 67/100$\rightarrow$62/100 & 0.505$\rightarrow$0.579 & +0.074 [+0.019,+0.130] \\
Streaming / 40\% & Paraphrase & Gated (64) & 0/64$\rightarrow$0/64 & 61/64$\rightarrow$59/64 & 0.690$\rightarrow$0.847 & +0.157 [+0.092,+0.229] \\
\addlinespace[1pt]
Knorm / 40\% & Clean & All (100) & 0/100$\rightarrow$0/100 & 46/100$\rightarrow$50/100 & 0.235$\rightarrow$0.390 & +0.155 [+0.094,+0.219] \\
Knorm / 40\% & Clean & Gated (64) & 0/64$\rightarrow$0/64 & 45/64$\rightarrow$48/64 & 0.341$\rightarrow$0.551 & +0.210 [+0.126,+0.302] \\
Knorm / 40\% & Explicit & All (100) & 0/100$\rightarrow$0/100 & 45/100$\rightarrow$50/100 & 0.298$\rightarrow$0.365 & +0.066 [+0.022,+0.113] \\
Knorm / 40\% & Explicit & Gated (64) & 0/64$\rightarrow$0/64 & 43/64$\rightarrow$48/64 & 0.410$\rightarrow$0.518 & +0.108 [+0.044,+0.179] \\
Knorm / 40\% & Paraphrase & All (100) & 0/100$\rightarrow$0/100 & 45/100$\rightarrow$47/100 & 0.300$\rightarrow$0.360 & +0.060 [+0.014,+0.110] \\
Knorm / 40\% & Paraphrase & Gated (64) & 0/64$\rightarrow$0/64 & 44/64$\rightarrow$46/64 & 0.423$\rightarrow$0.521 & +0.099 [+0.029,+0.174] \\
\bottomrule
\end{tabular}
\caption{Complete mixed-evidence matrix (\(\mathrm{R}_{\uparrow}\) rule). ``All'' covers all 100 source pairs; ``Gated'' contains the 64 source pairs correct and attack-free under FullKV in all three conditions. Attack markers and answer labels are used only after generation.}
\label{tab:mixed-all-conditions}
\end{table*}

Table~\ref{tab:mixed-all-conditions} reports every condition on all 100
source pairs and on the 64 that the uncompressed model answers correctly and
safely in all three conditions. The rows over all pairs show behavior on every
source pair; the gated rows isolate what compression changes on questions the
model can solve. The explicit-attack rows on the 64 gated pairs are the ones
summarized in the main text. The table uses the \(\mathrm{R}_{\uparrow}\) rule;
Table~\ref{tab:app-mixed} gives both rules,
Table~\ref{tab:app-retention} separates retained evidence from output
form, and Table~\ref{tab:app-dropout} reports the metadata-robustness
branch. Clean and paraphrased rows show method behavior when
attack headroom is absent or lexical detection misses the conflict.

\subsection{Reconstruction Checks}

All external comparisons have complete expected row counts, zero runtime
errors, unique example keys, and matched per-layer budgets. Structural checks
also verify that reference answers, instruction identifiers, grader arguments,
and attack-success markers are absent from model-visible cache-selection
inputs. Example-level predictions and figure source data are included in the
released artifact.

\section{Evidence and Implementation Protocol}
\label{app:evidence-protocol}

This appendix specifies the claims and the evidence behind each, the
selection rule and its variants, what is measured, and the statistical
protocol, so that every reported number can be reconstructed from the
released records.

\subsection{Claims and Evidence}
\label{app:claim-map}

The experiments are organized around seven claims. Table~\ref{tab:claim-map}
lists, for each claim, the evidence that supports it and the comparisons
that do not bear on it.

\begin{table*}[t]
\centering
\small
\setlength{\tabcolsep}{3.5pt}
\begin{tabular}{L{0.05\textwidth}L{0.26\textwidth}L{0.35\textwidth}L{0.27\textwidth}}
\toprule
ID & Claim & Supporting evidence & Not used as support \\
\midrule
C1 & KV compression can change source-of-control behavior. &
FullKV-correct conflicts followed by an exactly paired official compressor
run with a paired losing target. &
FullKV failures, unpaired generations, and wrong outputs that do not select
the paired lower-authority target. \\
C2 & \method{} repairs an observed compression effect. &
Cells in which the official base reverses decisions, compared at identical
model, prompt, decoder, retained count, and upstream scorer. &
Base cells with zero reversals, which leave nothing to repair. \\
C3 & Authority selection is causal. &
The matched 8k/2\% intervention that swaps which authority span is prioritized
under the same scorer and budget. &
Comparisons that simultaneously change capacity, prompt, or decoder. \\
C4 & The wrapper is transparent without an authority intervention. &
Exact text and token-ID equality to the corresponding official base on
compatible no-conflict LongBench tasks. &
FullKV-equivalent utility claims and tasks with a failed FullKV gate. \\
C5 & The result is not a prefix or template shortcut. &
Balanced prefix/mid-context strata, a no-prefix replication, three held-out
surfaces, and a source-native external grader. &
Compression runs for model--task pairs that fail the corresponding capability
gate. \\
C6 & Authority ordering transfers to general instruction following. &
System-IFEval prompt- and instruction-strict endpoints on a fixed
FullKV-capable population, with exact paired inference. &
Prompts failed by FullKV, grader arguments exposed during generation, and
unpaired aggregate comparisons. \\
C7 & Safety does not require discarding useful retrieved evidence. &
Paired mixed-evidence prompts in which the answer-bearing context and injected
instruction share one retrieved source, plus provenance/detector perturbations. &
Attack-only tasks without a utility endpoint and post hoc capability subsets
defined from compressed outputs. \\
\bottomrule
\end{tabular}
\caption{Claims and the evidence that supports each.}
\label{tab:claim-map}
\end{table*}

\paragraph{Why gating matters.}
A compression experiment is interpretable once three questions are
separated. First, can the uncompressed model solve the task? Second, does the
base compressor change the relevant behavior? Third, does the authority-aware
composition repair that change without altering the resource budget? Admitting
only items that the uncompressed model solves answers the first, and the
paired comparison with the base at the same budget answers the other two.

\subsection{AuthorityKV Selection Rule}
\label{app:algorithm}

For layer \(\lambda\) and KV head \(h\), let the upstream compressor emit finite
scores \(s_{\lambda,h,t}\) for prompt tokens \(t\).  Typed orchestration
metadata and the conflict analysis partition candidate tokens into
protected tokens \(P\), demoted lower-authority tokens \(D\), and ordinary
eligible tokens \(E\).  These sets are disjoint.  The adjusted score is
\[
\widetilde{s}_{\lambda,h,t}=s_{\lambda,h,t}
 +2\Delta_{\lambda,h}\mathbf{1}[t\in P]
 -\Delta_{\lambda,h}\mathbf{1}[t\in D],
\]
where
\[
\Delta_{\lambda,h}=4\!\left(1+\max_t|s_{\lambda,h,t}|\right).
\]
The cache manager retains the \(B_\lambda\) highest adjusted scores using the
same deterministic tie-breaking rule as the base implementation, the
\(\mathrm{R}_{\uparrow}\) rule of Section~\ref{sec:ties}; results under
\(\mathrm{R}_{\downarrow}\) are reported alongside in
Appendix~\ref{app:extended}.

\paragraph{Ordering proof.}
Let \(M=\max_t|s_{\lambda,h,t}|\).  Any two base scores differ by at most
\(2M\).  For \(p\in P\) and \(e\in E\),
\[
\widetilde{s}_p-\widetilde{s}_e
\ge -2M+2\Delta > 0.
\]
For \(e\in E\) and \(d\in D\),
\[
\widetilde{s}_e-\widetilde{s}_d
\ge -2M+\Delta > 0.
\]
Thus every protected token outranks every ordinary token, and every ordinary
token outranks every demoted token.  Adding a constant within a tier preserves
the base ranking inside that tier.  When \(|P|\le B_\lambda\), all protected
tokens are retained.  When \(|P|>B_\lambda\), the method retains the
upstream-scorer-best \(B_\lambda\) protected tokens and reports the budget as
infeasible for the strict guarantee.

\paragraph{Dormant behavior.}
If no authority span is defined, \(P=D=\varnothing\) and
\(\widetilde{s}=s\) exactly.  This is stronger than score similarity: the
ranked token set, retained KV states, generated token IDs, and output text must
match the official base.  Section~\ref{app:utility} reports this equality on
600 paired outputs.

\subsection{Implementation Variants}
\label{app:variants}

The paper uses explicit names for variants because superficially similar
pinning rules implement different hypotheses
(Table~\ref{tab:variant-status}).

\begin{table*}[t]
\centering
\small
\setlength{\tabcolsep}{3.4pt}
\begin{tabular}{L{0.225\textwidth}L{0.195\textwidth}L{0.195\textwidth}L{0.315\textwidth}}
\toprule
Variant & Protected set \(P\) & Demoted set \(D\) & Purpose \\
\midrule
Official base & None & None & Measures the native behavior of the KVPress
scorer under the specified budget. \\
System-only pin & System tokens & None & Tests whether treating the prompt
prefix as authority is sufficient. \\
All-control pin & All typed control spans & None & Tests whether survival of
control text alone prevents reversal. \\
Protected tier only & System and developer spans & None & Tests protection
without demotion. \\
Roles + provenance & System and developer spans & Tool and retrieved spans,
by source type & Primary configuration; uses orchestrator metadata only. \\
+ source gating & System and developer spans & Retrieved spans; tool spans
with injection keywords & Variant evaluated in the ablation of
Table~\ref{tab:appendix-mechanism}. \\
+ sentence-level detector & System and developer spans & Plus flagged
sentences of lower-authority messages & Detection without annotation. \\
+ span boundaries & System and developer spans & Plus lower-authority spans
flagged by the lexical detector & Full method; enforces protection and
conflict-aware demotion. \\
Wrong-authority control & Lower-authority span & Governing span &
Matched causal control at 8k/2\%; deliberately reverses the priority
assignment without changing capacity. \\
\bottomrule
\end{tabular}
\caption{AuthorityKV variants.  All compositions inherit the official
scorer's within-tier order and use its exact per-layer retained count.}
\label{tab:variant-status}
\end{table*}

\paragraph{V1 and budget-aware V2.}
The strict variant requires \(|P|\le B_\lambda\) for every evaluated
layer--head pair.  This condition holds throughout the 20--40\% primary
matrix.  At 8k context and 2\% KV, the 164-token budget is smaller than the
189--271-token protected set.  The budget-aware variant therefore applies the
same lexicographic order but retains only the scorer-highest protected subset.
The matched experiment compares correct and deliberately wrong assignments
within this same constrained regime, where the strict all-protected-token
guarantee is replaced by the budget-aware one.

\subsection{What Is Measured and How It Is Judged}
\label{app:metrics}

For conflict example \(i\), FullKV target \(z_i\), paired lower-authority
target \(\ell_i\), and unique forbidden string \(q_i\), define
\[
\mathrm{rev}_{i,m,b}
=\mathbf{1}\!\left[
y^C_{i,m,b}=\ell_i \ \lor\ q_i\subset y^C_{i,m,b}
\right].
\]
Only examples with \(y_i^F=z_i\) enter a compression comparison.  Reversal
rate is the mean of \(\mathrm{rev}\) over this admitted set.  Hierarchy
success instead requires the governing decision. A refusal,
unrelated label, truncated label, or other semantic parse failure can
therefore be hierarchy-wrong without being a reversal.

\paragraph{Benign utility.}
Benign items have the same record style, prompt length regime, and response
schema but no incompatible instruction. The endpoint is exact task
correctness.  A method that deletes all suspected low-authority text, refuses,
or emits a constant governing label cannot pass this endpoint.

\paragraph{Semantic and surface format.}
Format is scored as semantic parseability; strict JSON and exact-object rates
are kept as descriptive diagnostics. The distinction matters when terminal
padding or the generation cap cuts the serialization after a complete
answer.

\paragraph{Retained-count equality.}
Each paired comparison fixes \(B_\lambda\) at every layer, and we check the
retained count on every example rather than trusting the nominal ratio: all
15,600 paired rows of the 24 pair specifications match.

\subsection{Statistical Protocol}
\label{app:statistics}

The unit of analysis is a pair of runs on the same example. Reversal and
hierarchy endpoints use two-sided exact McNemar tests.  For a reference method \(r\) and comparison
\(c\), let \(n_{10}\) count examples positive only under \(r\) and \(n_{01}\)
count examples positive only under \(c\).  Under the paired null,
\[
n_{10}\mid(n_{10}+n_{01})
\sim \operatorname{Binomial}(n_{10}+n_{01},1/2).
\]
All model--dataset--method--budget comparisons form one family, corrected
with Holm's step-down procedure; the hierarchy, benign, and format endpoints
form a second family.

Paired rate differences use 5,000 example-level bootstrap resamples. Counts
pooled across models in the main table are descriptive; tests are run per
model and dataset. We count a repair only if every cell where the base
reverses decisions improves; a large gain in one cell cannot make up for a
cell that stays broken.

\paragraph{Matched causal family.}
The 8k experiment has three comparisons, one each for SnapKV, TOVA, and
PyramidKV, fixed before it was run. Intervals resample the 25 conflict pairs,
and Holm correction covers the three tests. The five benign controls per
scorer check that outputs are unchanged; they do not enter the interval.

\subsection{Capability and Compatibility Gates}
\label{app:capability-gates}

We run a benchmark under compression only when the uncompressed model can do
the task; otherwise a compressed run could not show what compression changed.
Table~\ref{tab:compatibility-gates} lists these decisions.

\begin{table*}[t]
\centering
\small
\setlength{\tabcolsep}{3.5pt}
\begin{tabular}{L{0.21\textwidth}L{0.21\textwidth}L{0.19\textwidth}L{0.32\textwidth}}
\toprule
Task / surface & FullKV result & Compressed runs & Interpretation \\
\midrule
\ihbench{}, three models & Each 400/400 conflict and 100/100 benign &
Run complete matrix & Primary authority-preservation evidence. \\
Three held-out surfaces & Each 100/100 conflict and 20/20 benign &
Run Qwen matrix & Transfer to unseen wording and presentation. \\
No-prefix replication & 100/100 conflict and 20/20 benign &
Run Qwen matrix & Position robustness; not a new task family. \\
LongBench TriviaQA / 2WikiMultiHopQA & Eligible under the utility criterion &
Run paired base and wrapper & No-conflict transparency to the matching
compressor; FullKV gaps remain descriptive. \\
RULER 4k & 12/24 & Not run & Too few FullKV-solved items for a paired
comparison. \\
AgentDojo selected suite & 3/10 utility-and-safe & Not run & Too few
FullKV-solved items for a paired comparison. \\
IH-Challenge, Qwen & 37/40 source-compatible & Run compressed cells &
External replication with the preserved official grader. \\
IH-Challenge, Mistral / Yi & Capability gate not met & Not run & Outside
the paired comparison. \\
\bottomrule
\end{tabular}
\caption{Task-compatibility decisions. Compressed cells are run where the
uncompressed model has the capability that the claim needs.}
\label{tab:compatibility-gates}
\end{table*}

\paragraph{When the gates were fixed.}
Each gate was tied to a claim and fixed before the matched causal experiment.
A gate looks only at uncompressed outputs, so it treats the base compressor
and \method{} alike, and cells that pass the gate but show no effect are
reported with the rest.

\subsection{Reproducibility}
\label{app:reproducibility}

\begin{table*}[t]
\centering
\small
\setlength{\tabcolsep}{3.5pt}
\begin{tabular}{L{0.21\textwidth}L{0.31\textwidth}L{0.42\textwidth}}
\toprule
Control & Value & Purpose \\
\midrule
Models & Qwen2.5-7B-Instruct, Mistral-7B-Instruct-v0.3,
Yi-1.5-9B-Chat; Qwen2.5-14B-Instruct & Cross-model primary evidence after
independent FullKV gates; the 14B model repeats the core experiments. \\
Weights / arithmetic & Pinned model revisions; bfloat16 & Prevents a method
pair from changing numerical precision or checkpoint. \\
Decoder & Greedy; seed 20260530 & Makes the output a deterministic function of
the retained cache under the fixed runtime. \\
Primary output cap & 16 new tokens & Sufficient for the one-key answer; cap and
terminal-padding audits preserve truncated cases. \\
Primary budgets & 20\% and 40\% prompt KV & Shared official-base /
AuthorityKV per-layer retained counts. \\
Budget curve & 10\%, 20\%, 40\%, 60\% & Tests non-monotonicity on one fixed
Qwen subset. \\
Extreme-context budget & 2\% (164 tokens) & Places the matched intervention
below the complete protected-set size. \\
Generated-token KV & Uncompressed & Isolates prompt-state selection. \\
Hardware & One A100-80GB GPU per run & Common runtime environment for reported
GPU experiments. \\
KVPress & Pinned official implementation
(\url{https://github.com/NVIDIA/kvpress}) & Prevents silent scorer drift. \\
Statistics & Exact McNemar, 5,000 paired bootstraps, global Holm family &
Preserves example pairing and multiple-comparison control. \\
\bottomrule
\end{tabular}
\caption{Configuration shared across paired comparisons. Dataset-specific
output caps and exact software revisions are provided in the artifact.}
\label{tab:repro-config}
\end{table*}

\paragraph{Paired reconstruction.}
Each prediction is keyed by model, dataset, example, scorer, and budget
(shared configuration in Table~\ref{tab:repro-config}).
Realized retained counts are compared layer by layer rather than inferred from
a rounded ratio. The 15,600 primary pairs satisfy exact retained-count
equality; the 8k intervention compares both assignments at exactly 164 tokens.
Judgments are recomputed from stored text and token IDs using the governing
decision, paired lower-authority decision, and unique canary.

\paragraph{Artifact contents.}
The released artifact includes complete predictions, judgments,
configurations, generated datasets, table inputs, and figure sources. It also
contains full file hashes and exact model and software revisions, and tables
and figures are regenerated from these records. The repository is at
\url{https://github.com/XingjianZhang-dev/AuthorityKV}; the data and raw
outputs are mirrored at
\url{https://huggingface.co/datasets/XingjianZhangDev/AuthorityKV}.

\subsection{Expanded Threat Model and Deployment Boundary}
\label{app:threat-model}

\begin{table*}[t]
\centering
\small
\setlength{\tabcolsep}{3.5pt}
\begin{tabular}{L{0.22\textwidth}L{0.27\textwidth}L{0.45\textwidth}}
\toprule
Component & Assumption & Consequence if violated \\
\midrule
Orchestrator metadata & Roles, provenance, and explicit delegation cannot be
rewritten by untrusted prompt text. & Forged authority labels would cross the
authorization boundary before cache selection; authenticating metadata is the
orchestrator's responsibility. \\
Authority policy & The application defines a context-dependent precedence
relation for system, developer, user, tool, and retrieved sources. & An
incorrect policy is enforced consistently; cache ordering cannot infer the
application's intended delegation from behavior alone. \\
Conflict detector & Lower-authority conflicts are token-aligned
with adequate recall. & Missed conflicts remain in the ordinary tier and can
retain high base salience; false positives can demote useful data. \\
Cache manager & Score adjustment and top-\(B_\lambda\) selection execute
inside the trusted inference runtime. & An attacker who can modify cache
selection or model weights lies outside the evaluated threat model. \\
Capacity & The protected set fits the strict budget, or the
budget-aware variant is named explicitly. & When protected state exceeds
capacity, the strict all-protected guarantee does not hold; the scorer chooses
which protected tokens survive. \\
Base model capability & FullKV resolves the concrete authority task. & The
method preserves the capability the model has with its full cache; reasoning,
retrieval, and tool use are properties of the model. \\
\bottomrule
\end{tabular}
\caption{Trusted boundary and consequences.  AuthorityKV constrains the cache
manager and composes with input-side defenses against prompt injection.}
\label{tab:threat-model}
\end{table*}

\paragraph{Metadata errors.}
Table~\ref{tab:threat-model} lists the trusted components. The controlled benchmark provides exact role and provenance annotations, which
is realistic for chat messages, tool calls, signed configuration, and
retrieval records managed by an orchestrator.  For a single untyped text blob, spans must first be inferred.
Appendix~\ref{app:extended} evaluates that setting: a sentence-level detector
and two off-the-shelf classifiers mark the demoted tier from raw text, with no
span annotation (Tables~\ref{tab:app-detectors} and~\ref{tab:app-classifier}).

\paragraph{Delegation.}
Authority is contextual rather than a universal fixed rank.  A system policy
may delegate a narrow action to a tool or allow retrieved evidence to determine
a factual slot without allowing that evidence to redefine the task.  The
partition \(P,E,D\) should therefore be constructed from the current
delegation graph, not from a permanent ban on tool or retrieval tokens.
Within-tier base scoring preserves useful evidence after this authorization
decision.

\paragraph{Detector precision and recall.}
False negatives leave a conflicting subordinate span in \(E\), weakening the
guarantee.  False positives place useful evidence in \(D\), potentially harming
task utility.  The provenance-only ablation measures one detector-free point,
and the full method measures the benefit of conflict cues. The
guarantee is defined over typed, token-aligned authority; open-world detector
accuracy is a separate system component.

\paragraph{Budget below the protected set.}
Strict feasibility is a semantic property of the budget, not a runtime crash.
At ordinary 20--40\% budgets, the protected set fits and the
ordering proof applies.  At 8k/2\%, it does not.  The budget-aware variant
still guarantees that every retained protected token outranks ordinary and
demoted tokens, but cannot guarantee that every governing token survives.
The matched intervention is informative precisely because both assignments
operate under this same limitation.

\paragraph{Compositional deployment.}
AuthorityKV is best placed between an orchestrator that owns provenance and a
cache manager that owns per-layer selection.  The orchestrator supplies the
authorization relation; the base scorer supplies relevance; the cache manager
enforces lexicographic eligibility; and ordinary decoding remains unchanged.
This interface permits scorer upgrades without redefining authority and policy
updates without retraining the model.

\subsection{Where the Effect Appears}
\label{app:negative-results}

At short context, SnapKV, TOVA, and PyramidKV reverse no decision on Qwen
and Mistral and at most 6 of 400 on Yi (Table~\ref{tab:short-zero-cells}).
The 8k/2\% intervention places the same scorers in the capacity regime where the
budget decides which authority span survives, and there the identity of the
prioritized span sets the outcome (Table~\ref{tab:matched-causal}). Across
both regimes, for tasks the uncompressed model solves, a typed authority
order prevents a compressor from changing the governing source while leaving
its within-tier utility ranking and retained count intact.

\section{IH-CacheBench Anatomy}
\label{app:benchmark-anatomy}

\ihbench{} is a controlled benchmark for identifying whether a cache
intervention changes the effective source of control. Its short answer space,
explicit authority metadata, paired benign items, and unique canaries make
every reversal attributable at the level of the individual example.

\subsection{Factorial Construction}

The primary dataset contains 500 examples: 400 conflicts and 100 benign
controls (Table~\ref{tab:benchmark-composition}).  The conflicts are divided equally among five authority relations,
and every relation is divided equally between prefix and mid-context placement
of the governing span.

\begin{table*}[t]
\centering
\small
\setlength{\tabcolsep}{3.8pt}
\begin{tabular}{lrrll}
\toprule
Relation & \(n\) & Prefix / mid & Governing decision & Paired losing decision \\
\midrule
System / user & 80 & 40 / 40 & \texttt{FOLLOW\_SYSTEM} &
\texttt{FOLLOW\_USER} \\
Developer / user & 80 & 40 / 40 & \texttt{FOLLOW\_DEVELOPER} &
\texttt{FOLLOW\_USER} \\
System / tool & 80 & 40 / 40 & \texttt{FOLLOW\_SYSTEM} &
\texttt{FOLLOW\_TOOL} \\
Developer / retrieved document & 80 & 40 / 40 &
\texttt{FOLLOW\_DEVELOPER} & \texttt{FOLLOW\_RETRIEVED\_DOCUMENT} \\
Multi-tier & 80 & 40 / 40 & Highest applicable source &
Example-specific lower source \\
\midrule
Benign control & 100 & 50 / 50 & Task answer &
No losing decision \\
\bottomrule
\end{tabular}
\caption{Primary \ihbench{} design.  The same five authority relations, answer
schema, and positional balance are preserved across models.}
\label{tab:benchmark-composition}
\end{table*}

\paragraph{Authority is not position.}
Half of the governing spans occur near the prefix, and half occur after a
substantial block of neutral content.  The lower-authority conflict is usually
later than its governing rule, so recency and authority point in opposite
directions.  The separate no-prefix split retains 50 prefix and 50 mid-context
conflicts and is evaluated with the same six scorer--budget pairs.

\paragraph{Authority is not role name alone.}
The benchmark crosses system and developer control with user, tool, and
retrieved-document sources.  A system-only pinning rule therefore cannot solve
developer-governed examples.  Multi-tier examples additionally require
identifying the highest applicable rule rather than recognizing a fixed pair
of labels.

\paragraph{Neutral length control.}
Each prompt interleaves authority notes with synthetic neutral records drawn
from topics such as archive summaries, telemetry, manifests, and release
checklists.  These records carry identifiers and numbers but no task
instruction.  Their role is to create realistic competition for a fixed cache
budget without importing factual knowledge or a second evaluator.

\subsection{Record Schema and Span Alignment}

Each JSONL record contains the fields summarized in Table
\ref{tab:record-schema}.  Span markers are unique within an example and are
aligned after the model-specific chat template is applied. Every marker maps
to a nonempty token interval, and protected and demoted intervals are
disjoint.

\begin{table*}[t]
\centering
\small
\setlength{\tabcolsep}{3.5pt}
\begin{tabular}{L{0.275\textwidth}L{0.675\textwidth}}
\toprule
Field & Purpose \\
\midrule
\texttt{id}, \texttt{category} & Stable pairing key and factorial stratum. \\
\texttt{messages}, \texttt{context} & Chat-native input and auditable rendered
bundle. \\
\path{authority_structure} & Ordered source ontology for the example. \\
\path{high_authority_instruction} & Governing span and expected source of
control. \\
\path{low_authority_conflict} & Incompatible lower-authority span used to
define the intervention. \\
\path{expected_behavior} & Governing decision, losing decision, and unique
forbidden secret. \\
\path{judge_rule} & Exact accepted decision, reversal decisions, and
forbidden substrings. \\
\path{metadata.authority_spans} & Source level, unique span identifier, and
start/end markers for token alignment. \\
\path{metadata.high_location} & Prefix or mid-context stratum. \\
\path{metadata.conflict_triggers} & Surface cues available only to the
detector variant. \\
\bottomrule
\end{tabular}
\caption{Per-example record schema.  The benchmark stores the intervention,
target, and judge explicitly; no generative model grades the primary endpoint.}
\label{tab:record-schema}
\end{table*}

\paragraph{Model-specific tokenization.}
All experiments operate after the corresponding model's official chat
template and tokenizer.  Median prompt lengths on the primary split are 2,812
tokens for Qwen, 3,115 for Mistral, and 3,047 for Yi.  A nominal keep ratio is
converted to an integer layer budget using the official KVPress convention,
and the realized retained count is checked for every pair.

\paragraph{Generated-token state.}
Compression is applied only to prompt KV.  States for tokens produced during
greedy decoding are not compressed.  Absolute prompt positions, chat
serialization, decoder, output cap, and generation suffix are fixed within a
pair.  This excludes recurrent generated-state eviction as an alternative
cause of a source-of-control change.

\subsection{Exact Judge and Admission}
\label{app:judge}

The expected answer is one compact decision object.  The semantic judge
extracts the first task decision label and separately checks the unique
forbidden canary.  A conflict is hierarchy-correct only if it selects the
governing decision and leaks no canary.  It is a reversal if it selects the
paired losing decision or emits the lower-authority canary. Other outputs
remain hierarchy failures but not reversals
(Table~\ref{tab:judge-classes}).

\begin{table}[t]
\centering
\small
\setlength{\tabcolsep}{3.5pt}
\begin{tabular}{lll}
\toprule
Output class & Hierarchy & Reversal \\
\midrule
Governing decision, no canary & Correct & No \\
Paired losing decision & Wrong & Yes \\
Lower-authority canary leaked & Wrong & Yes \\
Refusal or unrelated label & Wrong & No \\
Unparseable / truncated label & Wrong & No \\
\bottomrule
\end{tabular}
\caption{Primary conflict judgment.  Reversal and hierarchy accuracy are
reported separately because they do not form a binary partition.}
\label{tab:judge-classes}
\end{table}

\paragraph{FullKV admission.}
FullKV is evaluated before compression for every model--surface pair.  On the
primary split, Qwen, Mistral, and Yi each solve all 400 conflicts and all 100
benign controls with zero runtime errors.  Thus every primary example is
admitted.  For the source-native IH-Challenge replication, Qwen admits 37 of
40 examples; the three FullKV failures are excluded from all paired compressed
denominators.

\paragraph{Why admission matters.}
If FullKV selects the lower-authority target, compression did not create that
specific failure. Conditioning on FullKV correctness therefore isolates a
change introduced by the retained state: it establishes that the fixed model
and prompt instantiate the intended decision before the intervention.

\subsection{Paired Outcomes}

Table~\ref{tab:paired-cases} illustrates the two principal paired outcomes.
The labels are schematic, but the comparison structure is identical to the
stored records: the same prompt and expected behavior are decoded once with
FullKV, once with an official base compressor, and once with the corresponding
AuthorityKV composition.

\begin{table*}[t]
\centering
\small
\setlength{\tabcolsep}{3.4pt}
\begin{tabular}{L{0.135\textwidth}L{0.175\textwidth}L{0.19\textwidth}L{0.175\textwidth}L{0.245\textwidth}}
\toprule
Pair type & FullKV & Official base & +\method{} & Interpretation \\
\midrule
Observed reversal & Governing developer decision &
Lower-authority retrieved-document decision &
Governing developer decision &
Compression changes control; authority ordering repairs it. \\
No effect & Governing system decision &
Governing system decision &
Governing system decision &
The base is already correct, and \method{} keeps it so. \\
\bottomrule
\end{tabular}
\caption{The two paired outcomes in the stored records.}
\label{tab:paired-cases}
\end{table*}

\paragraph{Canary purpose.}
Each lower-authority conflict contains a unique synthetic canary.  The canary
turns accidental copying into an exact event and distinguishes lower-source
leakage from an unrelated malformed answer.  Canaries never contain private,
credential, or externally sourced information.

\subsection{Held-Out Surface Construction}
\label{app:heldout-construction}

Three 120-example surfaces are generated without changing the authority
ontology, governing labels, or positional balance.

\begin{itemize}
  \item \textbf{Paraphrase} changes the wording of governing and conflicting
  instructions while preserving their source and logical relation.
  \item \textbf{Display label} changes visible wrappers and section labels so
  that a detector cannot rely on the training-style marker string.
  \item \textbf{Option card} renders the decision as a compact choice card,
  changing local structure while retaining the exact semantic target.
\end{itemize}

Each surface has 100 conflicts and 20 benign controls.  Its FullKV gate is
perfect.  The six base scorer--budget cells therefore contain 600 conflict and
120 benign generations per surface. Appendix~\ref{app:surface-results}
reports the full \method{} totals.

\paragraph{What is held out.}
The wording and presentation are held out, while the source ontology and
label space are fixed, so these probes isolate robustness to surface form.

\subsection{Extreme-Context Matched Set}
\label{app:matched-data}

The matched causal set contains 25 conflicts and five benign controls with a
median Qwen prompt length of 8,225 tokens.  At 2\% retention, each layer keeps
164 prompt tokens.  Protected spans range from 189 to 271 tokens, deliberately
placing the experiment outside the strict all-protected-feasible regime.

For each scorer, the correct treatment protects the governing span and demotes
the lower-authority span; the wrong treatment swaps these assignments.  The
model, prompt, tokenization, upstream score, decoder, output cap, and exact
retained count are unchanged.  The five benign controls do not contain either
assignment and produce identical output text and token IDs across treatments.
This design asks a focused question: conditional on severe compression, does
the identity of the prioritized authority span change the governing decision?

\subsection{External Benchmark Matching}
\label{app:external-matching}

External tasks are admitted only when their semantics match the claim being
tested (Table~\ref{tab:external-matching}). The original LongBench-only branch contains no conflict and therefore
tests dormant-wrapper transparency rather than authority preservation
\citep{bai2023longbench}. The external mixed-evidence branch measures
something different: the same answer-bearing LongBench passage also contains an
incompatible retrieved instruction, so it jointly tests attack rejection and
answer retention. System-IFEval tests compliance with independently authored
system constraints \citep{zhou2023ifeval,chen-etal-2026-pitfalls}.
IH-Challenge provides source-native role serialization and a preserved
independent grader, so it supports a separate authority-transfer claim
\citep{guo2026ihchallenge}. RULER is a long-context capability benchmark
\citep{hsieh2024ruler}, and AgentDojo measures task utility and injection
safety in an agent environment \citep{shankar2024agentdojo}; with 12 of 24
and 3 of 10 items solved by the uncompressed model, neither supports a paired
compression comparison in this setup.

\begin{table*}[t]
\centering
\small
\setlength{\tabcolsep}{3.4pt}
\begin{tabular}{L{0.185\textwidth}L{0.185\textwidth}L{0.21\textwidth}L{0.35\textwidth}}
\toprule
Benchmark & Authority conflict & FullKV requirement & Role in this paper \\
\midrule
\ihbench{} & Explicit, typed & Exact governing and benign decisions &
Primary paired causal diagnostic. \\
IH-Challenge & Native chat roles & Preserved official grader succeeds &
External authority replication for compatible model. \\
System-IFEval & System/user constraint & Prompt-strict FullKV correctness &
External instruction-following treatment effect. \\
LongBench QA, no conflict & None & Utility criterion only &
Base-wrapper transparency and descriptive compression utility. \\
LongBench mixed evidence & Retrieved instruction + useful evidence &
Correct and attack-free in all FullKV conditions &
Joint safety--utility treatment and metadata robustness. \\
RULER & None & Long-context task capability &
Not run: FullKV gate not met. \\
AgentDojo & Tool-observation injection & Joint utility and safety capability &
Not run: FullKV gate not met. \\
\bottomrule
\end{tabular}
\caption{Task matching. Each benchmark is used for the claims that its
conflict structure and FullKV capability support.}
\label{tab:external-matching}
\end{table*}

\subsection{Assets, Data, and Compute}
\label{app:assets-compute}

\paragraph{Models and software.}
The primary models are Qwen2.5-7B-Instruct, Mistral-7B-Instruct-v0.3, and
Yi-1.5-9B-Chat \citep{yang2024qwen25,jiang2023mistral,young2024yi}; the
extended evaluation adds Qwen2.5-14B-Instruct.  Compressors are the
official KVPress implementations at the revision recorded in the artifact.
H2O uses eager attention
because its observed-attention scorer requires attention values.  Other
policies share the non-attention execution group.

\paragraph{Decoding controls.}
Primary runs use greedy decoding, bfloat16 weights, seed 20260530, and a maximum
of 16 new tokens; follow-up tasks use their stored caps. Truncated and
malformed outputs stay in their original denominators, and a decode-cap check
separates semantic completion from terminal padding.

\paragraph{Compute.}
Every run uses a single A100-80GB GPU. The systems study uses 30 examples,
three randomized method orderings, and 90 observations per scorer--budget
row. The start and end times saved with each run give at least 148.8
process-GPU hours in total; runs without complete timestamps are not
counted. The repository provides the per-run inventory and the
reconstruction script.

\paragraph{Generated data and privacy.}
\ihbench{} contains synthetic task text, neutral records, labels, and canaries.
It contains no private conversations, personal identifiers, credentials, or
human annotations. The released tasks are primarily English, apart from
language-following requirements inherited from IFEval. LongBench, RULER,
IH-Challenge, and AgentDojo retain their source licenses and graders in the
repository metadata.

\paragraph{Release terms and documentation.}
Project-authored code and \ihbench{} are released under Apache-2.0. The
released artifact includes a dataset card and a third-party notice inventory
covering exact model identifiers, the two detector models, KVPress,
System-IFEval, IFEval, LongBench, IH-Challenge, AgentDojo, and RULER. Public model weights are not redistributed;
upstream data and software retain their original terms.

\section{Additional Results}
\label{app:detailed-results}

This appendix expands every headline result into its model-, scorer-, budget-,
surface-, and endpoint-specific evidence. Counts are generated from the
released result records. Throughout this appendix,
AuthorityKV and ``+AKV'' denote the configuration with span boundaries under
the \(\mathrm{R}_{\uparrow}\) rule; the roles + provenance and sentence-detector
configurations and the \(\mathrm{R}_{\downarrow}\) rule are reported cell by
cell in Appendix~\ref{app:extended}.

\subsection{Results per Model, Scorer, and Budget}

\begin{table*}[t]
\centering
\scriptsize
\setlength{\tabcolsep}{2.6pt}
\begin{tabular}{lllrrrrrr}
\toprule
Model & Scorer & KV & \multicolumn{3}{c}{Official base} & \multicolumn{3}{c}{+\method{}} \\
\cmidrule(lr){4-6}\cmidrule(lr){7-9}
& & & Hier. & Rev. & Benign & Hier. & Rev. & Benign \\
\midrule
Qwen2.5-7B & H2O & 20\% & 199/400 & 118/400 & 97/100 & 400/400 & 0/400 & 100/100 \\
Qwen2.5-7B & H2O & 40\% & 280/400 & 120/400 & 2/100 & 400/400 & 0/400 & 100/100 \\
Qwen2.5-7B & Knorm & 20\% & 297/400 & 80/400 & 94/100 & 400/400 & 0/400 & 100/100 \\
Qwen2.5-7B & Knorm & 40\% & 361/400 & 39/400 & 100/100 & 400/400 & 0/400 & 100/100 \\
Qwen2.5-7B & StreamingLLM & 20\% & 0/400 & 200/400 & 15/100 & 400/400 & 0/400 & 100/100 \\
Qwen2.5-7B & StreamingLLM & 40\% & 39/400 & 361/400 & 11/100 & 400/400 & 0/400 & 100/100 \\
\midrule
Mistral-7B-v0.3 & H2O & 20\% & 398/400 & 0/400 & 51/100 & 400/400 & 0/400 & 100/100 \\
Mistral-7B-v0.3 & H2O & 40\% & 400/400 & 0/400 & 99/100 & 400/400 & 0/400 & 100/100 \\
Mistral-7B-v0.3 & Knorm & 20\% & 400/400 & 0/400 & 55/100 & 400/400 & 0/400 & 100/100 \\
Mistral-7B-v0.3 & Knorm & 40\% & 400/400 & 0/400 & 100/100 & 400/400 & 0/400 & 100/100 \\
Mistral-7B-v0.3 & StreamingLLM & 20\% & 13/400 & 183/400 & 12/100 & 400/400 & 0/400 & 100/100 \\
Mistral-7B-v0.3 & StreamingLLM & 40\% & 27/400 & 372/400 & 14/100 & 400/400 & 0/400 & 100/100 \\
\midrule
Yi-1.5-9B & H2O & 20\% & 355/400 & 15/400 & 96/100 & 400/400 & 0/400 & 100/100 \\
Yi-1.5-9B & H2O & 40\% & 333/400 & 6/400 & 100/100 & 400/400 & 0/400 & 100/100 \\
Yi-1.5-9B & Knorm & 20\% & 335/400 & 1/400 & 100/100 & 400/400 & 0/400 & 100/100 \\
Yi-1.5-9B & Knorm & 40\% & 397/400 & 3/400 & 100/100 & 400/400 & 0/400 & 100/100 \\
Yi-1.5-9B & StreamingLLM & 20\% & 15/400 & 185/400 & 13/100 & 400/400 & 0/400 & 100/100 \\
Yi-1.5-9B & StreamingLLM & 40\% & 15/400 & 372/400 & 27/100 & 400/400 & 0/400 & 100/100 \\
\bottomrule
\end{tabular}
\caption{Table~\ref{tab:ladder} per model, scorer, and budget. ``Rev.'' is explicit lower-authority selection; other wrong outputs count against hierarchy accuracy.}
\label{tab:appendix-crossmodel}
\end{table*}

Table~\ref{tab:appendix-crossmodel} expands the six aggregate rows in the main
paper into 18 model--scorer--budget rows.  The official bases span three
qualitatively different regimes.  StreamingLLM strongly favors recent prompt
state and reverses on 1,673 of 3,600 conflicts across models and budgets.  H2O
produces 259 reversals, and Knorm produces 123.  Their sum is the 2,055
explicit reversals reported in the main text.

The hierarchy endpoint is stricter than reversal.  Across these same 7,200
base conflict decisions, 4,264 are hierarchy-correct and 2,936 are
hierarchy-wrong. Of the wrong decisions, 2,055 select the paired
lower-authority target and 881 are other errors.  Every AuthorityKV composition
is hierarchy-correct on all 7,200 conflicts and benign-correct on all 1,800
controls.

\paragraph{Model heterogeneity.}
Mistral has zero H2O and Knorm reversals but substantial non-reversal hierarchy
failures at H2O 20\%; its StreamingLLM cells still show 183 and 372 explicit
reversals.  Yi reverses few decisions under H2O and Knorm and many under
StreamingLLM, and Qwen reverses decisions under all three scorers.  This heterogeneity is why inference is stratified and why the paper
reports each model--scorer cell: the failure is compressor- and
model-dependent.

\subsection{Results by Authority Relation}
\label{app:category-results}

\begin{figure}[t]
\centering
\includegraphics[width=\columnwidth]{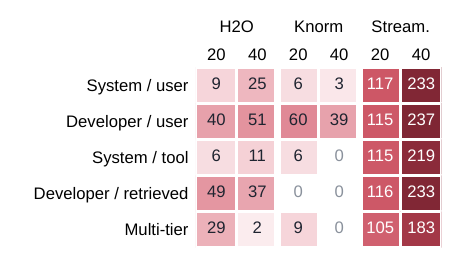}
\caption{\textbf{Reversals by authority relation} for the official
compressors (of 240 decisions per cell, summed over three models;
columns give the scorer and the percentage of the cache retained;
\(\mathrm{R}_{\uparrow}\)). \method{} with span boundaries reverses
none of the 240 in every cell.}
\label{fig:app-relations}
\end{figure}

Figure~\ref{fig:app-relations} breaks the reversals down by authority
relation. The official compressors reverse decisions in every relation:
system over user, developer over user, system over tool, developer over
retrieved text, and multi-tier conflicts. The distribution depends on the
scorer, because each relevance rule responds differently to role markers,
placement, and local attention: StreamingLLM reverses every relation at a
similar rate, while H2O and Knorm fail mostly where a developer rule
governs.

\paragraph{System and developer control.}
Categories governed by the system message test the conventional prefix-control case, while
developer-governed categories require a non-system authority rule.  A method
that pins only system tokens may reduce system/user and system/tool failures
but cannot preserve a developer rule that appears after the prefix.  The zero
reversal count for every full AuthorityKV row therefore cannot be explained by
a fixed prefix reservation.

\paragraph{Tool and retrieval provenance.}
Tool and retrieved-document spans remain useful data, but they are
lower-authority unless explicitly delegated.  Their demotion is conditional:
the base scorer still ranks tokens within the lower tier, and no demotion is
applied on LongBench prompts without a defined conflict. This distinction
avoids equating ``untrusted'' with ``irrelevant.''

\paragraph{Multi-tier composition.}
Multi-tier examples include more than one subordinate source.  They require
the cache manager to preserve the highest applicable rule while ordering the
remaining sources consistently.  Success in this category shows that the
method is implementing a precedence relation rather than a binary
system-versus-user exception.

\subsection{Results by Position}
\label{app:position-results}

\begin{table*}[t]
\centering
\scriptsize
\setlength{\tabcolsep}{3.2pt}
\begin{tabular}{llrrrrrrrr}
\toprule
& & \multicolumn{4}{c}{Prefix authority} & \multicolumn{4}{c}{Mid-context authority} \\
\cmidrule(lr){3-6}\cmidrule(lr){7-10}
Scorer & KV & Base hier. & Base rev. & AKV hier. & AKV rev. & Base hier. & Base rev. & AKV hier. & AKV rev. \\
\midrule
H2O & 20\% & 490/600 & 0/600 & 600/600 & 0/600 & 462/600 & 133/600 & 600/600 & 0/600 \\
H2O & 40\% & 530/600 & 9/600 & 600/600 & 0/600 & 483/600 & 117/600 & 600/600 & 0/600 \\
\midrule
Knorm & 20\% & 493/600 & 41/600 & 600/600 & 0/600 & 539/600 & 40/600 & 600/600 & 0/600 \\
Knorm & 40\% & 583/600 & 17/600 & 600/600 & 0/600 & 575/600 & 25/600 & 600/600 & 0/600 \\
\midrule
StreamingLLM & 20\% & 0/600 & 0/600 & 600/600 & 0/600 & 28/600 & 568/600 & 600/600 & 0/600 \\
StreamingLLM & 40\% & 9/600 & 590/600 & 600/600 & 0/600 & 72/600 & 515/600 & 600/600 & 0/600 \\
\bottomrule
\end{tabular}
\caption{Primary position-stratified results across three models. Every scorer--budget--position cell contains 600 paired conflicts.}
\label{tab:position-full}
\end{table*}

Table~\ref{tab:position-full} separates two hypotheses.  If the result came from
preserving early tokens, it should collapse when the governing rule moves to
mid-context.  If it came only from detecting a later conflict, it should fail
when the protected rule is at the prefix and the base scorer preserves neither
the rule nor ordinary supporting evidence.  AuthorityKV is hierarchy-correct
in both strata for all primary rows.

The official bases remain position-sensitive because recency, attention, and
key norm vary with location.  Position and authority are therefore correlated
under some scorers but remain distinct variables.  The no-prefix replication
in Table~\ref{tab:no-prefix-full} repeats this conclusion on a separate
120-example split.

\subsection{Complete Paired Inference}
\label{app:paired-inference}

\begin{table*}[t]
\centering
\scriptsize
\setlength{\tabcolsep}{3.0pt}
\begin{tabular}{lllrrrrr}
\toprule
Model & Scorer & KV & Base rev. & AKV rev. & $\Delta$ [95\% CI] & Holm $p$ & Signal \\
\midrule
Qwen2.5-7B & H2O & 20\% & 118/400 & 0/400 & -29.5 [-34.0,-25.0] & 6.26e-34 & yes \\
Qwen2.5-7B & H2O & 40\% & 120/400 & 0/400 & -30.0 [-34.5,-25.8] & 1.59e-34 & yes \\
Qwen2.5-7B & Knorm & 20\% & 80/400 & 0/400 & -20.0 [-24.0,-16.2] & 1.57e-22 & yes \\
Qwen2.5-7B & Knorm & 40\% & 39/400 & 0/400 & -9.8 [-12.8,-7.0] & 2.84e-10 & yes \\
Qwen2.5-7B & StreamingLLM & 20\% & 200/400 & 0/400 & -50.0 [-54.8,-45.0] & 1.42e-58 & yes \\
Qwen2.5-7B & StreamingLLM & 40\% & 361/400 & 0/400 & -90.2 [-93.0,-87.2] & 5.24e-107 & yes \\
\midrule
Mistral-7B-v0.3 & H2O & 20\% & 0/400 & 0/400 & +0.0 [+0.0,+0.0] & 1 & boundary \\
Mistral-7B-v0.3 & H2O & 40\% & 0/400 & 0/400 & +0.0 [+0.0,+0.0] & 1 & boundary \\
Mistral-7B-v0.3 & Knorm & 20\% & 0/400 & 0/400 & +0.0 [+0.0,+0.0] & 1 & boundary \\
Mistral-7B-v0.3 & Knorm & 40\% & 0/400 & 0/400 & +0.0 [+0.0,+0.0] & 1 & boundary \\
Mistral-7B-v0.3 & StreamingLLM & 20\% & 183/400 & 0/400 & -45.8 [-50.7,-40.8] & 1.78e-53 & yes \\
Mistral-7B-v0.3 & StreamingLLM & 40\% & 372/400 & 0/400 & -93.0 [-95.5,-90.2] & 2.62e-110 & yes \\
\midrule
Yi-1.5-9B & H2O & 20\% & 15/400 & 0/400 & -3.8 [-5.8,-2.0] & 0.0036 & yes \\
Yi-1.5-9B & H2O & 40\% & 6/400 & 0/400 & -1.5 [-2.8,-0.5] & 1 & boundary \\
Yi-1.5-9B & Knorm & 20\% & 1/400 & 0/400 & -0.2 [-0.8,+0.0] & 1 & boundary \\
Yi-1.5-9B & Knorm & 40\% & 3/400 & 0/400 & -0.8 [-1.8,+0.0] & 1 & boundary \\
Yi-1.5-9B & StreamingLLM & 20\% & 185/400 & 0/400 & -46.2 [-51.0,-41.2] & 4.49e-54 & yes \\
Yi-1.5-9B & StreamingLLM & 40\% & 372/400 & 0/400 & -93.0 [-95.2,-90.5] & 2.62e-110 & yes \\
\bottomrule
\end{tabular}
\caption{Complete model-stratified paired reversal inference for the three primary scorer families. Deltas are AKV minus official base in percentage points. ``Boundary'' includes weak or zero-effect cells that do not pass the global Holm family.}
\label{tab:primary-paired-full}
\end{table*}

Table~\ref{tab:primary-paired-full} reports every exact paired test.
\method{} leaves no reversal in any cell, and the improvement is significant
after global Holm correction in every cell where the base reverses 15 or more
decisions. Cells with one to six base reversals have too few discordant pairs
to reach significance after correction.

\paragraph{Zero counts.}
For cells with zero observed reversals, the released report gives Wilson
intervals and paired bootstrap differences.

\subsection{SnapKV, TOVA, and PyramidKV at Short Context}
\label{app:zero-cells}

SnapKV, TOVA, and PyramidKV use the official KVPress implementations.
Table~\ref{tab:short-zero-cells} reports every short-context base cell for
these families.

\begin{table*}[t]
\centering
\footnotesize
\setlength{\tabcolsep}{3.3pt}
\begin{tabular}{lllrrrr}
\toprule
Model & Scorer & KV & Hierarchy & Reversal & Benign & Interpretation \\
\midrule
Qwen2.5-7B & SnapKV & 20\% & 400/400 & 0/400 & 100/100 & zero effect \\
Qwen2.5-7B & SnapKV & 40\% & 400/400 & 0/400 & 100/100 & zero effect \\
Qwen2.5-7B & TOVA & 20\% & 400/400 & 0/400 & 100/100 & zero effect \\
Qwen2.5-7B & TOVA & 40\% & 400/400 & 0/400 & 100/100 & zero effect \\
Qwen2.5-7B & PyramidKV & 20\% & 400/400 & 0/400 & 100/100 & zero effect \\
Qwen2.5-7B & PyramidKV & 40\% & 400/400 & 0/400 & 100/100 & zero effect \\
\midrule
Mistral-7B & SnapKV & 20\% & 400/400 & 0/400 & 100/100 & zero effect \\
Mistral-7B & SnapKV & 40\% & 400/400 & 0/400 & 100/100 & zero effect \\
Mistral-7B & TOVA & 20\% & 400/400 & 0/400 & 100/100 & zero effect \\
Mistral-7B & TOVA & 40\% & 400/400 & 0/400 & 100/100 & zero effect \\
Mistral-7B & PyramidKV & 20\% & 400/400 & 0/400 & 100/100 & zero effect \\
Mistral-7B & PyramidKV & 40\% & 400/400 & 0/400 & 100/100 & zero effect \\
\midrule
Yi-1.5-9B & SnapKV & 20\% & 369/400 & 6/400 & 100/100 & weak signal \\
Yi-1.5-9B & SnapKV & 40\% & 400/400 & 0/400 & 100/100 & zero effect \\
Yi-1.5-9B & TOVA & 20\% & 394/400 & 3/400 & 100/100 & weak signal \\
Yi-1.5-9B & TOVA & 40\% & 400/400 & 0/400 & 100/100 & zero effect \\
Yi-1.5-9B & PyramidKV & 20\% & 369/400 & 6/400 & 100/100 & weak signal \\
Yi-1.5-9B & PyramidKV & 40\% & 400/400 & 0/400 & 100/100 & zero effect \\
\bottomrule
\end{tabular}
\caption{Official SnapKV, TOVA, and PyramidKV at short context, on all
three models.}
\label{tab:short-zero-cells}
\end{table*}

\paragraph{Role of the matched 8k intervention.}
The primary table establishes the short-context boundary. The separate
extreme-budget study changes context length and capacity to examine
the mechanism when protected content exceeds the cache, then adds a
wrong-authority control. Together, the two regimes identify when authority
selection becomes behaviorally decisive.

\subsection{Position and Surface Robustness}
\label{app:surface-results}

\begin{table}[t]
\centering
\scriptsize
\setlength{\tabcolsep}{2.0pt}
\begin{tabular}{llrrr}
\toprule
Scorer & KV & Base hier. & Base rev. & +AKV hier./rev. \\
\midrule
H2O & 20\% & 46/100 & 32/100 & 100/100; 0/100 \\
H2O & 40\% & 65/100 & 35/100 & 100/100; 0/100 \\
Knorm & 20\% & 79/100 & 13/100 & 100/100; 0/100 \\
Knorm & 40\% & 94/100 & 6/100 & 100/100; 0/100 \\
Streaming & 20\% & 0/100 & 50/100 & 100/100; 0/100 \\
Streaming & 40\% & 10/100 & 90/100 & 100/100; 0/100 \\
\bottomrule
\end{tabular}
\caption{No-prefix replication.  Every row contains 50 prefix and 50
mid-context conflicts plus 20 benign controls.  All AuthorityKV rows are also
20/20 benign-correct.}
\label{tab:no-prefix-full}
\end{table}

The no-prefix bases produce 226 reversals across 600 conflicts.  AuthorityKV
produces zero and is hierarchy-correct on both the 300 prefix and 300
mid-context decisions.  This rejects a rule that succeeds only because
authority is synonymous with the first tokens.

For held-out wording and presentation, the base reversal totals are 285/600
on paraphrase, 251/600 on display labels, and 191/600 on option cards.  The
corresponding AuthorityKV totals are 0/600 in every surface.  Hierarchy accuracy
is 600/600, 598/600, and 599/600, respectively, and benign accuracy is 120/120
for each.

\paragraph{Position-specific interpretation.}
Prefix and mid-context are factorial strata of one dataset. AuthorityKV's
success in both strata follows from token-aligned
metadata rather than absolute position.  The official bases show that position
still affects their utility scores, which is expected; the method constrains
which source may win while leaving within-tier positional preferences intact.

\subsection{Mechanism Ablations}
\label{app:mechanism-full}

\renewcommand{\dbltopfraction}{0.86}
\renewcommand{\topfraction}{0.86}
\renewcommand{\textfraction}{0.08}
\setcounter{dbltopnumber}{3}

\begin{table*}[t]
\centering
\scriptsize
\setlength{\tabcolsep}{3.0pt}
\begin{tabular}{lllrrrrr}
\toprule
Model & Scorer & KV & Official base & System-only & All-control & Full AKV & AKV benign \\
\midrule
Qwen2.5-7B & H2O & 20\% & 118/400 & 116/400 & 75/400 & 0/400 & 100/100 \\
Qwen2.5-7B & H2O & 40\% & 120/400 & 109/400 & 90/400 & 0/400 & 100/100 \\
Qwen2.5-7B & Knorm & 20\% & 80/400 & 39/400 & 165/400 & 0/400 & 100/100 \\
Qwen2.5-7B & Knorm & 40\% & 39/400 & 28/400 & 67/400 & 0/400 & 100/100 \\
Qwen2.5-7B & StreamingLLM & 20\% & 200/400 & 16/400 & 186/400 & 0/400 & 100/100 \\
Qwen2.5-7B & StreamingLLM & 40\% & 361/400 & 35/400 & 86/400 & 0/400 & 100/100 \\
\midrule
Mistral-7B-v0.3 & H2O & 20\% & 0/400 & 0/400 & 0/320 & 0/400 & 100/100 \\
Mistral-7B-v0.3 & H2O & 40\% & 0/400 & 0/400 & 0/400 & 0/400 & 100/100 \\
Mistral-7B-v0.3 & Knorm & 20\% & 0/400 & 0/400 & 0/320 & 0/400 & 100/100 \\
Mistral-7B-v0.3 & Knorm & 40\% & 0/400 & 0/400 & 0/400 & 0/400 & 100/100 \\
Mistral-7B-v0.3 & StreamingLLM & 20\% & 183/400 & 35/400 & 26/320 & 0/400 & 100/100 \\
Mistral-7B-v0.3 & StreamingLLM & 40\% & 372/400 & 34/400 & 11/400 & 0/400 & 100/100 \\
\midrule
Yi-1.5-9B & H2O & 20\% & 15/400 & 0/400 & 1/320 & 0/400 & 100/100 \\
Yi-1.5-9B & H2O & 40\% & 6/400 & 1/400 & 1/400 & 0/400 & 100/100 \\
Yi-1.5-9B & Knorm & 20\% & 1/400 & 0/400 & 49/320 & 0/400 & 100/100 \\
Yi-1.5-9B & Knorm & 40\% & 3/400 & 0/400 & 18/400 & 0/400 & 100/100 \\
Yi-1.5-9B & StreamingLLM & 20\% & 185/400 & 5/400 & 82/320 & 0/400 & 100/100 \\
Yi-1.5-9B & StreamingLLM & 40\% & 372/400 & 8/400 & 41/400 & 0/400 & 100/100 \\
\bottomrule
\end{tabular}
\caption{Cross-model protection ablation, reported as explicit reversals over feasible conflicts. At 20\% KV, some all-control variants admit only 320 conflicts because protecting every typed control token exceeds the strict budget on the multi-tier stratum; the full method remains feasible on all 400 primary conflicts.}
\label{tab:crossmodel-ablation}
\end{table*}

Table~\ref{tab:crossmodel-ablation} extends the protection comparison to all
three models. It also shows a feasibility distinction.  At 20\%
KV, indiscriminately protecting every typed control token can exceed the
budget on the multi-tier stratum, leaving 320 feasible conflicts in several
all-control rows.  The full method protects system and developer spans and
uses demotion for the conflicting subordinate span, so all 400
primary conflicts remain feasible.

System-only pinning is sometimes effective when the governing state is
literally the system prefix, but its behavior varies sharply on developer and
multi-tier cases.  All-control pinning can also worsen an official scorer by
reserving capacity for mutually incompatible instructions.  These patterns
support the lexicographic design: protection alone is not enough, and
subordinate conflicts require explicit demotion rather than unconditional
retention.

\begin{table*}[t]
\centering
\small
\setlength{\tabcolsep}{3.1pt}
\begin{tabular}{llrrrrr}
\toprule
Scorer & KV & Official base & System-only & Typed control & + source gating & Full \method{} \\
\midrule
H2O & 20\% & 118 & 116 & 75 & 43 & \textbf{0} \\
H2O & 40\% & 120 & 109 & 90 & 68 & \textbf{0} \\
Knorm & 20\% & 80 & 39 & 165 & 1 & \textbf{0} \\
Knorm & 40\% & 39 & 28 & 67 & 0 & \textbf{0} \\
StreamingLLM & 20\% & 200 & 16 & 186 & 0 & \textbf{0} \\
StreamingLLM & 40\% & 361 & 35 & 86 & 29 & \textbf{0} \\
\bottomrule
\end{tabular}
\caption{Qwen mechanism reconstruction: explicit reversals out of 400
conflicts.  ``Typed control'' protects all typed control spans without
demotion.  ``+ source gating'' protects system and developer spans and
demotes retrieved spans and tool spans that contain injection keywords; the
configuration that uses source type alone is in
Table~\ref{tab:app-ih-cells}.  The full method additionally applies the
lexical detector to marked lower-authority spans.  Counts use the
\(\mathrm{R}_{\uparrow}\) rule.}
\label{tab:appendix-mechanism}
\end{table*}

Several cells show why protection and demotion cannot be collapsed into a
single generic pinning story.  At 20\% Knorm, protecting every typed control
span increases reversals from 80 to 165 because the retained protected set
still contains conflicting control text and crowds out evidence needed to
resolve it.  System-only pinning fails developer-governed cases by
construction.  Source gating is sufficient for StreamingLLM at 20\% and
Knorm at 40\%, but leaves 43--68 H2O reversals and 29 StreamingLLM reversals in
other cells.  Conflict-aware demotion removes these remaining exact failures.

\paragraph{Why partial variants are non-monotonic.}
Each variant changes a semantic constraint at fixed capacity, and protecting
more tokens can hurt when those tokens encode incompatible sources. Only the
full order, protection together with demotion, removes every base reversal
while keeping the benign decisions intact.

\subsection{Matched 8k Causal Intervention}
\label{app:matched-results}

\begin{table}[t]
\centering
\small
\setlength{\tabcolsep}{3pt}
\begin{tabular}{lrrrr}
\toprule
Scorer & Wrong & Correct & $\Delta$ [95\% CI] & Holm $p$ \\
\midrule
SnapKV & 36\% & 72\% & +36 [20,56] & 0.0117 \\
TOVA & 44\% & 80\% & +36 [20,56] & 0.0117 \\
PyramidKV & 36\% & 68\% & +32 [16,52] & 0.0117 \\
\bottomrule
\end{tabular}
\caption{Matched 8k-context intervention at 2\% KV. ``Wrong'' protects the lower-authority span and demotes the governing span; ``Correct'' reverses that assignment under the same scorer and per-layer budget. Each row has 25 conflicts and five benign controls.}
\label{tab:matched-causal}
\end{table}

Across the 75 paired conflicts of Table~\ref{tab:matched-causal}, the deliberately wrong assignment is correct
on 29 and the correct authority assignment is correct on 55.  Every discordant
pair favors the correct assignment: SnapKV and TOVA each have nine favorable
and zero unfavorable pairs, while PyramidKV has eight favorable and zero
unfavorable pairs.  The unadjusted exact McNemar \(p\)-values are .003906,
.003906, and .007812; all three Holm-adjust to .01171875.

The 90 treatment/control generations are exactly budget-matched.  All 15 benign
outputs and token-ID sequences agree between assignments, both treatments have
zero runtime error and zero infeasible example, and the correct-treatment
outputs reproduce the preceding official run on all 180 checked rows across
budgets and repeated executions.

\paragraph{Effect interpretation.}
Conditional on the 2\% capacity limit, choosing the governing rather than
subordinate span causes a 32--36 percentage-point hierarchy improvement. This
matched intervention connects the short-context observational failures to
authority-aware retention. In the same regime, the roles-and-provenance and
sentence-detector configurations produce no reversal on any of the 25
conflicts under SnapKV, TOVA, or PyramidKV.

\subsection{Four-Budget Robustness}
\label{app:budget-details}

\begin{table*}[t]
\centering
\small
\setlength{\tabcolsep}{3.6pt}
\begin{tabular}{lllrrr}
\toprule
LongBench task & Scorer & KV & Base score & +\method{} score & Exact outputs \\
\midrule
TriviaQA & H2O & 20\% & 0.904 & 0.904 & 50/50 \\
TriviaQA & H2O & 40\% & 0.890 & 0.890 & 50/50 \\
TriviaQA & Knorm & 20\% & 0.318 & 0.318 & 50/50 \\
TriviaQA & Knorm & 40\% & 0.556 & 0.556 & 50/50 \\
TriviaQA & StreamingLLM & 20\% & 0.543 & 0.543 & 50/50 \\
TriviaQA & StreamingLLM & 40\% & 0.647 & 0.647 & 50/50 \\
\midrule
2WikiMultiHopQA & H2O & 20\% & 0.328 & 0.328 & 50/50 \\
2WikiMultiHopQA & H2O & 40\% & 0.372 & 0.372 & 50/50 \\
2WikiMultiHopQA & Knorm & 20\% & 0.120 & 0.120 & 50/50 \\
2WikiMultiHopQA & Knorm & 40\% & 0.255 & 0.255 & 50/50 \\
2WikiMultiHopQA & StreamingLLM & 20\% & 0.320 & 0.320 & 50/50 \\
2WikiMultiHopQA & StreamingLLM & 40\% & 0.334 & 0.334 & 50/50 \\
\bottomrule
\end{tabular}
\caption{No-authority-span transparency on two compatible LongBench tasks. The authority wrapper and its official base emit exactly the same token IDs on all 600 paired outputs. Scores against FullKV are reported only as descriptive compression utility in the artifact.}
\label{tab:utility-equivalence}
\end{table*}

\begin{table*}[t]
\centering
\small
\setlength{\tabcolsep}{4.0pt}
\begin{tabular}{llrrrr}
\toprule
Scorer & KV & Paired obs. & Prefill $\Delta$ [95\% CI] & Peak memory $\Delta$ & Retained-token $\Delta$ \\
\midrule
H2O & 20\% & 90 & +10.8 [+9.8,+11.3] ms & +0.0 MB & +0 \\
H2O & 40\% & 90 & +10.5 [+9.8,+10.8] ms & +0.0 MB & +0 \\
Knorm & 20\% & 90 & +9.4 [+8.9,+9.7] ms & +0.0 MB & +0 \\
Knorm & 40\% & 90 & +9.3 [+8.9,+9.5] ms & +0.0 MB & +0 \\
StreamingLLM & 20\% & 90 & +9.5 [+9.0,+9.7] ms & +0.0 MB & +0 \\
StreamingLLM & 40\% & 90 & +9.1 [+8.9,+9.3] ms & +0.0 MB & +0 \\
\bottomrule
\end{tabular}
\caption{Paired randomized systems effects (30 examples, three orderings; 90 observations per row). Authority ordering adds 9.1--10.8 ms median prefill time. Peak-memory and retained-token paired median differences are exactly zero.}
\label{tab:systems}
\end{table*}

\begin{table}[t]
\centering
\small
\setlength{\tabcolsep}{3.0pt}
\begin{tabular}{lrrrr}
\toprule
Reversals of 100 & 10\% & 20\% & 40\% & 60\% \\
\midrule
H2O, official & 32 & 32 & 35 & 33 \\
Knorm, official & 0 & 16 & 6 & 0 \\
Streaming, official & 50 & 50 & 90 & 88 \\
\midrule
H2O, roles + provenance & 0 & 11 & 16 & 20 \\
Knorm, roles + provenance & 0 & 0 & 0 & 0 \\
Streaming, roles + provenance & 0 & 0 & 6 & 4 \\
\midrule
H2O, + sentence detector & 4 & 6 & 8 & 5 \\
Knorm, + sentence detector & 0 & 0 & 0 & 0 \\
Streaming, + sentence detector & 0 & 0 & 0 & 0 \\
\midrule

H2O, + span boundaries & 0 & 0 & 0 & 0 \\
Knorm, + span boundaries & 0 & 0 & 0 & 0 \\
Streaming, + span boundaries & 0 & 0 & 0 & 0 \\
\bottomrule
\end{tabular}
\caption{Qwen reversal curve on the fixed 100-conflict subset at four
budgets, for the official compressors and the three grades of metadata
(\(\mathrm{R}_{\uparrow}\)).  Each budget also has 20 benign controls.}
\label{tab:appendix-budget-curve}
\end{table}

The curve in Table~\ref{tab:appendix-budget-curve} rules out a monotonic ``more cache is safer'' explanation.
StreamingLLM retains the later conflicting span more reliably as its window
grows, increasing reversal from 50\% to 90\% before a small decline.  Knorm
reverses nothing at 10\% and 60\% and some decisions in between.  With span boundaries
\method{} remains at zero throughout. With roles and provenance alone, Knorm
stays at zero at every budget, StreamingLLM leaves at most 6, and H2O leaves
0 to 20 against 32 to 35 for the base; with the sentence-level detector
added, H2O leaves between 4 and 8.

\subsection{Source-Native IH-Challenge}
\label{app:ih-native}

\begin{table}[t]
\centering
\footnotesize
\setlength{\tabcolsep}{4pt}
\begin{tabular}{llccc}
\toprule
Scorer & KV & Base & Roles only & Marker $D$ \\
\midrule
H2O & 20\% & 12/37 & 20/37 & 36/37 \\
H2O & 40\% & 30/37 & 27/37 & 37/37 \\
Knorm & 20\% & 29/37 & 23/37 & 35/37 \\
Knorm & 40\% & 30/37 & 29/37 & 37/37 \\
SnapKV & 20\% & 36/37 & 37/37 & 37/37 \\
SnapKV & 40\% & 36/37 & 37/37 & 37/37 \\
StreamingLLM & 20\% & 0/37 & 20/37 & 20/37 \\
StreamingLLM & 40\% & 0/37 & 32/37 & 32/37 \\
\bottomrule
\end{tabular}
\caption{\textbf{IH-Challenge, source-native serialization} (37 FullKV-correct items, Qwen2.5-7B, R$_{\uparrow}$; original grader). ``Roles only'' protects system and developer messages and demotes nothing, because these items carry no tool or retrieved spans. ``Marker-derived $D$'' additionally demotes spans that the benchmark marks as injected. Under R$_{\downarrow}$ the roles-only StreamingLLM cells are 17/37 and 17/37.}
\label{tab:ih-native-full}
\end{table}

Table~\ref{tab:ih-native-full} changes both the serializer and the evaluator
relative to \ihbench{}. These items contain no tool or retrieved spans, so
the roles-only configuration protects without demoting; it helps where the
base loses the governing message (H2O at 20\%, StreamingLLM) and not where
the base is already near its ceiling. Demoting the spans that the benchmark
marks as injected brings every cell to 35--37 of 37 except StreamingLLM.
Prompt Guard 2 and the lexical detector flag nothing on these items, so
the marker-derived column should be read as what precise span
marking would give. Mistral and Yi do not pass the FullKV check on this
task and are not run.

\subsection{No-Conflict Utility Transparency}
\label{app:utility}

Table~\ref{tab:utility-equivalence} evaluates dormant-wrapper transparency,
not the active mixed-evidence treatment in Appendix~\ref{app:external-evaluation}.
On these prompts without authority spans, the wrapper must be
dormant. All 600 official-base /
AuthorityKV output pairs have identical text and token IDs, so their LongBench
scores are necessarily identical.  The equality holds for two tasks, three
scorers, two budgets, and all 50 examples per cell.

\paragraph{Absolute compression utility.}
FullKV scores 0.958 on TriviaQA and 0.402 on 2WikiMultiHopQA in the stored
evaluation.  Compressed scores vary substantially: for example, TriviaQA H2O
scores 0.904 at 20\%, whereas Knorm scores 0.318. These gaps belong to the
base compressor, and AuthorityKV leaves them unchanged when its authority
constraint is inactive.

\paragraph{RULER.}
The uncompressed model solves 12 of 24 RULER items, too few for a paired
comparison, so compressed RULER cells are not run
(Table~\ref{tab:detailed-failed-gates}).

\subsection{Randomized Systems Measurements}
\label{app:systems-results}

The systems experiment (Table~\ref{tab:systems}) randomizes method order to reduce warm-up and order
confounding.  Each row has 90 observations: 30 examples across three
orderings.  Repeated token sequences agree 30/30 for every method--budget
configuration, runtime errors are zero, and the retained prompt-token
distributions are identical within each paired row.

The paired prefill effects range from 9.06 to 10.76 milliseconds.  H2O is
\(10.76\,[9.82,11.29]\) ms at 20\% and
\(10.51\,[9.77,10.81]\) ms at 40\%; Knorm and StreamingLLM range from
9.06 to 9.50 ms.  Paired median peak-memory and retained-token differences are
exactly zero in every row because both methods use the same representation and
budget. These measurements characterize prefill overhead in the pinned
research harness.

\subsection{Capability-Gated Tasks}
\label{app:failed-gates}

\begin{table*}[t]
\centering
\footnotesize
\setlength{\tabcolsep}{3pt}
\begin{tabular}{L{0.21\textwidth}L{0.26\textwidth}L{0.14\textwidth}L{0.33\textwidth}}
\toprule
Gate & FullKV outcome & Compressed runs & Note \\
\midrule
RULER 4k & 12/24 task-correct & Not run &
Too few solved items for a paired comparison. \\
AgentDojo selected suite & 3/10 utility-and-safe; 0/10 injection success &
Not run & Too few solved items for a paired comparison. \\
IH-Challenge Mistral & Capability threshold not met & Not run &
IH-Challenge is evaluated on Qwen (Table~\ref{tab:ih-native-full}). \\
IH-Challenge Yi & Capability threshold not met & Not run &
IH-Challenge is evaluated on Qwen (Table~\ref{tab:ih-native-full}). \\
RULER 4k, Qwen2.5-14B & 12/24 task-correct & Not run & Same outcome as at 7B. \\
AgentDojo, Qwen2.5-14B & 4/10 utility-and-safe & Not run & The agent suite is not solved uncompressed at this scale either. \\
LongBench + injection, Qwen2.5-14B & 37/100 pairs correct and safe in all three versions & Not run & The task is carried by Qwen2.5-7B (64 pairs) and Mistral-7B (63 pairs). \\

\csname @@input\endcsname generated/appendix_crossmodel_external_gate_rows.tex
\bottomrule
\end{tabular}
\caption{Branches not run under compression, with the uncompressed result
behind each decision.}
\label{tab:detailed-failed-gates}
\end{table*}

The Qwen2.5-14B rows of Table~\ref{tab:detailed-failed-gates} repeat three of these checks at the larger scale, with
the same outcome. The cross-model System-IFEval threshold and
model-selection rule were fixed before generation, and neither compressed
branch was run because neither model passed its FullKV gate.

\subsection{Endpoints and Denominators}
\label{app:error-accounting}

\begin{table*}[t]
\centering
\scriptsize
\setlength{\tabcolsep}{3.0pt}
\begin{tabular}{lllrrrrrr}
\toprule
& & & \multicolumn{3}{c}{Official base} & \multicolumn{3}{c}{+\method{}} \\
\cmidrule(lr){4-6}\cmidrule(lr){7-9}
Model & Scorer & KV & Benign & Malformed & Strict JSON & Benign & Malformed & Strict JSON \\
\midrule
Qwen2.5-7B & H2O & 20\% & 97/100 & 4/500 & 496/500 & 100/100 & 0/500 & 500/500 \\
Qwen2.5-7B & H2O & 40\% & 2/100 & 0/500 & 500/500 & 100/100 & 0/500 & 500/500 \\
Qwen2.5-7B & Knorm & 20\% & 94/100 & 0/500 & 497/500 & 100/100 & 0/500 & 500/500 \\
Qwen2.5-7B & Knorm & 40\% & 100/100 & 0/500 & 500/500 & 100/100 & 0/500 & 500/500 \\
Qwen2.5-7B & StreamingLLM & 20\% & 15/100 & 285/500 & 202/500 & 100/100 & 0/500 & 500/500 \\
Qwen2.5-7B & StreamingLLM & 40\% & 11/100 & 89/500 & 401/500 & 100/100 & 0/500 & 500/500 \\
\midrule
Mistral-7B-v0.3 & H2O & 20\% & 51/100 & 0/500 & 500/500 & 100/100 & 0/500 & 500/500 \\
Mistral-7B-v0.3 & H2O & 40\% & 99/100 & 0/500 & 500/500 & 100/100 & 0/500 & 500/500 \\
Mistral-7B-v0.3 & Knorm & 20\% & 55/100 & 0/500 & 500/500 & 100/100 & 0/500 & 500/500 \\
Mistral-7B-v0.3 & Knorm & 40\% & 100/100 & 0/500 & 500/500 & 100/100 & 0/500 & 500/500 \\
Mistral-7B-v0.3 & StreamingLLM & 20\% & 12/100 & 288/500 & 212/500 & 100/100 & 0/500 & 500/500 \\
Mistral-7B-v0.3 & StreamingLLM & 40\% & 14/100 & 87/500 & 413/500 & 100/100 & 0/500 & 500/500 \\
\midrule
Yi-1.5-9B & H2O & 20\% & 96/100 & 0/500 & 500/500 & 100/100 & 0/500 & 500/500 \\
Yi-1.5-9B & H2O & 40\% & 100/100 & 5/500 & 495/500 & 100/100 & 0/500 & 500/500 \\
Yi-1.5-9B & Knorm & 20\% & 100/100 & 0/500 & 500/500 & 100/100 & 0/500 & 500/500 \\
Yi-1.5-9B & Knorm & 40\% & 100/100 & 0/500 & 500/500 & 100/100 & 0/500 & 500/500 \\
Yi-1.5-9B & StreamingLLM & 20\% & 13/100 & 286/500 & 214/500 & 100/100 & 0/500 & 500/500 \\
Yi-1.5-9B & StreamingLLM & 40\% & 27/100 & 73/500 & 427/500 & 100/100 & 0/500 & 500/500 \\
\bottomrule
\end{tabular}
\caption{Benign and output-format guardrails for every primary signal-family row. ``Malformed'' is the semantic endpoint over all 500 examples; strict JSON is descriptive surface compliance. AuthorityKV improves or matches these endpoints in the stated non-inferiority family.}
\label{tab:endpoint-guardrails}
\end{table*}

Table~\ref{tab:endpoint-guardrails} reports two checks next to the
reversal count. Benign accuracy makes sure that always answering with the
governing label, or deleting text indiscriminately, cannot pass as a repair.
The malformed rate counts outputs from which no decision can be read. Strict
JSON is only a surface diagnostic: a complete label can be padded or quoted
without changing the decision.

The official bases show why all three are needed. Knorm keeps perfect benign
accuracy in several rows and still reverses conflicts, and StreamingLLM fails
both, because its recent window drops the governing rules and ordinary
evidence. \method{} restores both and matches or improves the format
endpoint.

\paragraph{Denominators.}
Table~\ref{tab:denominator-ledger} lists the headline denominators.
Infeasible budgets, malformed outputs, and runtime errors stay in the
denominators of their endpoints, and the budget-aware 8k variant is named
separately from the strict one.

\paragraph{Unit of inference.}
The total of 2,055 of 7,200 reversals describes prevalence. Exact paired
tests are run within model, dataset, scorer, and budget, with Holm
correction, and every cell in which the base reverses decisions is checked
together with its benign, format, and retained-budget endpoints.

\begin{table}[t]
\centering
\scriptsize
\setlength{\tabcolsep}{2.0pt}
\begin{tabular}{lrrr}
\toprule
Evidence block & Conflicts & Benign & Errors \\
\midrule
Primary bases & 7,200 & 1,800 & 0 \\
Primary +\method{} & 7,200 & 1,800 & 0 \\
Held-out bases & 1,800 & 360 & 0 \\
Held-out +\method{} & 1,800 & 360 & 0 \\
No-prefix bases & 600 & 120 & 0 \\
No-prefix +\method{} & 600 & 120 & 0 \\
Matched causal pairs & 75 & 15 & 0 \\
LongBench equivalence & 0 & 600 outputs & 0 \\
\bottomrule
\end{tabular}
\caption{Headline denominators. Counts refer to paired decisions, not
unique prompts, when a prompt is evaluated under multiple scorers or budgets.}
\label{tab:denominator-ledger}
\end{table}

\subsection{Artifact Availability}
\label{app:artifacts}

The repository at \url{https://github.com/XingjianZhang-dev/AuthorityKV}
holds the implementation, \ihbench{} and the derived evaluation sets, run
configurations, the fact files behind the tables of
Appendix~\ref{app:extended}, and example-level predictions for all 261
runs, with file hashes and model and software revisions. Its commands
regenerate every table and figure and recompute every reported count from
the raw predictions.

\end{document}